%% file: main.tex
\documentclass[11pt,a4paper]{article}
\usepackage[T1]{fontenc}
\usepackage{lmodern}
\usepackage[margin=24mm,footskip=12mm]{geometry}
\usepackage{microtype}
\usepackage{mathtools,amssymb,amsthm}
\usepackage{graphicx,tabularx,booktabs,float}
\usepackage[font=small,labelfont=bf]{caption}
\usepackage{xcolor}
\usepackage[authoryear,round]{natbib}
\usepackage{xurl}
\usepackage{hyperref}
\usepackage{bookmark}
\usepackage{accsupp}
\definecolor{linkblue}{HTML}{164D70}
\hypersetup{
  pdftitle={Certified Private Task Adaptation for Trustworthy AI: A Model-Agnostic Framework},
  pdfauthor={Mohit Kumar and Somayeh Kargaran},
  pdfdisplaydoctitle=true, colorlinks=true, allcolors=linkblue,
  bookmarksnumbered=true
}
\let\textcite\citet
\let\parencite\citep
\newcommand{\doi}[1]{\href{https://doi.org/#1}{\nolinkurl{doi:#1}}}
\newenvironment{acks}{%
  \section*{Acknowledgments}\addcontentsline{toc}{section}{Acknowledgments}}{}

\AddToHook{env/table/begin}{\small}

\let\plainincludegraphics\includegraphics
\makeatletter
\newcommand{\describedgraphic}[2][]{%
  \@ifnextchar\Description{\graphicwithalt{#1}{#2}}{\plainincludegraphics[#1]{#2}}}
\long\def\graphicwithalt#1#2\Description#3{%
  \leavevmode\BeginAccSupp{method=pdfstringdef,unicode,Alt={#3}}%
  \plainincludegraphics[#1]{#2}\EndAccSupp{}}
\AddToHook{env/figure/begin}{\let\includegraphics\describedgraphic}
\renewcommand{\@maketitle}{%
  \begingroup\centering
  {\fontsize{16}{20}\selectfont\bfseries\@title\par}
  \vspace{1em}
  \@author\par
  \endgroup}
\makeatother
\renewenvironment{abstract}{%
  \par\medskip\centerline{\bfseries Abstract}\nopagebreak\smallskip
  \small\setlength{\parskip}{3pt}\noindent\ignorespaces
}{\par\smallskip}

\newtheorem{theorem}{Theorem}[section]
\newtheorem{proposition}[theorem]{Proposition}

\theoremstyle{definition}

\newcommand{\E}{\mathbb E}
\newcommand{\Prb}{\mathbb P}
\newcommand{\R}{\mathbb R}
\newcommand{\ind}{\mathbf 1}
\newcommand{\cT}{\mathcal T}
\newcommand{\cG}{\mathcal G}
\newcommand{\cF}{\mathcal F}
\newcommand{\cB}{\mathcal B}
\newcommand{\cP}{\mathcal P}
\newcommand{\clip}{\operatorname{clip}_{[0,1]}}
\newcommand{\argmin}{\operatorname*{arg\,min}}
\newcommand{\Var}{\operatorname{Var}}
\newcommand{\Cat}{\operatorname{Cat}}

\newcommand{\Rstar}{R^*_{\cF}}
\newcommand{\Wstar}{W^*_{\varepsilon,m}}
\newcommand{\rt}{\mathrm{tr}}
\newcommand{\ra}{\mathrm{as}}

\title{Certified Private Task Adaptation for Trustworthy AI:\\
A Model-Agnostic Framework}
\author{%
  {\large Mohit Kumar\textsuperscript{1,2}\qquad Somayeh Kargaran\textsuperscript{2}}\\[0.45em]
  \small
  \textsuperscript{1}University of Rostock, Rostock, Germany\\
  \textsuperscript{2}Software Competence Center Hagenberg, Hagenberg, Austria\\[0.35em]
  \href{mailto:mohit.kumar@uni-rostock.de}{\texttt{mohit.kumar@uni-rostock.de}}\quad
  \href{mailto:somayeh.kargaran@scch.at}{\texttt{somayeh.kargaran@scch.at}}}
\date{}

\begin{document}
\maketitle

\begin{abstract}
\noindent\textbf{Background:}
A practical question in trustworthy AI is whether
further training can reduce the prediction error
of an existing predictor by a specified amount.
We seek to assess the potential improvement before
deciding whether to access the protected records
reserved for further training.

\noindent\textbf{Objectives:}
We seek to bound the largest reduction in expected
squared prediction error (risk) that any predictor
in a specified family can achieve relative to the
existing predictor. We also study how to learn
summaries of input representations and fit predictors
based on these summaries. We require central
differential privacy for the training and assessment
records and local differential privacy for each
new input.

\noindent\textbf{Methods:}
We consider bounded scalar regression with a public
encoder and a finite public partition tree, both fixed
independently of the protected records. We access the
encoder only through its outputs. In a pruned tree,
the leaf reached by an input representation serves
as its summary. A dynamic program uses differentially
private statistics to select a pruning of the tree,
assign an index to each retained leaf, and choose a
decoder from a finite public catalog. To bound the
largest attainable risk reduction, we use assessment
records separate from those reserved for further
training. The joint release of the statistics,
predictors, risk bounds, and decisions about further
training satisfies pure central differential privacy.
For each new input, we apply randomized response to
the index assigned to its leaf and decode the
randomized index. This procedure satisfies pure
local differential privacy.

\noindent\textbf{Results:}
Using an independent assessment sample, we obtain
an upper confidence bound on the risk of the existing
predictor and a lower confidence bound on the minimum
risk in the specified family. Subtracting the lower
bound from the upper bound gives an upper confidence
bound on the largest attainable risk reduction.
We derive sufficient conditions for certifying or
excluding a requested risk reduction that account
separately for approximation error, sampling error,
privacy noise, and numerical error. For binary targets
on a fixed finite pool of records, we use a single
release of differentially private assessment counts
to fit a predictor and obtain simultaneous confidence
bounds on the risk differences between all pairs of
predictors in the specified finite family. In our prospective study on the Covertype dataset,
we consider all predictors that satisfy pure local
differential privacy with budget $\varepsilon=\log 4$
and use a prespecified public partition tree pruned
to at most four leaves. The upper confidence
bound on the largest attainable risk reduction
within this class is $0.00603608$, with at least
$95\%$ coverage. Since
this bound is below the requested reduction of $0.01$,
we retain the existing predictor without training on
the $61{,}012$ reserved records.

\noindent\textbf{Conclusions:}
The proposed framework contributes to trustworthy AI
by providing privacy guarantees and statistical
evidence for decisions about further training.
Using only the released statistics and public
information, an independent analyst can recompute
the upper confidence bound on the largest attainable
risk reduction.
\end{abstract}

\input{sections/01_introduction}
\input{sections/02_formulation}
\input{sections/03_construction}
\input{sections/04_learning}

\input{sections/05_certificates}

\input{sections/14_training_gate}
\input{sections/16_same_release_selection}
\input{sections/06_implementation}

\input{sections/07_validation}

\input{sections/12_application}
\input{sections/08_related}
\input{sections/09_discussion}

\begin{acks}
The research reported in this paper has been supported by the
GenAISpace project, co-funded by the European Union and Austrian
Research Promotion Agency (FFG) under the Digital Europe Programme
(Grant Agreement No.~101330264); the State of Upper Austria (Land
Oberösterreich) within the project Auto Prescriptive Analytics
(APA) as part of the \#upperVISION2030 program; and the Austrian
Ministry for Transport, Innovation and Technology, the Federal
Ministry for Digital and Economic Affairs, and the State of Upper
Austria through the SCCH competence center INTEGRATE (FFG grant
no.~892418), part of the FFG COMET Competence Centers for
Excellent Technologies Programme.
\end{acks}

\bibliographystyle{preprint}
\bibliography{references}

\appendix
\input{sections/10_proofs}

\input{sections/13_application_proofs}
\input{sections/23_covertype_calculations}
\input{sections/15_training_gate_proofs}
\input{sections/17_same_release_proofs}
\input{sections/20_reconstruction}
\input{sections/21_optimization_and_assessment_proofs}
\input{sections/22_implementation_details}
\input{sections/11_reproducibility}

\end{document}

%% file: sections/01_introduction.tex
\section{Introduction}
\label{sec:intro}

We study how to adapt an AI system to a new prediction task while
protecting sensitive data and providing statistical guarantees on
prediction error. Given a fixed public encoder, we seek to learn a
summary of the representations it produces and a predictor based on
that summary. The adaptation is model-agnostic because it requires
access to the encoder only through its representation values. We
require privacy protection for the records used to learn and assess
the predictor and for each new input at prediction time. Given an
existing predictor, we also seek to determine whether its expected
squared prediction error can be reduced by a specified amount within
a permitted family of predictors under the same prediction privacy
budget. We aim to make this assessment before accessing the records
reserved for further training.

Further training requires access to additional protected records and
may involve substantial computation. However, even the best predictor
in the permitted family may offer little improvement over the existing
predictor. The largest attainable reduction in expected squared
prediction error is the difference between the existing predictor's
error and the minimum error in the permitted family. If an upper
confidence bound on this difference is below the requested reduction,
the existing predictor can be retained without accessing the reserved
records. We compute this upper confidence bound using protected assessment
records that are separate from those reserved for further training.
The privacy guarantee must therefore cover the joint release of the
assessment statistics, risk bounds, and decision about further training
\parencite{PonomarevaEtAl2023}.
We address one aspect of trustworthy AI by making the decision
about further training open to independent review. An analyst
can recompute the upper confidence bound from the released
statistics and public information without examining individual
records.
A privacy guarantee alone does not tell us whether we need
to access additional protected records to achieve the
requested reduction in prediction error.

A common approach to private task adaptation is to train a predictor on representations produced by a fixed pretrained model. For image
classification, \textcite{MehtaEtAl2023} study how the choice of loss
function and optimization algorithm affects the accuracy of linear
classifiers trained under differential privacy on such representations.
For bounded scalar regression, \textcite{privacy2026} consider separate
privacy requirements for training records and new inputs. They
characterize the deterministic summaries of a representation that
preserve the minimum expected squared prediction error under a given
local privacy budget. They also bound the increase in minimum prediction
error caused by summarization and the additional error incurred in
learning a predictor from private training records. Their analysis of
learning from a finite summary assumes that the summary map is fixed
independently of the training records.

A partition tree provides a way to group representation values
into regions of the representation space. Each leaf corresponds
to a region, and the leaf reached by a representation value serves
as its summary. Pruning the tree by replacing a subtree with a
single leaf merges the regions corresponding to the leaves of
that subtree and thus produces a coarser summary. A pruned tree
with $s$ leaves defines a summary that takes at most $s$ distinct
values. Differentially private methods for releasing counts over
hierarchical partitions have been developed for histogram estimation
and spatial data analysis
\parencite{HayEtAl2009,CormodeEtAl2012}. For classification,
\textcite{JagannathanEtAl2012} construct random decision trees
independently of the training records and add noise to the class
counts at their leaves. \textcite{MaYang2024} use public data and
locally privatized training information to construct and prune
classification trees. When the objective is a sum of leaf costs,
dynamic programming can identify an optimal pruning by combining
optimal prunings of the subtrees
\parencite{ScottNowak2006,VanDerLindenEtAl2023}.

Statistical assessment of prediction accuracy can guide decisions
about further training. \textcite{LecuyerEtAl2019} develop a
differentially private training and validation procedure that assesses
whether a fitted predictor meets a specified accuracy requirement.
When the assessment is inconclusive, the procedure can repeat training
with additional records or a larger privacy budget. For a collection
of candidate prediction rules, \textcite{angelopoulos2025ltt} use
independent calibration data and multiple hypothesis testing to
identify rules whose expected losses satisfy prescribed upper bounds
with a specified confidence level.

Assessing how much the prediction error of an existing predictor can
be reduced requires information about the minimum error attainable
within the permitted predictor family. \textcite{muller2025falsification}
study the limitations of distribution-free lower confidence bounds
on the minimum prediction error within a predictor class.
\textcite{geometry2026} derive lower confidence bounds on the minimum
root-mean-square error in predicting the next state's representation
using linear predictors subject to a spectral-norm constraint. For
prediction from a fixed representation using Lipschitz decoders,
\textcite{certificates2026} derive simultaneous lower confidence
bounds on the minimum expected squared prediction error and upper
confidence bounds on the error of a predictor fitted independently
of the assessment data. Subtracting the lower bound from the upper
bound gives an upper confidence bound on the largest reduction in
prediction error attainable within the specified decoder class.

The existing results leave two questions unresolved in the setting
considered here. First, the error bounds for learning from a fixed
summary do not account for selecting the summary using the same
protected records used to fit the predictor. The private tree
learning methods discussed above also do not address the effect
of requiring local differential privacy for each new input.
When the summary is learned by pruning a fixed public partition
tree, it remains to bound the difference between the expected
squared error of the learned predictor and the minimum error
attainable over all permitted prunings and predictors under the
same prediction privacy budget. Second, the existing confidence
bounds for Lipschitz decoders acting on a fixed representation
do not directly apply to the family of randomized predictors
based on these prunings. It remains to determine how to use differentially private
assessment statistics to obtain an upper confidence bound on
the difference between the expected squared prediction error
of an existing predictor and the minimum error attainable
within the permitted family. This bound must be available
before the records reserved for further training are accessed.

We propose a model-agnostic framework for private task adaptation
with scalar targets in $[0,1]$. The framework accesses a fixed
public encoder only through its representation values. Using
differentially private training statistics, a dynamic program
jointly selects a pruning of a fixed public binary partition tree
subject to a prescribed limit on the number of leaves, assigns
an output index to each retained leaf, and selects a decoder
from a finite public catalog. For each new input, a channel
satisfying pure local differential privacy randomizes the index
assigned to its leaf, and the decoder maps the randomized index
to a prediction. We derive an upper bound on the difference between the learned
predictor's expected squared error and the minimum expected
squared error attainable over all permitted prunings, index
assignments, and decoders under the same local privacy budget.
The bound holds with high probability over the draw of the
training sample and the noise added to the training statistics. For an existing predictor in this family fixed
before assessment, we use an independent assessment sample to
obtain an upper confidence bound on the largest reduction in
expected squared prediction error attainable within the family.
This bound allows us to exclude a requested improvement before
accessing the records reserved for further training. The joint
release of the statistics, predictor, risk bounds, and decision
about further training satisfies pure central differential
privacy for the training and assessment records.

We refer to the expected squared prediction error of a predictor
as its risk, where the expectation is over the joint distribution
of the representation and target and the randomness of the
prediction channel. The empirical risk decomposes into the sample
mean of the squared targets, common to all predictors, and a sum
of contributions from the leaves of the pruned tree. This
decomposition allows the dynamic program to minimize the sum of
the noisy leaf contributions exactly without separately evaluating every
permitted pruning for every possible assignment of output
indices to its leaves (Section~\ref{sec:construction}). For the decoder catalog specified
in Section~\ref{sec:learning}, we also bound the difference between
the learned predictor's risk and the minimum risk attainable from
the original representation under the same local privacy budget.
The bound accounts separately for the effects of summarization,
decoder discretization, sampling, privacy noise, and numerical
optimization error.

For comparisons with a specified baseline class of predictors,
we derive sufficient conditions for certifying that the learned
predictor's risk is at least a requested amount below the infimum
risk over the baseline class. We also derive sufficient conditions
for excluding such an improvement for every predictor in the
permitted family. If the confidence bounds support neither
conclusion, the comparison remains unresolved
(Section~\ref{sec:certificates}).

When assessment requires access to protected records, it is
natural to ask whether these records can also be used to learn
a predictor. We study this question for a fixed finite pool of records with
binary targets. We draw the assessment sample uniformly without
replacement and reserve the remaining records for further
training. Our aim is to use the assessment sample alone to fit
a predictor and assess how much its risk can be reduced under
the uniform distribution over the entire pool. We count assessment records by target value within each leaf
of the unpruned tree. From a single differentially private
release of these counts, we derive simultaneous confidence
bounds on all pairwise risk differences within the permitted
finite family. We can therefore bound the largest attainable
reduction in the risk of a predictor fitted using the same
released counts (Section~\ref{sec:training-gate}).

We compare two rules for deciding whether to access the reserved
training records. The first computes an upper confidence bound
on the largest risk reduction attainable relative to a predictor
fitted on public data. The second computes this bound for both
the predictor fitted on public data and the predictor fitted
from the assessment counts and selects the predictor with the
smaller bound. Each rule retains its selected predictor if the corresponding
upper confidence bound is below the requested reduction.
Otherwise, the rule initiates further training on the reserved
records. Both rules use the same private training procedure. For the same assessment release, reserved records, and
training randomness, the second rule accesses no more reserved
records than the first. When the confidence bounds on the risk differences hold
simultaneously for all pairs of predictors in the permitted
finite family, the risk of the predictor returned by the
second rule exceeds that of the predictor returned by the
first rule by at most the requested reduction
(Section~\ref{sec:same-release-selection}). Thus, even when the requested risk reduction cannot be ruled
out for the predictor fitted on public data, the second rule
can avoid accessing the reserved records if that reduction
can be ruled out for the predictor fitted from the assessment
counts.

In a simulation with a fixed pool of $100{,}000$ synthetic records,
we examine how the benefit of further training depends on the
assessment sample size (Section~\ref{subsec:synthetic-reuse}).
With $50$ assessment records, fitting a predictor on the remaining
records instead of using the predictor fitted from the assessment
counts reduces the average risk from $0.259166$ to $0.242$ over
$1000$ paired runs. With $5000$, $20{,}000$, and $50{,}000$
assessment records, the predictor fitted from the assessment
counts attains the minimum risk in the permitted finite family
in every reported run.

We apply the proposed framework to a fixed pool of $161{,}012$
records from the Covertype dataset
\parencite{blackard1998covertype}. We define risk under the uniform distribution over the entire
pool. Using $100{,}000$ assessment records drawn uniformly
without replacement from this pool, we bound the largest risk
reduction attainable relative to a predictor fitted on public
data. Using public data, we fit a logistic regression model to
estimate the log-odds that a forest cell has cover type~2
(Lodgepole Pine). We construct a partition tree whose splits
compare the discretized estimates of these log-odds with
thresholds learned from the same public data. Each pruning
that retains at most four leaves defines a permitted summary.
The comparison covers all predictors that use one of these
summaries and satisfy pure local differential privacy with
budget $\varepsilon=\log 4$.
We obtain an upper confidence bound of $0.00603608$ on the
largest risk reduction attainable by any of these predictors
relative to the predictor fitted on public data. The bound
accounts for the error introduced by discretizing the decoder
values and has coverage of at least $95\%$.
Since this bound is below the requested reduction of $0.01$,
the procedure retains the predictor fitted on public data without
processing the $61{,}012$ records reserved for further training.
In a retrospective analysis, we also fit a predictor using
the differentially private counts released for the assessment
sample. For every input, this predictor and the predictor
fitted on public data yield identical distributions of
predictions. The upper confidence bound on the largest risk
reduction attainable relative to either predictor is
$0.00603608$ (Section~\ref{sec:application}).

%% file: sections/02_formulation.tex
\section{Problem Formulation}
\label{sec:formulation}

We use the minimum expected squared prediction error within
a permitted family of predictors as a benchmark for two
comparisons. First, we assess how much the expected squared
prediction error of a predictor learned from protected records
exceeds this minimum. Second, we assess how much the expected
squared prediction error of an existing predictor can be
reduced by selecting another predictor from the same family.
Both comparisons require us to specify the permitted predictors
and the privacy requirements for training, assessment, and
prediction.

\subsection{Randomized prediction and privacy}

We seek to predict a scalar target $Y\in[0,1]$ from the representation
$H=f(X)$ of an input $X$. The encoder $f$ is public, measurable, and
fixed independently of the protected records. We access $f$ only through
the representation values it produces. Let $\mathcal H$ be the
representation space, assumed to be a standard Borel space, and let
$P$ denote the joint distribution of $(H,Y)$. A predictor $\theta$ consists of a randomization mechanism, called a
\emph{channel}, and a decoder. Given $H=h$, the channel $Q_\theta$
draws an output $Z$ from the probability distribution
$Q_\theta(\cdot\mid h)$ on a measurable space $\mathcal Z$ that may
depend on $\theta$. The decoder $g_\theta:\mathcal Z\to[0,1]$ maps
$Z$ to the prediction $g_\theta(Z)$. We assume that $g_\theta$ is
measurable and that $Q_\theta(B\mid h)$ is measurable in $h$ for each
measurable $B\subseteq\mathcal Z$. We evaluate $\theta$ on a new pair $(H,Y)\sim P$ independent of the
data and randomness used to fit the predictor. Since the channel uses
only the representation, $Z$ is conditionally independent of $Y$ given
$H$ and $\theta$. For a fixed record $(h,y)$, we average the squared
prediction error over $Z$ to obtain the loss $\ell_\theta(h,y)$.
Averaging this loss over $(H,Y)$ gives the risk $R_P(\theta)$. Thus
\begin{equation}\label{eq:risk}
  \ell_\theta(h,y)=\int_{\mathcal Z}(y-g_\theta(z))^2\,Q_\theta(dz\mid h),
  \qquad R_P(\theta)=\E_{(H,Y)\sim P}[\ell_\theta(H,Y)].
\end{equation}
For a fixed predictor, the loss on each assessment record is therefore
a deterministic value in $[0,1]$. We write $R(\theta)$ when $P$ is clear from the context. For the population results in Sections~\ref{sec:learning}
and~\ref{sec:certificates}, we draw $n_{\rt}\ge 1$ training records
and $n_{\ra}\ge 1$ assessment records independently from $P$. We fix
the sample sizes and each record's role before observing the records.
We fit the predictor on the training sample and assess its risk on the
independent assessment sample. In Section~\ref{sec:training-gate}, we
instead sample assessment records uniformly without replacement from a
fixed finite pool and reserve the remaining records for further training.

To protect the training and assessment records, we require the joint
release of the statistics, predictor, risk bounds, and decision about
further training to satisfy pure central differential privacy
\parencite{dworkroth2014}. Two datasets $S$ and $S'$ are neighbors if
they differ by replacement of one complete record $(H_i,Y_i)$ without
changing its role. For $\alpha\ge 0$, a randomized mechanism $\mathcal M$
satisfies pure $\alpha$-central differential privacy if, for all
neighboring $S,S'$ and every measurable set $E$ of possible outputs,
\[
  \Prb\{\mathcal M(S)\in E\}\le e^\alpha\Prb\{\mathcal M(S')\in E\}.
\]
The probabilities are over the randomness of $\mathcal M$. We denote
the training and assessment privacy budgets by $\alpha_{\rt}$ and
$\alpha_{\ra}$, respectively. At prediction time, we protect the representation of each new input.
For $\varepsilon\ge 0$, the channel of every released predictor $\theta$
must satisfy pure $\varepsilon$-local differential privacy. For all
$h,h'\in\mathcal H$ and every measurable $B\subseteq\mathcal Z$,
\begin{equation}\label{eq:localprivacy}
  Q_\theta(B\mid h)\le e^\varepsilon Q_\theta(B\mid h').
\end{equation}
The guarantee holds whether we release
$Z$ or its decoded value $g_\theta(Z)$. If we release several outputs
for the same input, we must account for their joint privacy loss.

\subsection{Learning a summary from a public partition tree}
\label{subsec:publiccontract}

We use a partition tree to specify which representation values the
learner can group together. Let $\cT$ be a finite rooted binary tree
in which each internal node has two children. The root represents
$\mathcal H$. At each internal node $v$, a public measurable binary
predicate defined on all of $\mathcal H$ divides the region $C_v$
into the regions of the two children. Each $h\in\mathcal H$ reaches
a unique leaf. We call the leaves of the unpruned tree the
\emph{finest leaves}. Let $N$ be the number of nodes, $D$ the number
of finest leaves, and $L$ the largest number of edges on a path from
the root to a leaf. The path followed by each representation value $h\in\mathcal H$
therefore contains at most $d=L+1$ nodes. Pruning $\cT$ allows the learner to obtain a coarser partition
of $\mathcal H$. To construct a pruned tree $\pi$, we retain
the root of $\cT$. At each retained internal node $v$ of
$\cT$, we either retain both children or make $v$ a leaf
of $\pi$. In the latter case, we merge the regions of all
finest leaves in the subtree rooted at $v$ into a single
region $C_v$. We write $v\in\pi$ when $v$ is a leaf of
$\pi$. The summary map $T_\pi$ assigns to each
$h\in\mathcal H$ the unique leaf $v\in\pi$ such that
$h\in C_v$. Thus $T_\pi(H)$ identifies the region containing
the representation. For a public integer $m$ with
$1\le m\le D$, let $\cP_m$ denote the set of all such
pruned trees with at most $m$ leaves. A pruned tree with
$s$ leaves defines a summary that takes at most $s$ distinct
values because some leaf regions may be empty.

For a fixed public partition tree $\cT$, learning the summary
map $T_\pi$ amounts to selecting a pruned tree $\pi\in\cP_m$.
The tree and its predicates are fixed independently of the protected
records, as are any normalizations, projections, kernels, reference
sets, and thresholds used to evaluate the predicates. In Sections~\ref{sec:construction}--\ref{sec:certificates},
we use differentially private training statistics to select
the pruned tree $\pi$ and fix the resulting summary map
$T_\pi$ before assessment. Learning the predicates from protected records
would require a separate private learning procedure and an assessment
that accounts for their selection.

For a given pruned tree $\pi\in\cP_m$, we construct a predictor
that uses the summary $T_\pi(H)$ to predict $Y$ while satisfying
the local privacy requirement in~\eqref{eq:localprivacy}.
Let $\cG$ be a nonempty finite public catalog of decoders.
Each decoder $g\in\cG$ is specified by an ordered list of
prediction values $g=(g_1,\ldots,g_k)$, called a \emph{codebook},
where $k\ge 1$ and $0\le g_1\le\cdots\le g_k\le 1$.
Repeated prediction values are allowed. The decoder maps each
index $z\in[k]=\{1,\ldots,k\}$ to the prediction $g_z$.
For a given codebook $g$, we assign an index $a_v\in[k]$ to
every leaf $v\in\pi$, including leaves whose regions are empty
or have probability zero under $P$. We denote this assignment
by $a=(a_v)_{v\in\pi}$. For a representation value
$h\in\mathcal H$ with $T_\pi(h)=v$, the channel applies
randomized response to the index $a_v$ following
\textcite{privacy2026}. With $r=e^\varepsilon$, the probability that the channel
outputs the index $z$ given $H=h$ is
\begin{equation}\label{eq:rr}
  Q_{\pi,a,g}(z\mid h)
  =\frac{1+(r-1)\ind\{z=a_v\}}{k+r-1},\qquad z\in[k].
\end{equation}
For each $z\in[k]$, this probability is $r/(k+r-1)$
if $z=a_v$ and $1/(k+r-1)$ otherwise. Hence, for any two
representation values $h,h'\in\mathcal H$,
$Q_{\pi,a,g}(z\mid h)\le r Q_{\pi,a,g}(z\mid h')$.
Summing this inequality over $z\in B$ establishes
\eqref{eq:localprivacy} for every $B\subseteq[k]$. The channel in~\eqref{eq:rr} and the decoder $g$ together
define a predictor $\theta=(\pi,a,g)$. For each pruned tree
$\pi\in\cP_m$ and each decoder $g\in\cG$ with $k$ codebook
entries, we allow every assignment $a$ of indices in $[k]$
to the leaves of $\pi$. We denote the finite family of all
such predictors by $\cF=\cF(\cT,m,\cG,\varepsilon)$.
Before accessing any protected records, we fix the public
encoder $f$, the partition tree $\cT$, the leaf limit $m$,
the decoder catalog $\cG$, the privacy budgets, and the
rules for resolving ties. We refer to these specifications
collectively as the \emph{public contract}. To learn a
predictor in $\cF$, we jointly select the pruned tree $\pi$,
the index assignment $a$, and the decoder $g$.

Appendix~\ref{subsec:kahm} illustrates how to define public
split predicates using the Kernel Affine Hull Machine (KAHM).

\subsection{Minimum risk and attainable improvements}

Let $\Rstar=\min_{\theta\in\cF}R(\theta)$ be the minimum risk
attainable within the permitted family $\cF$. The largest risk
reduction attainable within $\cF$ relative to an existing
predictor $\theta_0\in\cF$ is
\[
  R(\theta_0)-\Rstar
  =\max_{\theta\in\cF}\{R(\theta_0)-R(\theta)\}.
\]
If an upper confidence bound on this difference is strictly below
the requested reduction $\gamma>0$, we can rule out, at the stated
confidence level, a risk reduction of at least $\gamma$ by any
training procedure that returns a predictor in $\cF$.

For a learned predictor $\hat\theta\in\cF$, the difference
$R(\hat\theta)-\Rstar$ is its excess risk within $\cF$. To compare
$\hat\theta$ with optimal private prediction from $H$, we must also
account for the effects of summarizing $H$ and restricting the
decoder catalog. We therefore consider both the original
representation and each permitted summary under the same local
privacy budget. For $A=H$ or $A=T_\pi(H)$ with $\pi\in\cP_m$,
let $R_P(Q,g)$ denote the risk in~\eqref{eq:risk} evaluated under
the joint distribution of $(A,Y)$ induced by $P$. We define
\begin{equation}\label{eq:continuousfamily}
  V_\varepsilon(P;A)=\inf_{Q,g} R_P(Q,g),
  \qquad
  \Wstar=\min_{\pi\in\cP_m}V_\varepsilon(P;T_\pi),
\end{equation}
where $V_\varepsilon(P;T_\pi)$ abbreviates
$V_\varepsilon(P;T_\pi(H))$. The infimum ranges over all measurable
channels $Q$ satisfying~\eqref{eq:localprivacy} on the input space
of $A$ and all measurable decoders $g$ with values in $[0,1]$.
The output space may vary with the channel. For
$0<\varepsilon<\infty$, \textcite{privacy2026} show that a finite
codebook suffices to attain the infimum. This codebook need not
belong to $\cG$. At $\varepsilon=0$, the channel output is
independent of the input, and the constant prediction $\E[Y]$
minimizes the expected squared error.

A predictor given $H$ can compute any permitted summary $T_\pi(H)$
and then apply the channel and decoder defined for that summary.
This preserves both the prediction risk and the local privacy
guarantee. Every predictor in $\cF$, in turn, uses a permitted
summary and satisfies the same local privacy requirement. Hence
\[
  V_\varepsilon(P;H)\le\Wstar\le\Rstar\le R(\hat\theta).
\]
The difference $\Wstar-V_\varepsilon(P;H)$ measures how much
the minimum risk increases when we use the best permitted summary
in place of $H$. Restricting the predictor to $\cF$ increases
the minimum risk by a further $\Rstar-\Wstar$. The remaining
difference, $R(\hat\theta)-\Rstar$, measures the effect of learning
from protected records. Section~\ref{sec:learning} bounds all three
differences for a specified grid of decoder values. A smaller
leaf limit may increase the loss due to summarization while
reducing the number of training records needed to achieve a given
excess risk within the resulting family.

We now extend the comparison with $\theta_0$ to a nonempty baseline
class $\cB$ under the same evaluation distribution, loss, local privacy
budget, and resource constraints. Let
$R^*_{\cB}=\inf_{\theta\in\cB}R(\theta)$. Following
\textcite{certificates2026}, we distinguish the \emph{feasible gain}
$R^*_{\cB}-R(\hat\theta)$ achieved by the learned predictor from
the \emph{class gain} $R^*_{\cB}-\Rstar$, the largest gain attainable
within $\cF$. For $\cB=\{\theta_0\}$, the class gain reduces to
$R(\theta_0)-\Rstar$. Allowing all locally private predictors on
the permitted summaries under the same privacy budget gives the
class gain $R^*_{\cB}-\Wstar$.
If a baseline learning algorithm returns $\hat\theta_B\in\cB$,
we define the \emph{program gain} as the difference between the
risks of the two fitted predictors,
\[
  R(\hat\theta_B)-R(\hat\theta)
  =\bigl[R(\hat\theta_B)-R^*_{\cB}\bigr]
   +\bigl[R^*_{\cB}-R(\hat\theta)\bigr].
\]
The first term is the excess risk of the fitted baseline predictor
within $\cB$ and is nonnegative. The second is the feasible gain.
Thus $\hat\theta$ can have lower risk than $\hat\theta_B$ even
when its risk is at least $R^*_{\cB}$.

The choice of baseline also determines which statistics we need
for assessment. If $\cB$ is a publicly specified subfamily of
$\cF$, the same privately released node statistics suffice to
assess both families. Section~\ref{sec:validation} illustrates
this case by comparing finer partitions with a one-leaf tree
whose minimum risk is attained by the constant prediction $1/2$.
If the baseline uses a different tree, we must account for any
additional statistics in a separate or joint private release.
In Section~\ref{sec:application}, we jointly release statistics
for two public trees. One splits on a logistic regression score,
and the other can split on any of the original input coordinates.

We next show how to minimize the sum of the noisy leaf contributions
over $\cF$ using a single private release of node statistics for
the public tree.

%% file: sections/03_construction.tex
\section{Private Statistics and Optimal Pruning of the Public Tree}
\label{sec:construction}

We show that the empirical risk of a predictor
$\theta=(\pi,a,g)\in\cF$ decomposes into a term common to
all predictors in $\cF$ and a sum of contributions from the
leaves of the pruned tree $\pi$. Each leaf's contribution
depends on the training sample only through two statistics
computed at that leaf. Since every leaf of a permitted pruned
tree is a node of the public tree $\cT$, computing these two
statistics at every node suffices to compare the empirical
risks of all predictors in $\cF$. A dynamic program uses a
single differentially private release of these statistics
to select the pruned tree $\pi$, the index assignment $a$,
and the decoder $g$.

\subsection{Expected loss and sufficient statistics}

For each codebook $g=(g_1,\ldots,g_k)\in\cG$ and each index
$j\in[k]$, we denote by $\mu_{gj}$ and $\nu_{gj}$ the first
and second moments, respectively, of the prediction $g_Z$
when the channel applies randomized response to the index $j$. We compute these moments
by summing over the $k$ possible outputs in~\eqref{eq:rr} and
define $w_{gj}$ by
\begin{equation}\label{eq:moments}
  \mu_{gj}=\frac{\sum_{z=1}^k g_z+(r-1)g_j}{k+r-1},\qquad
  \nu_{gj}=\frac{\sum_{z=1}^k g_z^2+(r-1)g_j^2}{k+r-1},\qquad
  w_{gj}=\nu_{gj}-2\mu_{gj}.
\end{equation}
For a record $(h,y)$ with $T_\pi(h)=v$, the channel randomizes
the index $a_v$ assigned to leaf $v$. Following
\textcite[Section~4.2]{privacy2026}, we expand the square
in~\eqref{eq:risk} and average over $Z$ to obtain
\begin{equation}\label{eq:lossdecomp}
  \ell_{\pi,a,g}(h,y)=y^2-2y\mu_{ga_v}+\nu_{ga_v}
  =y^2+\nu_{ga_v}(1-y)+w_{ga_v}y.
\end{equation}
Since $g_Z\in[0,1]$, we have $0\le\nu_{gj}\le1$. Averaging
$-1\le g_Z^2-2g_Z\le0$ over $Z$ gives $-1\le w_{gj}\le0$. Hence
$\nu_{gj}+|w_{gj}|=2\mu_{gj}\le2$. This bound controls the effect
of noise in the two statistics used to compute each leaf's
contribution to the empirical risk. For a sample
$S=((H_i,Y_i))_{i=1}^n$, we define the statistics
$A_v,B_v$ at each node $v$ of $\cT$ and the empirical second
moment $T$ of the targets by
\begin{equation}\label{eq:statistics}
  A_v=\frac1n\sum_{i=1}^n(1-Y_i)\ind\{H_i\in C_v\},\quad
  B_v=\frac1n\sum_{i=1}^n Y_i\ind\{H_i\in C_v\},\quad
  T=\frac1n\sum_{i=1}^n Y_i^2.
\end{equation}
Here $n(A_v+B_v)$ is the number of records with $H_i\in C_v$,
and $nB_v$ is the sum of their targets. Since each representation
reaches exactly one leaf of $\pi$, averaging~\eqref{eq:lossdecomp}
over $S$ gives the empirical risk
\begin{equation}\label{eq:empiricalobjective}
  \widehat R_S(\pi,a,g)
  =\frac1n\sum_{i=1}^n\ell_{\pi,a,g}(H_i,Y_i)
  =T+\sum_{v\in\pi}\bigl(\nu_{ga_v}A_v+w_{ga_v}B_v\bigr).
\end{equation}
We call the sum over leaves in~\eqref{eq:empiricalobjective} the
\emph{reduced objective}. Since $T$ is common to all predictors
in $\cF$, we can omit it from the private training release
without changing the set of minimizers. We include it in the
private assessment release to estimate the risk of the selected
predictor and the minimum risk in $\cF$. To determine how much noise to add to each vector of statistics,
we bound its $\ell_1$ sensitivity, defined as the supremum of the
$\ell_1$ distance between its values on neighboring samples.
\begin{proposition}[Complete-record sensitivity]\label{prop:sensitivity}
Under replacement of one complete record, the $\ell_1$ sensitivity
of the vector $(A_v,B_v)_{v\in\cT}$ is at most $2d/n$.
When we include $T$, the $\ell_1$ sensitivity is at most
$(2d+1)/n$. For any $\alpha>0$, adding independent centered Laplace noise to
each coordinate gives a release satisfying pure $\alpha$-central
differential privacy. The noise scale is $2d/(n\alpha)$ for the
node statistics alone and $(2d+1)/(n\alpha)$ when the release
includes $T$.
\end{proposition}
\begin{proof}
Let $u(h,y)$ denote the contribution of a record $(h,y)$
to the vector $(A_v,B_v)_{v\in\cT}$. Since the record
contributes $(1-y,y)/n$ at each of at most $d=L+1$ nodes
and zero elsewhere, we have $\|u(h,y)\|_1\le d/n$.
Replacing $(h,y)$ by $(h',y')$ therefore gives
\[
  \|u(h,y)-u(h',y')\|_1
  \le\|u(h,y)\|_1+\|u(h',y')\|_1
  \le\frac{2d}{n}.
\]
Including $T$ increases the $\ell_1$ distance by
$|y^2-(y')^2|/n\le1/n$, giving the sensitivity bound
$(2d+1)/n$. Let $s(S)$ denote either the vector of node statistics
$(A_v,B_v)_{v\in\cT}$ or the same vector with $T$ appended.
Let $\Delta$ denote the corresponding $\ell_1$ sensitivity
bound and set $b=\Delta/\alpha$. For a fixed sample $S$, let $p_S$ denote the joint probability
density of the vector obtained by adding independent centered
Laplace noise of scale $b$ to each entry of $s(S)$.
For neighboring samples $S$ and $S'$ and every output $x$,
the independence of the noise draws and the triangle
inequality give
\[
  \frac{p_S(x)}{p_{S'}(x)}
  =\exp\!\left(\frac{\|x-s(S')\|_1-\|x-s(S)\|_1}{b}\right)
  \le\exp\!\left(\frac{\|s(S)-s(S')\|_1}{b}\right)
  \le e^\alpha.
\]
Integrating $p_S(x)\le e^\alpha p_{S'}(x)$ over any measurable
set of outputs proves the privacy guarantee.
\end{proof}
As in the release of hierarchical histograms
\parencite[Section~4]{HayEtAl2009}, the $\ell_1$ sensitivity
bound for the vector of node statistics depends on the maximum
number of nodes to which a single record contributes. When we
release the statistics for all nodes, each record contributes
to at most $d=L+1$ nodes, giving a sensitivity bound of $2d/n$.
If we release the statistics only for the finest leaves, each
record contributes to exactly one leaf, giving a sensitivity
bound of $2/n$. To estimate $A_v$ and $B_v$ at an internal
node $v$, we then sum the corresponding released statistics
over all finest leaves in the subtree rooted at $v$. These
sums also include the noise added to each of those leaves
(Section~\ref{sec:alternativerelease}).

\subsection{Optimization over prunings, assignments, and decoders}

We denote the privately released values of $A_v$ and $B_v$
by $\widetilde A_v$ and $\widetilde B_v$, respectively.
Substituting these values in the sum over leaves
in~\eqref{eq:empiricalobjective} gives the
\emph{noisy reduced objective}
\[
  \sum_{v\in\pi}
  \bigl(\nu_{ga_v}\widetilde A_v+w_{ga_v}\widetilde B_v\bigr).
\]
For a fixed pruned tree $\pi\in\cP_m$ and a fixed codebook
$g=(g_1,\ldots,g_k)\in\cG$, the index $a_v$ assigned to
leaf $v$ affects only the contribution of that leaf to the
noisy reduced objective. Since $\cF$ permits every assignment
of indices to the leaves of $\pi$, we can minimize the
contribution of each leaf independently of the assignments
to the other leaves. Thus, if we retain node $v$ as a leaf,
its minimum contribution is
\begin{equation}\label{eq:leafcost}
  c_g(v)=\min_{j\in[k]}
  \{\nu_{gj}\widetilde A_v+w_{gj}\widetilde B_v\}.
\end{equation}
For each node $v$ of $\cT$, we consider all prunings $\pi_v$
of the subtree rooted at $v$. For a fixed codebook $g$ and
an integer $1\le s\le m$, we denote by $F_g(v,s)$ the minimum
of $\sum_{u\in\pi_v}c_g(u)$ over all such prunings with exactly
$s$ leaves. We set $F_g(v,s)=+\infty$ if no such pruning
exists. A pruning with exactly one leaf retains only $v$,
so $F_g(v,1)=c_g(v)$. If $v$ is a finest leaf, $s=1$ is the
only feasible leaf count. If $v$ is an internal node, every
pruning with $s\ge2$ leaves retains both children $v_0$ and
$v_1$. Assigning $t$ leaves to the subtree rooted at $v_0$
leaves $s-t$ leaves for the subtree rooted at $v_1$.
For each feasible choice of $t$, we can minimize the costs
of the two subtrees independently. Since these costs add,
minimizing their sum over all possible allocations of the
$s$ leaves gives
\begin{equation}\label{eq:dp}
  F_g(v,s)=\min_{1\le t<s}
  \{F_g(v_0,t)+F_g(v_1,s-t)\},\qquad 2\le s\le m.
\end{equation}
For each codebook $g\in\cG$, we compute $F_g(v,s)$ from
the finest leaves to the root. For each feasible pair
$(v,s)$, we store the smallest minimizing index $j$
in~\eqref{eq:leafcost} if $s=1$ and the smallest minimizing
value of $t$ in~\eqref{eq:dp} if $s\ge2$. We then minimize
$F_g(\mathrm{root},s)$ over all codebooks $g\in\cG$ and
leaf counts $1\le s\le m$. We resolve ties by selecting
the smallest leaf count and, among the remaining minimizers,
the codebook that appears first in the public catalog.
Starting at the root with the selected codebook and leaf
count, we use the stored values of $t$ to determine which
nodes to retain and the stored indices $j$ to determine
the assignment to each retained leaf. We denote the
selected predictor by $\hat\theta$.

\begin{proposition}[Exact minimization and computational cost]
\label{prop:optimization}
For any real values of the released node statistics, the
dynamic program returns, in exact arithmetic, a minimizer
of the noisy reduced objective over $\cF$. Let $J=|\cG|$
and let $k_g$ denote the number of entries in codebook
$g\in\cG$. Computing the node statistics from $n$ records
and selecting a predictor from $\cF$ require
\begin{equation}\label{eq:cost}
  O\biggl(nd+N\sum_{g\in\cG}k_g+JNm^2\biggr)
\end{equation}
operations, where each arithmetic operation, comparison,
and node update has unit cost. This count excludes the
costs of evaluating the encoder and the split predicates,
generating the noise, and the bit complexity of rational
arithmetic. When we process one codebook at a time, the
dynamic program requires $O(Nm)$ storage. For each new
input, the selected predictor evaluates at most $L$ split
predicates, draws an output index $Z$ according to
\eqref{eq:rr}, and applies the selected decoder to $Z$.
\end{proposition}

Appendix~\ref{app:pruning-proof} proves Proposition~\ref{prop:optimization}.

For a fixed codebook $g$, the recurrence in~\eqref{eq:dp}
applies the dynamic programming approach described by
\textcite[Section~VI-A]{ScottNowak2006} and
\textcite[Theorems~4.6--4.7]{VanDerLindenEtAl2023}
to minimizing the sum of the leaf costs in~\eqref{eq:leafcost}
for a prescribed number of leaves. For assessment, we use a single noisy estimate $\widetilde T$
of the empirical second moment $T$ defined in~\eqref{eq:statistics}.
Adding $\widetilde T$ to the noisy reduced objective for every
predictor in $\cF$ preserves all pairwise differences in objective
values and hence leaves the set of minimizers unchanged. Suppose
instead that we add independent noise $E_v$ to the normalized
sum of squared targets at each node $v$. Since each assessment
record reaches exactly one leaf of a pruned tree $\pi$, summing
the noisy values over its leaves gives
\[
  \sum_{v\in\pi}\left(
  \frac1n\sum_{i:H_i\in C_v}Y_i^2+E_v\right)
  =T+\sum_{v\in\pi}E_v.
\]
The sum of the noise terms can differ across prunings and
therefore change which predictors minimize the noisy
assessment risk.

\subsection{Training and independent assessment}

We draw independent training and assessment samples of sizes
$n_{\rt}$ and $n_{\ra}$, respectively, from $P$ as specified
in Section~\ref{sec:formulation}. We assume that the training
and assessment privacy budgets satisfy $\alpha_{\rt}>0$ and
$\alpha_{\ra}>0$. The noise draws for the two releases are
independent of each other and of both samples. The steps below
use one release per sample. If assessing $\cB$ requires
additional releases from a sample, we divide that sample's
privacy budget among all its releases. We use the amount
allocated to each release to compute its noise scale and
error bounds.
\begin{enumerate}
\item Before accessing any protected records, we fix the
public contract, the baseline class $\cB$, the requested
gain $\gamma\ge0$, and the allocation of failure probabilities.
For each codebook $g\in\cG$, we compute the moments
in~\eqref{eq:moments}.

\item For each node $v$ of the public tree $\cT$, we compute
$A_v$ and $B_v$ from the training sample using
\eqref{eq:statistics}. We release these statistics using
the Laplace mechanism in Proposition~\ref{prop:sensitivity}
with privacy budget $\alpha_{\rt}$.

\item Using the released training statistics, we minimize
the noisy reduced objective over $\cF$ by applying
\eqref{eq:leafcost} and~\eqref{eq:dp}. We fix the selected
predictor $\hat\theta$ before assessment. For approximate
minimization, we record a verified upper bound on the
difference between the noisy reduced objective at
$\hat\theta$ and its minimum over $\cF$.

\item We compute the node statistics and the empirical
second moment $T$ from the assessment sample and release
them jointly using Proposition~\ref{prop:sensitivity} with
privacy budget $\alpha_{\ra}$. Using the released assessment
statistics, we evaluate the noisy reduced objective at
$\hat\theta$ and use the dynamic program to compute its
minimum over $\cF$. Adding the common noisy second moment
$\widetilde T$ to each value gives the noisy assessment
risk of $\hat\theta$ and the minimum noisy assessment risk
over $\cF$, respectively.

\item We compute an upper confidence bound on $R(\hat\theta)$,
a lower confidence bound on $\Rstar$, and lower and upper
confidence bounds on $R^*_{\cB}$. We account for any additional
private releases required to assess the baseline class and
for any errors due to decoder discretization, target
quantization, or numerical computation. We then apply the
decision rules in Section~\ref{sec:certificates} to determine
whether the requested gain can be certified or excluded
or whether the comparison remains unresolved.

\item We report the selected predictor, privately released
statistics, risk bounds, and the outcome of the comparison.
For each new input, the channel applies randomized response
according to~\eqref{eq:rr} to the index assigned to the
leaf reached by its representation. We release the
randomized index $Z$ or its decoded value.
\end{enumerate}
Evaluating additional prunings using only the privately
released statistics and public information is postprocessing
and incurs no additional privacy cost.

%% file: sections/04_learning.tex
\section{Excess Risk and the Cost of Summarization}
\label{sec:learning}
We compare the risk of the predictor $\hat\theta$ selected in
Section~\ref{sec:construction} with the minimum risk attainable
from the original representation $H$ under the same local
privacy budget $\varepsilon$. Using the minimum risks defined
in Section~\ref{sec:formulation}, we decompose the difference as
\[
  R(\hat\theta)-V_\varepsilon(P;H)
  =\bigl[R(\hat\theta)-\Rstar\bigr]
   +\bigl[\Rstar-\Wstar\bigr]
   +\bigl[\Wstar-V_\varepsilon(P;H)\bigr].
\]
The first term is the excess risk of $\hat\theta$ within $\cF$.
The second term measures the increase in minimum risk when we
restrict the locally private predictors based on the permitted
summaries to those in $\cF$. The third term measures the
increase in minimum risk when we use the best permitted summary
in place of $H$. We derive an upper bound for each term.
\subsection{Learning within the finite family}
We use the same training sample to select $\hat\theta$ and
to compute its empirical risk. To account for this dependence,
we bound the absolute difference between empirical risk and
population risk simultaneously for all predictors in $\cF$. We first determine how many predictors $\cF$ can contain. Each pruned tree with $s$ leaves is an ordered full binary tree
with $s-1$ internal nodes. The number of possible shapes of such a tree is
$\Cat_{s-1}$, where $\Cat_j=(j+1)^{-1}\binom{2j}{j}$
is the $j$th Catalan number
\parencite[Exercise~6.19(d)]{Stanley1999}. 
For each node in a given tree shape, the sequence of left
and right edges from the root specifies its position in
$\cT$. Since pruning only removes nodes, a finest leaf of $\cT$
cannot become an internal node. Thus, if an internal node
of the prescribed tree shape corresponds to a finest leaf
of $\cT$, no pruning of $\cT$ can have that shape. If every internal node of the prescribed tree shape
corresponds to an internal node of $\cT$, exactly one
pruning of $\cT$ has that shape. For a
codebook $g\in\cG$ with $k_g$ entries, each of the $s$ leaves
can be assigned any of the $k_g$ indices. Hence there are
$k_g^s$ possible index assignments. Summing over all permitted
leaf counts and codebooks gives
\begin{equation}\label{eq:modelcount}
  |\cF|\le M_{\cF}
  =\sum_{g\in\cG}\sum_{s=1}^m\Cat_{s-1}k_g^s.
\end{equation}
To count the
permitted prunings exactly, let $p_v(s)$ denote the number
of prunings of the subtree rooted at $v$ with exactly $s$
leaves. Retaining $v$ as a leaf gives $p_v(1)=1$ at every
node. At a finest leaf, $p_v(s)=0$ for $s\ge2$. For an
internal node $v$ with children $v_0$ and $v_1$, each pruning
with $s\ge2$ leaves assigns $t$ leaves to the subtree rooted
at $v_0$ and $s-t$ leaves to the subtree rooted at $v_1$
for some $1\le t<s$. For each $t$, we can combine any of
the $p_{v_0}(t)$ prunings of the first subtree with any of
the $p_{v_1}(s-t)$ prunings of the second. Thus
\[
  p_v(s)=\sum_{t=1}^{s-1}p_{v_0}(t)p_{v_1}(s-t),
  \qquad 2\le s\le m.
\]
Replacing $\Cat_{s-1}$ by $p_{\mathrm{root}}(s)$
in~\eqref{eq:modelcount} gives the exact number of predictor
descriptions $(\pi,a,g)$. For a sample size $n\ge1$, an upper bound $M_0\ge1$ on the
number of predictors, and a failure probability
$\delta\in(0,1)$, we define
\begin{equation}\label{eq:sigma}
  \sigma(n,M_0,\delta)
  =\sqrt{\frac{\log(2M_0/\delta)}{2n}}.
\end{equation}
For a fixed predictor $\theta\in\cF$ and a sample
$S\sim P^n$, the losses $\ell_\theta(H_i,Y_i)$ are
independent, take values in $[0,1]$, and have mean
$R(\theta)$. Each loss in~\eqref{eq:risk} already averages
over the randomized output $Z$. By Hoeffding's inequality
\parencite{hoeffding1963}, for any $u>0$,
\[
  \Prb_{S\sim P^n}\!\left\{
    |\widehat R_S(\theta)-R(\theta)|>u
  \right\}\le 2e^{-2nu^2}.
\]
Taking $u=\sigma(n,M_{\cF},\delta)$ makes the right-hand
side equal to $\delta/M_{\cF}$. Since $|\cF|\le M_{\cF}$,
a union bound over all predictors in $\cF$ gives
\[
  \Prb_{S\sim P^n}\!\left\{
    \max_{\theta\in\cF}|\widehat R_S(\theta)-R(\theta)|
    >\sigma(n,M_{\cF},\delta)
  \right\}\le\delta.
\]

We next account for the effect of adding noise to the
training node statistics. For $\alpha_{\rt}>0$, we add
independent centered Laplace noise of scale
$b_{\rt}=2d/(n_{\rt}\alpha_{\rt})$ to each of the $2N$
training node statistics, as in
Proposition~\ref{prop:sensitivity}. We denote the reduced
objective computed from the training sample by
$\widehat L_{\rt}(\theta)$ and the noisy reduced objective
computed from the released statistics by
$\widetilde L_{\rt}(\theta)$. We allocate failure probabilities
$\delta_{\rt,s},\delta_{\rt,z}\in(0,1)$ to the sampling and
noise bounds, respectively, and define
\begin{equation}\label{eq:trainingerrors}
  \sigma_{\rt}=\sigma(n_{\rt},M_{\cF},\delta_{\rt,s}),\qquad
  \eta_{\rt}=2m b_{\rt}\log\frac{2N}{\delta_{\rt,z}},\qquad
  e_{\rt}=\sigma_{\rt}+\eta_{\rt}.
\end{equation}

\begin{theorem}[Excess risk after private selection]
\label{thm:selection}
Suppose we use the training procedure in
Section~\ref{sec:construction} with $\alpha_{\rt}>0$.
Suppose further that, for every training release, the
selected predictor $\hat\theta\in\cF$ satisfies
\[
  \widetilde L_{\rt}(\hat\theta)
  \le\min_{\theta\in\cF}\widetilde L_{\rt}(\theta)
     +\xi_{\rt},
\]
where $\xi_{\rt}\ge0$ is an upper bound on the optimization
error. With probability at least
$1-\delta_{\rt,s}-\delta_{\rt,z}$ over the training sample
and the Laplace noise,
\[
  R(\hat\theta)\le\Rstar+2e_{\rt}+\xi_{\rt}.
\]
For exact minimization, we can take $\xi_{\rt}=0$, which
gives
\begin{equation}\label{eq:selection}
  R(\hat\theta)\le\Rstar+2e_{\rt}.
\end{equation}
\end{theorem}
\begin{proof}
The noise $X$ added to each training node statistic follows
a centered Laplace distribution of scale $b_{\rt}$. Since
$\Prb\{|X|>u\}=\exp(-u/b_{\rt})$ for $u\ge0$, we have
\[
  \Prb\left\{
    |X|>b_{\rt}\log\frac{2N}{\delta_{\rt,z}}
  \right\}
  =\frac{\delta_{\rt,z}}{2N}.
\]
A union bound over the $2N$ training node statistics shows
that, with probability at least $1-\delta_{\rt,z}$, the
absolute error in every released statistic is at most
$b_{\rt}\log(2N/\delta_{\rt,z})$. Each pruned tree has at
most $m$ leaves, and the coefficients of the two statistics
at each leaf satisfy $\nu_{gj}+|w_{gj}|\le2$, as shown in
Section~\ref{sec:construction}. Hence, on this event, for
every $\theta=(\pi,a,g)\in\cF$,
\[
  |\widetilde L_{\rt}(\theta)-\widehat L_{\rt}(\theta)|
  \le b_{\rt}\log\frac{2N}{\delta_{\rt,z}}
       \sum_{v\in\pi}\bigl(\nu_{ga_v}+|w_{ga_v}|\bigr)
  \le 2m b_{\rt}\log\frac{2N}{\delta_{\rt,z}}
  =\eta_{\rt}.
\]
The sampling error bound established above gives
$|\widehat R_{\rt}(\theta)-R(\theta)|\le\sigma_{\rt}$
simultaneously for all $\theta\in\cF$ with probability
at least $1-\delta_{\rt,s}$. By the union bound, the probability that at least one of
the sampling and noise bounds fails is at most
$\delta_{\rt,s}+\delta_{\rt,z}$. Hence, with probability
at least $1-\delta_{\rt,s}-\delta_{\rt,z}$, both bounds
hold simultaneously for all $\theta\in\cF$. Since the empirical
training risk in~\eqref{eq:empiricalobjective} is
$\widehat R_{\rt}(\theta)=T+\widehat L_{\rt}(\theta)$,
on this event we have, for every $\theta\in\cF$,
\[
  |R(\theta)-T-\widetilde L_{\rt}(\theta)|
  \le |R(\theta)-\widehat R_{\rt}(\theta)|
     +|\widehat L_{\rt}(\theta)-\widetilde L_{\rt}(\theta)|
  \le\sigma_{\rt}+\eta_{\rt}=e_{\rt}.
\]
Let $\theta^*\in\cF$ be a predictor attaining the minimum
population risk $\Rstar$. By the assumption on the
optimization error,
$\widetilde L_{\rt}(\hat\theta)
\le\widetilde L_{\rt}(\theta^*)+\xi_{\rt}$.
Applying the preceding error bound to both $\hat\theta$
and $\theta^*$ gives
\[
  R(\hat\theta)
  \le T+\widetilde L_{\rt}(\hat\theta)+e_{\rt}
  \le T+\widetilde L_{\rt}(\theta^*)+\xi_{\rt}+e_{\rt} 
  \le R(\theta^*)+\xi_{\rt}+2e_{\rt}
  =\Rstar+2e_{\rt}+\xi_{\rt}.
\]
\end{proof}
\subsection{Decoder discretization and the best permitted summary}

To bound $\Rstar-\Wstar$, we construct a finite public catalog
that contains, for each permitted summary, a codebook obtained
by rounding the prediction values of an optimal decoder to
the nearest points on a finite grid. For integers $q,K\ge1$,
let $\cG_{q,K}$ denote the set of all nondecreasing codebooks
with at least one and at most $K$ entries from the grid
$\{0,1/q,\ldots,1\}$. We allow repeated entries because
distinct prediction values may be rounded to the same grid
point.

For $0<\varepsilon<\infty$ and each $\pi\in\cP_m$,
\textcite[Lemma~1(i)--(iv)]{privacy2026} show that
$V_\varepsilon(P;T_\pi)$ is attained by a predictor that
uses randomized response and a finite codebook. Let $k$
denote the length of this predictor's codebook. The predictor
assigns an index $a_v\in[k]$ to each leaf $v\in\pi$.
When $T_\pi(H)=v$, the channel applies randomized response
to $a_v$ according to~\eqref{eq:rr}. For each randomized
output $z\in[k]$, the decoder predicts $\E[Y\mid Z=z]$.
By parts~(iii) and~(iv) of the same lemma, we can choose
such an optimal predictor so that every index in $[k]$
is assigned to at least one leaf of positive probability
and the codebook length satisfies $k\le K_\varepsilon$,
where
\begin{equation}\label{eq:K}
  K_\varepsilon=\max\left\{2,
  \left\lceil\frac{e^{2\varepsilon}+3}{2}\right\rceil-1\right\}.
\end{equation}
Since every index is assigned to at least one leaf of
positive probability and each leaf has only one assigned
index, we have
\[
  k\le\bigl|\{v\in\pi:\Prb(T_\pi(H)=v)>0\}\bigr|\le m.
\]
Combining this inequality with $k\le K_\varepsilon$
shows that, for $\varepsilon>0$, the choice
$K=\min\{m,K_\varepsilon\}$ suffices for every permitted
summary. For $\varepsilon=0$, the local privacy constraint
in~\eqref{eq:localprivacy} makes the channel output $Z$
independent of the input. Hence $\E[Y\mid Z]=\E[Y]$,
and the constant prediction $\E[Y]$ attains
$V_0(P;T_\pi)$ for every $\pi\in\cP_m$. A codebook
with one entry therefore suffices, so we take $K=1$. The public leaf limit $m$ and the local privacy budget
$\varepsilon$ determine $K$. By choosing $q$ before
accessing any protected records, we also fix the entire
catalog $\cG_{q,K}$. A nondecreasing codebook of length $k$ is uniquely
determined by the number of times each of the $q+1$ grid
points occurs in the codebook. These $q+1$ counts are nonnegative integers whose sum
is $k$. By the stars-and-bars formula, the number of
such codebooks is $\binom{q+k}{k}$. When $\cG=\cG_{q,K}$, summing over all permitted codebook
lengths gives the total number of codebooks
\begin{equation}\label{eq:catalogcount}
  J=\sum_{k=1}^K\binom{q+k}{k}
   =\binom{q+K+1}{K}-1.
\end{equation}
By the binomial summation identity, the sum from $k=0$
to $K$ equals $\binom{q+K+1}{K}$. We subtract one
to exclude the empty codebook corresponding to $k=0$.
\begin{proposition}[Decoder discretization]\label{prop:grid}
Let $q\ge1$ be an integer. Suppose $\cG$ contains
$\cG_{q,K}$, where $K=\min\{m,K_\varepsilon\}$ for
$\varepsilon>0$ and $K=1$ for $\varepsilon=0$, with
$K_\varepsilon$ defined in~\eqref{eq:K}. Then
\begin{equation}\label{eq:grid}
  0\le\Rstar-\Wstar\le h_q,\qquad h_q=\frac1{4q^2}.
\end{equation}
\end{proposition}
\begin{proof}
Every predictor in $\cF$ uses a permitted summary and
satisfies the local privacy constraint
in~\eqref{eq:localprivacy}. Hence $\Wstar\le\Rstar$.
Since $\cP_m$ is finite, there exists a pruned tree
$\pi^*\in\cP_m$ such that
$V_\varepsilon(P;T_{\pi^*})=\Wstar$. For $\varepsilon>0$, we choose an optimal predictor
$(Q^*,g^*)$ for the summary $T_{\pi^*}$ as in
\textcite[Lemma~1(i)--(iv)]{privacy2026}. For
$\varepsilon=0$, we assign index $1$ to every leaf and
use the one-entry codebook $(\E[Y])$. In both cases,
the channel $Q^*$ applies randomized response according
to~\eqref{eq:rr}, the codebook $g^*$ has $k\le K$
entries, and
\[
  R_P(Q^*,g^*)=\Wstar,\qquad
  g^*(Z)=\E[Y\mid Z]\quad\text{almost surely}.
\]
We label the outputs so that $g_1^*\le\cdots\le g_k^*$.
We obtain the codebook $g^{\mathrm{grid}}$ by rounding
each entry of $g^*$ to the nearest point on the grid
$\{0,1/q,\ldots,1\}$, resolving ties in favor of the
smaller value. Rounding preserves the order of the entries
and changes each prediction by at most $1/(2q)$. Thus
\[
  g^{\mathrm{grid}}\in\cG_{q,K}\subseteq\cG,\qquad
  |g_z^{\mathrm{grid}}-g_z^*|\le\frac1{2q},
  \qquad z\in[k].
\]
We retain all $k$ entries, including repeated values,
and keep the index assigned to every leaf, including
leaves of probability zero. Since neither the number of
indices nor their assignment changes, the channel $Q^*$
in~\eqref{eq:rr} remains unchanged. Since $\cF$ permits
every index assignment, the rounded predictor
$(Q^*,g^{\mathrm{grid}})$ belongs to $\cF$. The two predictors therefore induce the same joint
distribution of $(Y,Z)$. Since
$\E[Y-g^*(Z)\mid Z]=0$, expanding the squared prediction
error and conditioning on $Z$ gives
\[
  \E[(Y-g^{\mathrm{grid}}(Z))^2\mid Z]
  =\E[(Y-g^*(Z))^2\mid Z]
   +(g^{\mathrm{grid}}(Z)-g^*(Z))^2.
\]
Taking expectations and using
$\Rstar\le R_P(Q^*,g^{\mathrm{grid}})$, we obtain
\[
  \Rstar-\Wstar
  \le R_P(Q^*,g^{\mathrm{grid}})-R_P(Q^*,g^*)
  =\E[(g^{\mathrm{grid}}(Z)-g^*(Z))^2]
  \le\frac1{4q^2}.
\]
\end{proof}
For each $\pi\in\cP_m$, we define the \emph{deficiency}
of the summary $T_\pi$ as the increase in minimum risk
when we use $T_\pi(H)$ in place of $H$ under the same
local privacy budget $\varepsilon$. Thus
\[
  \Delta_\varepsilon(T_\pi)
  =V_\varepsilon(P;T_\pi)-V_\varepsilon(P;H).
\]
By~\eqref{eq:continuousfamily}, the minimum deficiency
among all permitted summaries is
\[
  \min_{\pi\in\cP_m}\Delta_\varepsilon(T_\pi)
  =\Wstar-V_\varepsilon(P;H).
\]
By Theorem~\ref{thm:selection}, with probability at least
$1-\delta_{\rt,s}-\delta_{\rt,z}$ over the training sample
and the Laplace noise, the excess risk within $\cF$ satisfies
\[
  R(\hat\theta)-\Rstar\le 2e_{\rt}+\xi_{\rt}.
\]
If the public catalog $\cG$ contains $\cG_{q,K}$ with $K$
as specified in Proposition~\ref{prop:grid}, the increase
in minimum risk due to decoder discretization satisfies
\[
  \Rstar-\Wstar\le h_q.
\]
Adding these two inequalities and using the expression
for the minimum deficiency gives, with the same probability,
\begin{equation}\label{eq:adaptation}
\begin{aligned}
  R(\hat\theta)-V_\varepsilon(P;H)
  &=\bigl[R(\hat\theta)-\Rstar\bigr]
    +\bigl[\Rstar-\Wstar\bigr]
    +\bigl[\Wstar-V_\varepsilon(P;H)\bigr]\\
  &\le\min_{\pi\in\cP_m}\Delta_\varepsilon(T_\pi)
       +h_q+2e_{\rt}+\xi_{\rt}.
\end{aligned}
\end{equation}
We next relate the deficiency of a summary $T_\pi$ to
the accuracy with which we can reconstruct the conditional
target mean $M=\E[Y\mid H]$ from $T_\pi(H)$. Since the
summary identifies the leaf containing $H$, reconstructing
$M$ from the summary amounts to assigning a single value
to each leaf. Within each leaf of positive probability,
the value that minimizes the mean squared reconstruction
error is the conditional mean of $M$ in that leaf.
Since $T_\pi(H)$ is a function of $H$, the law of
iterated expectations gives
\[
  M_\pi=\E[M\mid T_\pi(H)]=\E[Y\mid T_\pi(H)].
\]
The minimum mean squared reconstruction error is therefore
\[
  v_\pi=\E[(M-M_\pi)^2].
\]
Let $a_\varepsilon=((r-1)/(r+1))^2$, where
$r=e^\varepsilon$. For $0<\varepsilon<\infty$, applying the first three
upper bounds in
\textcite[Theorem~6, Eq.~(5.7)]{privacy2026} to the
summary $T_\pi$ gives
\[
  \Delta_\varepsilon(T_\pi)
  \le\min\left\{
  \frac{a_\varepsilon}{4},\,
  a_\varepsilon\E|M-M_\pi|,\,
  6(a_\varepsilon v_\pi)^{2/3}\right\}.
\]
To express the second term in terms of the mean squared
reconstruction error $v_\pi$, we use the Cauchy--Schwarz
inequality
\[
  \E|M-M_\pi|
  \le\sqrt{\E[(M-M_\pi)^2]}=\sqrt{v_\pi}.
\]
Substituting this inequality into the preceding bound gives
\begin{equation}\label{eq:structure}
  \Delta_\varepsilon(T_\pi)\le\chi_\varepsilon(v_\pi),
  \qquad
  \chi_\varepsilon(v)=\min\left\{
  \frac{a_\varepsilon}{4},\,
  a_\varepsilon\sqrt{v},\,
  6(a_\varepsilon v)^{2/3}\right\}.
\end{equation}
For $\varepsilon=0$, the constant prediction $\E[Y]$
attains the same minimum risk for $H$ and for every
permitted summary. Hence $\Delta_0(T_\pi)=0$. Since
$a_0=0$, the bound in~\eqref{eq:structure} also holds
for $\varepsilon=0$.

%% file: sections/05_certificates.tex
\section{Confidence Bounds for Risk and Attainable Improvement}
\label{sec:certificates}

For a given predictor $\hat\theta\in\cF$, the largest
reduction in risk attainable within $\cF$ is
$R(\hat\theta)-\Rstar$. We use an independent assessment
sample to obtain simultaneous confidence bounds on
$R(\hat\theta)$ and $\Rstar$. Subtracting the lower bound
on $\Rstar$ from the upper bound on $R(\hat\theta)$ gives
an upper confidence bound on the attainable risk reduction. We also compare both risks with the infimum risk
$R^*_{\cB}$ over the baseline class $\cB$. For a requested
gain $\gamma\ge0$, we give conditions under which we can
certify that $\hat\theta$ achieves a gain of at least
$\gamma$ or rule out such a gain for every predictor
in $\cF$.

\subsection{Independent assessment}

The assessment sample consists of $n_{\ra}$ independent
records drawn from $P$. We select $\hat\theta\in\cF$
independently of the assessment sample and the noise added
to the assessment statistics. For example, $\hat\theta$
may be the predictor selected in
Section~\ref{sec:construction} or a predictor fitted on
public data. For each $\theta\in\cF$, let
$\widehat R_{\ra}(\theta)$ denote its empirical risk on
the assessment sample, as defined
in~\eqref{eq:empiricalobjective}. From the assessment sample, we compute the statistics
$A_v$ and $B_v$ at each node $v$ of $\cT$ and the
empirical second moment $T$ of the targets. For a privacy
budget $\alpha_{\ra}>0$, we release these $2N+1$
statistics jointly using Proposition~\ref{prop:sensitivity}.
We add independent centered Laplace noise of scale
$b_{\ra}=(2d+1)/(n_{\ra}\alpha_{\ra})$ to each statistic.
Let $\widetilde A_v$, $\widetilde B_v$, and $\widetilde T$
denote the released values of $A_v$, $B_v$, and $T$,
respectively. Substituting the released values
into~\eqref{eq:empiricalobjective} gives the noisy
assessment risk. For $\theta=(\pi,a,g)\in\cF$, we write
\begin{equation}\label{eq:assessrisk}
  \widetilde R_{\ra}(\theta)
  =\widetilde T+\sum_{v\in\pi}
    \bigl(\nu_{ga_v}\widetilde A_v
          +w_{ga_v}\widetilde B_v\bigr),
  \qquad
  \widetilde a_{\ra}
  =\min_{\theta\in\cF}\widetilde R_{\ra}(\theta).
\end{equation}
We compute $F_g(v,s)$ from the released assessment node
statistics using~\eqref{eq:leafcost} and~\eqref{eq:dp}.
Since $\widetilde T$ is the same for every predictor,
the minimum noisy assessment risk is
\[
  \widetilde a_{\ra}
  =\widetilde T+
    \min_{\substack{g\in\cG\\1\le s\le m}}
    F_g(\mathrm{root},s).
\]
For $\delta_{\ra,z}\in(0,1)$, let
$t=b_{\ra}\log((2N+1)/\delta_{\ra,z})$.
By the Laplace tail formula in the proof of
Theorem~\ref{thm:selection}, the probability that the
absolute noise added to any given assessment statistic
exceeds $t$ is $\delta_{\ra,z}/(2N+1)$. Applying the union
bound over the $2N+1$ assessment statistics shows that,
with probability at least $1-\delta_{\ra,z}$, the absolute
noise added to each statistic is at most $t$. On this event, the triangle inequality gives, for every
$\theta=(\pi,a,g)\in\cF$,
\[
  |\widetilde R_{\ra}(\theta)-\widehat R_{\ra}(\theta)|
  \le t\left(1+\sum_{v\in\pi}
       \bigl(\nu_{ga_v}+|w_{ga_v}|\bigr)\right)
  \le t(1+2|\pi|)
  \le (2m+1)t.
\]
The term $1$ in the parentheses accounts for the noise
added to $T$. The last two inequalities follow from
$\nu_{gj}+|w_{gj}|\le2$ and $|\pi|\le m$, respectively.
Thus,
\begin{equation}\label{eq:assessnoise}
  \max_{\theta\in\cF}
  |\widetilde R_{\ra}(\theta)-\widehat R_{\ra}(\theta)|
  \le\eta_{\ra},\qquad
  \eta_{\ra}=(2m+1)b_{\ra}
  \log\frac{2N+1}{\delta_{\ra,z}}.
\end{equation}
Let $a_{\ra}=\min_{\theta\in\cF}\widehat R_{\ra}(\theta)$
denote the minimum empirical risk on the assessment sample.
By~\eqref{eq:assessnoise}, for every $\theta\in\cF$,
\[
  \widehat R_{\ra}(\theta)-\eta_{\ra}
  \le\widetilde R_{\ra}(\theta)
  \le\widehat R_{\ra}(\theta)+\eta_{\ra}.
\]
Taking the minimum over $\theta\in\cF$ in all three
expressions gives
\[
  a_{\ra}-\eta_{\ra}
  \le\widetilde a_{\ra}
  \le a_{\ra}+\eta_{\ra},
\]
or equivalently,
$|\widetilde a_{\ra}-a_{\ra}|\le\eta_{\ra}$. The bound $\eta_{\ra}$ in~\eqref{eq:assessnoise} accounts
for the error introduced by the Laplace noise. To account
for the difference between empirical and population risks,
we use the one-sided Hoeffding inequality. For
$\delta\in(0,1)$, we define
\[
  \rho(\delta)=\sqrt{\frac{\log(1/\delta)}{2n_{\ra}}}.
\]
Since the squared loss lies in $[0,1]$, all population
risks lie in $[0,1]$. We therefore clip the confidence
bounds to this interval using
$\clip(x)=\min\{1,\max\{0,x\}\}$. We allocate failure probabilities $\delta_L,\delta_U\in(0,1)$
to the sampling bounds used to obtain a lower confidence
bound on $\Rstar$ and an upper confidence bound on
$R(\hat\theta)$, respectively. We define these confidence
bounds by
\begin{equation}\label{eq:endpoints}
  L_{\cF}=\clip\bigl(\widetilde a_{\ra}
             -\eta_{\ra}-\rho(\delta_L)\bigr),
  \qquad
  U_{\hat\theta}=\clip\bigl(\widetilde R_{\ra}(\hat\theta)
             +\eta_{\ra}+\rho(\delta_U)\bigr).
\end{equation}
If $\cG$ contains the grid catalog $\cG_{q,K}$ specified
in Proposition~\ref{prop:grid}, then
\[
  \Rstar-h_q\le\Wstar\le\Rstar,
  \qquad h_q=\frac{1}{4q^2}.
\]
We therefore subtract $h_q$ from the expression for
$L_{\cF}$ before clipping to obtain a lower confidence
bound on $\Wstar$,
\begin{equation}\label{eq:continuouslower}
  L_W=\clip\bigl(\widetilde a_{\ra}-\eta_{\ra}
                  -\rho(\delta_L)-h_q\bigr).
\end{equation}
\begin{theorem}[Risk bounds from independent assessment]
\label{thm:assessment}
Suppose we select $\hat\theta\in\cF$ using the training
release, public data, or both. We assume that the
training release and the public data are jointly
independent of the assessment sample and the Laplace
noise added to the assessment statistics. Conditional on the information
used to select $\hat\theta$, the bounds
\begin{equation}\label{eq:coverage}
  L_{\cF}\le\Rstar\le R(\hat\theta)\le U_{\hat\theta},
  \qquad L_W\le\Wstar
\end{equation}
hold simultaneously with probability at least
$1-\delta_{\ra,z}-\delta_L-\delta_U$ over the assessment
sample and the Laplace noise. The bound on $\Wstar$ requires that $\cG$ contain
the grid catalog $\cG_{q,K}$ specified in
Proposition~\ref{prop:grid}.
\end{theorem}
Appendix~\ref{app:assessment-proof} proves Theorem~\ref{thm:assessment}.

On the event in~\eqref{eq:coverage}, the largest reduction
in risk attainable within $\cF$ relative to $\hat\theta$
satisfies
\[
  R(\hat\theta)-\Rstar
  \le U_{\hat\theta}-L_{\cF}.
\]
If $U_{\hat\theta}-L_{\cF}<\gamma$, we can therefore
rule out a risk reduction of at least $\gamma$ within
$\cF$ at the confidence level guaranteed by
Theorem~\ref{thm:assessment}. If $\cG$ contains the grid catalog $\cG_{q,K}$ specified
in Proposition~\ref{prop:grid}, then, on the same event,
\[
  R(\hat\theta)-\Wstar
  \le U_{\hat\theta}-L_W.
\]
If $U_{\hat\theta}-L_W<\gamma$, we can rule out a risk
reduction of at least $\gamma$ relative to $\hat\theta$
for all $\varepsilon$-locally private predictors based
on the permitted summaries.

\subsection{Comparison with a baseline class}

As in Section~\ref{sec:formulation}, let
$R^*_{\cB}=\inf_{\theta\in\cB}R(\theta)$ denote the
infimum risk over the baseline class $\cB$. Suppose
that, for $\delta_B\in(0,1)$, we have confidence bounds
$L_B$ and $U_B$ satisfying
\[
  \Prb\{L_B\le R^*_{\cB}\le U_B\}\ge1-\delta_B.
\]
If $\cB$ is a publicly specified subfamily of $\cF$,
we can construct $L_B$ and $U_B$ from the assessment
statistics already released for $\cF$ without incurring
any additional privacy cost.
We can also use these statistics to assess $\cB$ by
approximating it with a publicly specified finite family
$\cB_q\subseteq\cF$. Suppose we can compute the minimum
noisy assessment risk over $\cB_q$ exactly and that
replacing $\cB$ by $\cB_q$ increases the infimum risk
by at most a known amount $h_B\ge0$, so that
\[
  0\le R^*_{\cB_q}-R^*_{\cB}\le h_B.
\]
It follows that
\[
  R^*_{\cB_q}-h_B\le R^*_{\cB}\le R^*_{\cB_q}.
\]
Appendix~\ref{app:baseline} uses these inequalities to
construct confidence bounds on $R^*_{\cB}$ from the
released assessment statistics.
If $\cF$ and $\cB$ use different public trees, we can
compute the node statistics for both trees from the
same assessment sample and release them jointly with
the common empirical second moment $T$.
Appendix~\ref{app:baseline} gives an upper bound on
the $\ell_1$ sensitivity of this joint vector. We use
this bound to calibrate the Laplace noise and the
resulting noise scale to compute the confidence bounds
for both families.

Suppose $\hat\theta_B\in\cB$ is a fitted baseline
predictor and $U_B$ is an upper confidence bound on
$R(\hat\theta_B)$. Whenever this bound holds, we have
\[
  R^*_{\cB}
  =\inf_{\theta\in\cB}R(\theta)
  \le R(\hat\theta_B)\le U_B.
\]
Thus, $U_B$ is also an upper confidence bound on
$R^*_{\cB}$ at the same confidence level. A lower
confidence bound on $R(\hat\theta_B)$ may exceed
$R^*_{\cB}$ because other predictors in $\cB$ may
have lower risk.

Combining the confidence bounds on $R^*_{\cB}$ with
those in Theorem~\ref{thm:assessment} and applying
the union bound gives, with probability at least
$1-\delta_{\ra,z}-\delta_L-\delta_U-\delta_B$,
\[
  L_B\le R^*_{\cB}\le U_B
  \qquad\text{and}\qquad
  L_{\cF}\le\Rstar\le R(\hat\theta)\le U_{\hat\theta}.
\]
These inequalities give a lower bound on the feasible
gain and an upper bound on the class gain,
\begin{equation}\label{eq:decisions}
  L_B-U_{\hat\theta}
  \le \underbrace{R^*_{\cB}-R(\hat\theta)}_{\text{feasible gain}}
  \le \underbrace{R^*_{\cB}-\Rstar}_{\text{class gain}}
  \le U_B-L_{\cF}.
\end{equation}
A predictor $\theta$ achieves a gain of at least
$\gamma\ge0$ relative to the baseline class $\cB$ if
and only if $R(\theta)\le R^*_{\cB}-\gamma$.
Equation~\eqref{eq:decisions} gives the following
decision rules.
\begin{itemize}
\item If $L_B-U_{\hat\theta}\ge\gamma$, we certify
that $\hat\theta$ achieves a gain of at least $\gamma$.
\item If $U_B-L_{\cF}<\gamma$, we rule out a gain of
at least $\gamma$ for every predictor in $\cF$.
\item If neither condition holds, the comparison
remains unresolved.
\end{itemize}

If $\cG$ contains the grid catalog $\cG_{q,K}$ specified
in Proposition~\ref{prop:grid}, combining the upper
confidence bound $R^*_{\cB}\le U_B$ with the lower
confidence bound $L_W\le\Wstar$ in~\eqref{eq:coverage}
gives
\[
  R^*_{\cB}-\Wstar\le U_B-L_W.
\]
Thus, if $U_B-L_W<\gamma$, we can rule out a gain
of at least $\gamma$ for all $\varepsilon$-locally
private predictors based on the permitted summaries.

\subsection{Sufficient conditions for a conclusive comparison}

Even when all the confidence bounds hold, the comparison
remains unresolved if
\[
  L_B-U_{\hat\theta}<\gamma\le U_B-L_{\cF}.
\]
To determine when we can certify a gain of at least
$\gamma$, we consider the difference between the feasible
gain and its lower confidence bound,
\[
  \bigl(R^*_{\cB}-R(\hat\theta)\bigr)
  -\bigl(L_B-U_{\hat\theta}\bigr)
  =\bigl(R^*_{\cB}-L_B\bigr)
   +\bigl(U_{\hat\theta}-R(\hat\theta)\bigr).
\]
To determine when we can rule out a gain of at least
$\gamma$ within $\cF$, we consider the difference between
the upper confidence bound on the class gain and the
class gain itself,
\[
  \bigl(U_B-L_{\cF}\bigr)
  -\bigl(R^*_{\cB}-\Rstar\bigr)
  =\bigl(U_B-R^*_{\cB}\bigr)
   +\bigl(\Rstar-L_{\cF}\bigr).
\]
We first derive upper bounds on
$U_{\hat\theta}-R(\hat\theta)$ and $\Rstar-L_{\cF}$. For $\delta_+\in(0,1)$, let $s_+=\rho(\delta_+)$.
As in the proof of Theorem~\ref{thm:assessment},
we condition on the information used to select
$\hat\theta$. Applying the one-sided Hoeffding inequality
to the upper tail of the empirical risk of $\hat\theta$
gives, with probability at least $1-\delta_+$,
\[
  \widehat R_{\ra}(\hat\theta)
  \le R(\hat\theta)+s_+.
\]
Combining this inequality with~\eqref{eq:assessnoise}
gives, with probability at least
$1-\delta_+-\delta_{\ra,z}$,
\[
  \widetilde R_{\ra}(\hat\theta)
  \le\widehat R_{\ra}(\hat\theta)+\eta_{\ra}
  \le R(\hat\theta)+s_++\eta_{\ra}.
\]
In the proof of Theorem~\ref{thm:assessment}, we obtained
an upper bound on $a_{\ra}$ by considering the empirical
risk of a single population minimizer $\theta^*$.
A lower bound on $\widehat R_{\ra}(\theta^*)$ alone
does not give a lower bound on $a_{\ra}$ because another
predictor in $\cF$ may have a smaller empirical risk.
We therefore bound the sampling error simultaneously
for all predictors in $\cF$. For $\delta_{\ra,s}\in(0,1)$, let
\[
  \sigma_{\ra}
  =\sigma(n_{\ra},M_{\cF},\delta_{\ra,s}).
\]
In Section~\ref{sec:learning}, we derived a simultaneous
bound on the absolute difference between empirical and
population risks for all predictors in $\cF$.
Applying this bound to the assessment sample gives,
with probability at least $1-\delta_{\ra,s}$,
\[
  \max_{\theta\in\cF}
  |\widehat R_{\ra}(\theta)-R(\theta)|
  \le\sigma_{\ra}.
\]
On this event,
\[
  \widehat R_{\ra}(\theta)
  \ge R(\theta)-\sigma_{\ra}
  \ge\Rstar-\sigma_{\ra}
  \qquad\text{for every }\theta\in\cF.
\]
Taking the minimum over $\theta\in\cF$ gives
$a_{\ra}\ge\Rstar-\sigma_{\ra}$. Combining this inequality with~\eqref{eq:assessnoise}
gives, with probability at least
$1-\delta_{\ra,s}-\delta_{\ra,z}$,
\[
  \widetilde a_{\ra}
  \ge a_{\ra}-\eta_{\ra}
  \ge\Rstar-\sigma_{\ra}-\eta_{\ra}.
\]
Substituting the upper bound on
$\widetilde R_{\ra}(\hat\theta)$ and the lower bound on
$\widetilde a_{\ra}$ into~\eqref{eq:endpoints} gives
\begin{equation}\label{eq:resolution}
  \begin{aligned}
    U_{\hat\theta}-R(\hat\theta)&\le u_{\ra},
      &\qquad u_{\ra}&=2\eta_{\ra}+\rho(\delta_U)+s_+,\\
    \Rstar-L_{\cF}&\le w_{\ra},
      & w_{\ra}&=2\eta_{\ra}+\rho(\delta_L)+\sigma_{\ra}.
  \end{aligned}
\end{equation}
Clipping preserves these inequalities because it cannot
increase the distance from any population risk in $[0,1]$.
The term $2\eta_{\ra}$ appears in both bounds because
the noise can change the empirical risk or its minimum
by at most $\eta_{\ra}$, and the confidence bounds
in~\eqref{eq:endpoints} include an additional adjustment
of $\eta_{\ra}$.
\begin{theorem}[Certification and exclusion of a requested gain]
\label{thm:useful}
Suppose the assumptions of Theorems~\ref{thm:selection}
and~\ref{thm:assessment} hold and $\cG$ contains the
grid catalog $\cG_{q,K}$ specified in
Proposition~\ref{prop:grid}. Let $\xi_{\rt}\ge0$ be
a fixed upper bound on the optimization error that
holds for every training release. For exact minimization,
we take $\xi_{\rt}=0$. We define
\[
  a_{\rt}=h_q+2e_{\rt}+\xi_{\rt}.
\]
Suppose that, for public constants $w_B^-,w_B^+\ge0$,
the baseline confidence bounds satisfy
\[
  0\le R^*_{\cB}-L_B\le w_B^-,
  \qquad
  0\le U_B-R^*_{\cB}\le w_B^+
\]
with probability at least $1-\delta_B-\delta_{B,w}$.
Here $\delta_B$ bounds the probability that $R^*_{\cB}$
lies outside $[L_B,U_B]$, and $\delta_{B,w}$ accounts
for any additional failure probability in bounding
the two differences. For a requested gain $\gamma\ge0$, we have the
following guarantees.

\emph{Certification.}
If
\begin{equation}\label{eq:usefulaccept}
  R^*_{\cB}-\Wstar
  \ge\gamma+a_{\rt}+u_{\ra}+w_B^-,
\end{equation}
we certify that $\hat\theta$ achieves a gain of at least
$\gamma$ relative to the baseline class $\cB$ with
probability at least
\[
  1-\bigl(\delta_{\rt,s}+\delta_{\rt,z}
     +\delta_{\ra,z}+\delta_L+\delta_U
     +\delta_++\delta_B+\delta_{B,w}\bigr).
\]

\emph{Exclusion.}
The following two statements hold simultaneously with
probability at least
\[
  1-\bigl(\delta_{\ra,z}+\delta_L+\delta_U
     +\delta_{\ra,s}+\delta_B+\delta_{B,w}\bigr).
\]
If
\begin{equation}\label{eq:usefulexclude}
  R^*_{\cB}-\Wstar+w_B^++w_{\ra}+h_q<\gamma,
\end{equation}
we rule out a gain of at least $\gamma$ for all
$\varepsilon$-locally private predictors based on the
permitted summaries. If
\[
  R^*_{\cB}-\Rstar+w_B^++w_{\ra}<\gamma,
\]
we rule out a gain of at least $\gamma$ for every
predictor in $\cF$.
\end{theorem}

Appendix~\ref{app:gain-proof} proves Theorem~\ref{thm:useful}.

Under each sufficient condition in
Theorem~\ref{thm:useful}, the probability that we
either reach an incorrect decision or leave the
comparison unresolved is at most the corresponding
failure probability.

For a prescribed risk threshold $\tau$, we certify
that $R(\hat\theta)\le\tau$ if
$U_{\hat\theta}\le\tau$. Suppose that the event $E$
defined in the proof of Theorem~\ref{thm:useful}
occurs and that
\[
  R(\hat\theta)\le\Wstar+a_{\rt},
  \qquad
  \widehat R_{\ra}(\hat\theta)
  \le R(\hat\theta)+s_+.
\]
As shown in that proof, we then have
\[
  R(\hat\theta)
  \le U_{\hat\theta}
  \le R(\hat\theta)+u_{\ra}
  \le\Wstar+a_{\rt}+u_{\ra}.
\]
Thus, the condition
\[
  \Wstar+a_{\rt}+u_{\ra}\le\tau
\]
is sufficient to certify that $R(\hat\theta)\le\tau$
with the probability guarantee for certification
in Theorem~\ref{thm:useful}.

We can also derive a sufficient condition for
certifying a gain of at least $\gamma$ in terms of
the mean squared error $v_\pi$ in reconstructing the
conditional target mean $M=\E[Y\mid H]$ from
$T_\pi(H)$. By the definition of the deficiency
$\Delta_\varepsilon(T_\pi)$ and~\eqref{eq:structure},
\[
  \Wstar
  =V_\varepsilon(P;H)
    +\min_{\pi\in\cP_m}\Delta_\varepsilon(T_\pi)
  \le V_\varepsilon(P;H)
    +\min_{\pi\in\cP_m}\chi_\varepsilon(v_\pi).
\]
Substituting this upper bound on $\Wstar$
into~\eqref{eq:usefulaccept} gives the sufficient
condition
\[
  R^*_{\cB}-V_\varepsilon(P;H)
  \ge\gamma+a_{\rt}+u_{\ra}+w_B^-
     +\min_{\pi\in\cP_m}\chi_\varepsilon(v_\pi).
\]

\subsection{Privacy of the joint release}

\begin{proposition}[Training and independent assessment]
\label{prop:completeprivacy}
Before observing the records, we assign each record
to either training or assessment. Let $S_{\rt}$ and
$S_{\ra}$ denote the resulting disjoint samples.
Suppose the training and assessment mechanisms access
only their respective samples and use independent
randomness. Suppose further that these mechanisms
satisfy pure central differential privacy with budgets
$\alpha_{\rt}$ and $\alpha_{\ra}$, respectively,
including the privacy costs of any additional releases
needed to assess the baseline class $\cB$. Under replacement of one complete record without
changing its role, the joint release of the training
and assessment statistics satisfies pure central
differential privacy with budget
\[
  \max\{\alpha_{\rt},\alpha_{\ra}\}.
\]
Suppose we compute the selected predictor
$\hat\theta\in\cF$, including its pruning, index
assignment, and codebook, the confidence bounds,
and any decision or indication of numerical failure
using only the released statistics and public
information. Releasing these quantities together
with the statistics preserves pure central
differential privacy with budget
$\max\{\alpha_{\rt},\alpha_{\ra}\}$. For each new input, we draw the randomized index $Z$ according to~\eqref{eq:rr} using fresh randomness.
Conditional on the jointly released training and
assessment statistics, the mechanism that outputs
either $Z$ or its decoded value $g_{\hat\theta}(Z)$
satisfies pure $\varepsilon$-local differential privacy. 
\end{proposition}

Appendix~\ref{app:privacy-proof} proves Proposition~\ref{prop:completeprivacy}.

If the training and assessment samples share records,
replacing a shared record can affect both releases.
By the sequential composition theorem
\parencite[Theorem~3.14]{dworkroth2014}, the joint
release satisfies pure central differential privacy
with budget $\alpha_{\rt}+\alpha_{\ra}$. When the training and assessment samples share
records, the training release and the assessment
sample may be statistically dependent. If we use
the training release to select $\hat\theta$, we must
therefore verify that the information used to select
$\hat\theta$ is independent of the assessment sample
and the noise added to its statistics before applying
Theorem~\ref{thm:assessment}.

%% file: sections/14_training_gate.tex
\section{Assessment Before Further Training}
\label{sec:training-gate}

We use the assessment sample to decide whether to access the
records reserved for further training. For a requested risk
reduction $\gamma>0$, we ask whether any predictor in a specified
comparison class can reduce the risk of a reference predictor
by at least $\gamma$. If we can rule out such a reduction, we
retain the reference predictor and skip further training. We
first consider a predictor fitted on public data. We then show
how to fit and assess a second predictor using the same privately
released assessment statistics. We consider a fixed pool of $M\ge2$ records $(H_i,Y_i)$,
$i\in[M]$, with $Y_i\in\{0,1\}$. Before drawing the assessment
sample, we fix the public contract defined in
Section~\ref{subsec:publiccontract} and fit a predictor
$\theta_0\in\cF$ on public development data. We select $n_{\ra}$
indices uniformly without replacement from $[M]$, where
$1\le n_{\ra}<M$. The selection does not depend on the
representations $H_i$ or the target values $Y_i$ of any of
the $M$ records. The records with the selected indices form
the assessment sample. We reserve the remaining
$n_{\rt}=M-n_{\ra}$ records for further training. The sets of
training and assessment indices are dependent because the
choice of assessment indices determines which indices remain
for training. Moreover, the upper confidence bound on
$R(\hat\theta)$ in Theorem~\ref{thm:assessment} requires us
to select $\hat\theta$ independently of the assessment sample
and the noise added to its statistics. A predictor fitted using
the privately released assessment statistics may depend on
both the sample and the noise.
We therefore bound the error in estimating risk differences
simultaneously for every pair of predictors in $\cF$. Whenever
this bound holds, it covers comparisons between the selected
predictor and every other predictor in $\cF$, even if we use
the same statistics to select and assess the predictor. We average the loss over all $M$ records so that the risk of
a fixed predictor does not depend on the assessment indices. Let $U$ denote the distribution of $(H_I,Y_I)$
when the index $I$ is uniform on $[M]$. Using the loss
in~\eqref{eq:risk}, we write the risk of $\theta$ and the
minimum risk over $\cF$ as
\[
  R_U(\theta)=\frac{1}{M}\sum_{i=1}^M\ell_\theta(H_i,Y_i),
  \qquad
  R^*_{U,\cF}=\min_{\theta\in\cF}R_U(\theta).
\]
The largest reduction in the risk of $\theta_0$ attainable
within $\cF$ is therefore
\begin{equation}\label{eq:gateheadroom}
  H_U(\theta_0;\cF)
  =R_U(\theta_0)-R^*_{U,\cF}
  =\max_{\theta\in\cF}\{R_U(\theta_0)-R_U(\theta)\}.
\end{equation}
We bound this reduction using only the privately released
assessment statistics and public information.

\subsection{Simultaneous bounds on risk differences}
\label{subsec:paired-bounds}

For each finest leaf $\ell$ of the public tree $\cT$ and each
$y\in\{0,1\}$, we consider the records whose representations
$H_i$ lie in the leaf region $C_\ell$ and whose targets satisfy
$Y_i=y$. Let $p_{U,\ell,y}$ denote the
proportion of such records in the fixed pool of $M$ records
and $N^{\mathrm{raw}}_{\ell,y}$ the number of such records in
the assessment sample. We add noise to $N^{\mathrm{raw}}_{\ell,y}$
to obtain the privately released count $\widetilde N_{\ell,y}$.
For each of the $D$ finest leaves, we release one noisy count
for $y=0$ and another for $y=1$. We define three vectors of
length $p=2D$ by
\[
  p_U=(p_{U,\ell,y})_{\ell,y},\qquad
  N^{\mathrm{raw}}=(N^{\mathrm{raw}}_{\ell,y})_{\ell,y},
  \qquad
  \widetilde N=(\widetilde N_{\ell,y})_{\ell,y}.
\]
We use the same ordering of the pairs $(\ell,y)$ in all three
vectors.

Suppose we use the same assessment sample to compare predictors
separately for each tree in a finite collection $\mathfrak T$
of public trees. For each $\cT\in\mathfrak T$, let $D(\cT)$
denote its number of finest leaves. We index the entries of
$p_U$, $N^{\mathrm{raw}}$, and $\widetilde N$ by triples
$(\cT,\ell,y)$, where $\ell$ is a finest leaf of $\cT$ and
$y\in\{0,1\}$. We use the same ordering of these triples in all
three vectors. Each vector has length
\[
  p=2\sum_{\cT\in\mathfrak T}D(\cT).
\]
When considering one tree $\cT$, we write $D=D(\cT)$ and omit
$\cT$ from the subscripts of its proportions and counts. We
write $\cF$ for the predictor family $\cF_{\cT}$ associated
with that tree.

For a codebook $g\in\cG$ of length $k_g$ and an
assigned index $j\in[k_g]$, let $c_{gj,y}$ denote
the expected squared prediction error for target
value $y$ when the channel applies randomized
response to $j$. Substituting $y=0$ and $y=1$
into~\eqref{eq:lossdecomp} gives
\[
  c_{gj,0}=\nu_{gj},\qquad c_{gj,1}=1+w_{gj}.
\]
For each node $v$ of the public tree $\cT$, let
$\mathcal L(v)$ denote the set of finest leaves
of $\cT$ that belong to the subtree rooted at $v$.
If $v$ is itself a finest leaf, then
$\mathcal L(v)=\{v\}$.
For a predictor $\theta=(\pi,a,g)\in\cF$, the path
from the root to each finest leaf $\ell$ of $\cT$
contains exactly one leaf $v$ of the pruned tree $\pi$.
Every record whose representation lies in $C_\ell$
therefore reaches $v$ in $\pi$ and is assigned the
index $a_v$.
For each $y\in\{0,1\}$, let $c_{\theta,\ell,y}$
denote the expected squared prediction error of
$\theta$ at the finest leaf $\ell$ for target value
$y$. Substituting $j=a_v$ in the expression for
$c_{gj,y}$ gives
\[
  c_{\theta,\ell,y}=c_{ga_v,y},
  \qquad v\in\pi,\quad \ell\in\mathcal L(v).
\]
By the definition of $p_{U,\ell,y}$, exactly
$Mp_{U,\ell,y}$ records in the pool satisfy
$H_i\in C_\ell$ and $Y_i=y$. For each such record,
the channel applies randomized response to $a_v$, so
\[
  \ell_\theta(H_i,Y_i)=c_{ga_v,y}=c_{\theta,\ell,y}.
\]
Grouping the records in the pool by finest leaf
and target value therefore gives
\[
  R_U(\theta)
  =\frac{1}{M}\sum_{i=1}^M\ell_\theta(H_i,Y_i)
  =\frac{1}{M}
    \sum_{\ell\in\mathcal L(\mathrm{root})}
    \sum_{y=0}^1 Mp_{U,\ell,y}c_{\theta,\ell,y}
  =\sum_{\ell\in\mathcal L(\mathrm{root})}
    \sum_{y=0}^1 c_{\theta,\ell,y}p_{U,\ell,y}.
\]
For a predictor $\theta$ based on $\cT$, we define
the loss vector $c_\theta\in\R^p$ using the same
indexing as $p_U$. For $\cT'\in\mathfrak T$, we set
\[
  (c_\theta)_{\cT',\ell,y}
  =
  \begin{cases}
    c_{\theta,\ell,y}, & \cT'=\cT,\\
    0,                 & \cT'\ne\cT.
  \end{cases}
\]
Thus,
\[
  R_U(\theta)=c_\theta^\top p_U.
\]
Since we observe only the $n_{\ra}$ records selected
for assessment, the sample proportions
$N^{\mathrm{raw}}/n_{\ra}$ may differ from the pool
proportions $p_U$. Adding noise to the observed counts
introduces a second source of error. We allocate failure
probabilities $\delta_s,\delta_z\in(0,1)$ to the bounds
on the sampling error and the error due to noise,
respectively.
Let $\mathcal I_{\ra}$ denote the random set of
$n_{\ra}$ indices selected for assessment. For a
known $t\ge0$, let $E_t$ denote the event that the
absolute error due to noise in every released count
is at most $t$. Thus,
\[
  E_t=\left\{
    \|\widetilde N-N^{\mathrm{raw}}\|_\infty\le t
  \right\}.
\]
We assume that, for every possible choice of the
assessment indices, this event has probability at
least $1-\delta_z$. Equivalently,
\[
  \Prb\{E_t\mid\mathcal I_{\ra}=\mathcal I\}
  \ge1-\delta_z
  \qquad
  \text{for every }\mathcal I\subseteq[M]
  \text{ with }|\mathcal I|=n_{\ra}.
\]
Proposition~\ref{prop:note24-binary-envelope}
gives a choice of $t$ satisfying this condition
when we add independent two-sided geometric noise
to the observed counts $N^{\mathrm{raw}}_{\ell,y}$.

For each finest leaf $\ell$ of a public tree $\cT$
and each target value $y\in\{0,1\}$, the indicator
$\ind\{H_i\in C_\ell,\,Y_i=y\}$ has mean
$p_{U,\ell,y}$ over the entire pool and mean
$N^{\mathrm{raw}}_{\ell,y}/n_{\ra}$ over the
assessment sample. Since we draw the assessment
sample uniformly without replacement, Serfling's
inequality \parencite{Serfling1974,BardenetMaillard2015}
gives, for every $s>0$,
\[
  \Prb\!\left\{
    \left|\frac{N^{\mathrm{raw}}_{\ell,y}}{n_{\ra}}
          -p_{U,\ell,y}\right|>s
  \right\}
  \le
  2\exp\!\left(
    -\frac{2n_{\ra}s^2}{1-(n_{\ra}-1)/M}
  \right).
\]
To bound the sampling errors in all $p$ proportions
simultaneously, we choose $s$ so that the right-hand
side of Serfling's inequality is at most $\delta_s/p$.
Solving this condition for $s$ gives a lower bound
on $s$. We define $\omega$ as the sum of the noise
bound $t$ and the sampling error bound $n_{\ra}s$
for each count. Thus,
\begin{equation}\label{eq:gatesampling}
  s\ge
  \sqrt{\frac{\bigl(1-(n_{\ra}-1)/M\bigr)
                \log(2p/\delta_s)}
               {2n_{\ra}}},
  \qquad
  \omega=t+n_{\ra}s.
\end{equation}
By the union bound, the probability that the
absolute sampling error exceeds $s$ for at least
one of the $p$ proportions is at most
$p(\delta_s/p)=\delta_s$. Consequently, with
probability at least $1-\delta_s$ over the random
selection of the assessment indices,
\[
  \left\|
    \frac{N^{\mathrm{raw}}}{n_{\ra}}-p_U
  \right\|_\infty\le s.
\]
To express the sampling error in terms of counts,
we use the identity
\[
  \left|N^{\mathrm{raw}}_{\ell,y}
         -n_{\ra}p_{U,\ell,y}\right|
  =n_{\ra}
   \left|\frac{N^{\mathrm{raw}}_{\ell,y}}{n_{\ra}}
          -p_{U,\ell,y}\right|.
\]
Thus, whenever the sampling bound holds, we have
\[
  \left\|N^{\mathrm{raw}}-n_{\ra}p_U\right\|_\infty
  \le n_{\ra}s.
\]
If the event $E_t$ also occurs, the triangle
inequality gives
\[
  \|\widetilde N-n_{\ra}p_U\|_\infty
  \le \|\widetilde N-N^{\mathrm{raw}}\|_\infty
      +\|N^{\mathrm{raw}}-n_{\ra}p_U\|_\infty
  \le t+n_{\ra}s=\omega.
\]
We estimate $p_U$ by $\widehat p=\widetilde N/n_{\ra}$.
When the sampling bound holds and $E_t$ occurs,
dividing the count error bound by $n_{\ra}$ gives
\[
  \|\widehat p-p_U\|_\infty
  =\frac{\|\widetilde N-n_{\ra}p_U\|_\infty}{n_{\ra}}
  \le u,\qquad
  u=\frac{\omega}{n_{\ra}}=s+\frac{t}{n_{\ra}}.
\]
Let $E=\{\|\widehat p-p_U\|_\infty\le u\}$.
Since the conditional probability of $E_t$ is at
least $1-\delta_z$ for every possible choice of
the assessment indices, averaging over these
choices gives $\Prb\{E_t\}\ge1-\delta_z$.
By the union bound, the probability that the sampling
bound fails or that $E_t$ does not occur is at most
$\delta_s+\delta_z$. Thus, conditional on the fixed
pool and the public contract,
\[
  \Prb\{E\}\ge1-\delta_s-\delta_z,
\]
where the probability is over the random selection
of the assessment indices and the noise added to
the vector $N^{\mathrm{raw}}$ of observed counts.

For any two predictors $\vartheta,\theta\in\cF$,
we have
\[
  R_U(\vartheta)-R_U(\theta)
  =(c_\vartheta-c_\theta)^\top p_U.
\]
Replacing $p_U$ by $\widehat p$ gives the estimate
$(c_\vartheta-c_\theta)^\top\widehat p$ of this
risk difference. On the event $E$, Hölder's
inequality gives
\[
  \bigl|R_U(\vartheta)-R_U(\theta)
       -(c_\vartheta-c_\theta)^\top\widehat p\bigr|
  =\bigl|(c_\vartheta-c_\theta)^\top(p_U-\widehat p)\bigr|
  \le\|c_\vartheta-c_\theta\|_1
       \|p_U-\widehat p\|_\infty
  \le u\|c_\vartheta-c_\theta\|_1.
\]
The event $E$ depends only on the errors in the
estimated pool proportions. The inequality therefore
holds simultaneously for every pair of predictors
in $\cF$, including predictors selected using
$\widetilde N$.

We first compare the predictor $\theta_0$ fitted
on public development data with each predictor
$\theta\in\cF$. Let
$d_\theta=c_{\theta_0}-c_\theta$.
We denote the estimate of the risk difference
$R_U(\theta_0)-R_U(\theta)$ by $\widetilde D_\theta$
and the bound on its absolute error by $q_\theta$.
To obtain an upper confidence bound $U_H$ on the
largest attainable risk reduction $H_U(\theta_0;\cF)$,
we maximize the upper bounds on the individual
risk differences over $\cF$ and clip the result
to $[0,1]$. Thus,
\begin{equation}\label{eq:pairedgatebound}
  \widetilde D_\theta=d_\theta^\top\widehat p,
  \qquad
  q_\theta=u\|d_\theta\|_1,
  \qquad
  U_H=\clip\!\left(
    \max_{\theta\in\cF}
    \{\widetilde D_\theta+q_\theta\}
  \right).
\end{equation}
On $E$, the simultaneous bound on the absolute
errors in the estimated risk differences gives
\[
  \widetilde D_\theta-q_\theta
  \le R_U(\theta_0)-R_U(\theta)
  \le\widetilde D_\theta+q_\theta
  \qquad\text{for every }\theta\in\cF.
\]
Maximizing the upper bounds over $\theta$ and
using~\eqref{eq:gateheadroom}, we obtain
\[
  H_U(\theta_0;\cF)
  =\max_{\theta\in\cF}
    \{R_U(\theta_0)-R_U(\theta)\}
  \le\max_{\theta\in\cF}
    \{\widetilde D_\theta+q_\theta\}.
\]
Since $\theta_0\in\cF$ and all risks lie in
$[0,1]$, we have $0\le H_U(\theta_0;\cF)\le1$.
Clipping the right-hand side therefore preserves
the upper bound, giving
\[
  H_U(\theta_0;\cF)\le U_H.
\]
We call
\[
  [\widetilde D_\theta-q_\theta,\,
   \widetilde D_\theta+q_\theta]
\]
a \emph{paired interval} because we estimate both
risks using the same privately released assessment
counts. If $\theta_0$ and $\theta$ incur the same
expected loss for a pair $(\ell,y)$, then
\[
  c_{\theta_0,\ell,y}-c_{\theta,\ell,y}=0.
\]
Consequently, the error in estimating $p_{U,\ell,y}$
does not affect the estimated risk difference.

On $E$, the errors in estimating the two risks
separately satisfy
\[
  |R_U(\theta_0)-c_{\theta_0}^\top\widehat p|
  \le u\|c_{\theta_0}\|_1,
  \qquad
  |R_U(\theta)-c_\theta^\top\widehat p|
  \le u\|c_\theta\|_1.
\]
Subtracting the two risk intervals gives an interval
for the risk difference with half-width
$u\|c_{\theta_0}\|_1+u\|c_\theta\|_1$.
By the triangle inequality,
\[
  q_\theta
  =u\|c_{\theta_0}-c_\theta\|_1
  \le u\|c_{\theta_0}\|_1+u\|c_\theta\|_1.
\]
Thus, before clipping, the paired interval is no
wider than the interval obtained by subtracting
the separate risk intervals. If
$c_{\theta_0}=c_\theta$, the paired interval
reduces to $[0,0]$.

To compute $U_H$, we adapt the dynamic program
defined by~\eqref{eq:leafcost} and~\eqref{eq:dp}
to maximize $\widetilde D_\theta+q_\theta$
over $\cF$. Substituting
$\widehat p=\widetilde N/n_{\ra}$ and
$u=\omega/n_{\ra}$ into~\eqref{eq:pairedgatebound}
gives
\[
  \widetilde D_\theta+q_\theta
  =\frac{1}{n_{\ra}}
    \left(d_\theta^\top\widetilde N
          +\omega\|d_\theta\|_1\right).
\]
For a codebook $g\in\cG$ of length $k_g$, suppose
we retain node $v$ as a leaf of the pruned tree
and assign it the index $j\in[k_g]$. For each
finest leaf $\ell\in\mathcal L(v)$ and target
value $y\in\{0,1\}$, the resulting predictor has
loss coefficient $c_{\theta,\ell,y}=c_{gj,y}$.
The contribution of leaf $v$ to
$\widetilde D_\theta+q_\theta$ is therefore
\begin{equation}\label{eq:pairedgatecost}
  b_{vgj}(\theta_0)
  =\frac{1}{n_{\ra}}
    \sum_{\ell\in\mathcal L(v)}\sum_{y=0}^1
    \left[
      (c_{\theta_0,\ell,y}-c_{gj,y})
      \widetilde N_{\ell,y}
      +\omega|c_{\theta_0,\ell,y}-c_{gj,y}|
    \right].
\end{equation}
The reference predictor $\theta_0$ may assign different
indices to records reaching different finest leaves in
$\mathcal L(v)$. To compute $\|d_\theta\|_1$, we take
the absolute value of the difference between the loss
coefficients for each pair $(\ell,y)$ before summing.
Summing the differences first could cause terms of
opposite sign to cancel.

The sets $\mathcal L(v)$ for $v\in\pi$ partition
$\mathcal L(\mathrm{root})$ because the path from the root
to each finest leaf contains exactly one leaf of $\pi$.
Hence, for every $\theta=(\pi,a,g)\in\cF$,
\[
  \widetilde D_\theta+q_\theta
  =\sum_{v\in\pi}b_{vga_v}(\theta_0).
\]
For a fixed pruning $\pi$ and codebook $g$, each
index $a_v$ affects only the contribution of
leaf $v$. Since $\cF$ permits every index
assignment, we can maximize these contributions
separately. Retaining $v$ as a leaf gives the
maximum contribution
\[
  \max_{j\in[k_g]}b_{vgj}(\theta_0).
\]
For a pruned subtree with two or more leaves,
we replace the minimum in~\eqref{eq:dp} by a
maximum and assign the value $-\infty$ to
infeasible leaf counts.
For each codebook $g\in\cG$, we compute the maximum
for each feasible leaf count from the finest leaves
to the root. We then maximize the values at the
root over all codebooks and all permitted leaf
counts. Clipping the resulting maximum to $[0,1]$
gives $U_H$. Appendix~\ref{app:pairedgate} establishes
that this procedure computes the exact maximum
in~\eqref{eq:pairedgatebound}.

For each codebook $g\in\cG$ and index $j\in[k_g]$,
we compute~\eqref{eq:pairedgatecost} at all nodes
by adding the contribution of each finest leaf
to every node on its path to the root. Since
there are $D$ finest leaves and each path contains
at most $L+1$ nodes, computing all the values
$b_{vgj}(\theta_0)$ requires
\[
  O\!\left(D(L+1)\sum_{g\in\cG}k_g\right)
\]
arithmetic operations and node updates.
As in Proposition~\ref{prop:optimization}, for
each codebook the dynamic program considers at
most $m-1$ allocations of leaves between the two
child subtrees for each of at most $Nm$ pairs of
nodes and leaf counts. Computing $U_H$ for one
public tree therefore requires
\[
  O\!\left(
    D(L+1)\sum_{g\in\cG}k_g+|\cG|Nm^2
  \right)
\]
unit-cost arithmetic operations, comparisons,
and node updates. Processing one codebook and
one index at a time requires $O(Nm+D)$ additional
storage. The operation count excludes the costs
of evaluating the encoder and the split predicates,
generating the private release, and the bit
complexity of rational arithmetic.

\subsection{A decision rule for a predictor fitted on public data}
\label{subsec:public-rule}

Before drawing the assessment sample, we specify the
requested reduction $\gamma>0$ in the pool risk of
$\theta_0$ and the comparison class $\mathcal C$.
Let $R^*_{U,\mathcal C}=\inf_{\theta\in\mathcal C}R_U(\theta)$.
In~\eqref{eq:pairedgatebound}, $U_H$ is an upper confidence
bound on the largest risk reduction attainable within $\cF$.
We use $h$ to bound the difference
$R^*_{U,\cF}-R^*_{U,\mathcal C}$.
For $\mathcal C=\cF$, we set $h=0$. If $\mathcal C$ consists
of all $\varepsilon$-locally private predictors based on the
permitted summaries, we assume that $\cG$ contains the
grid catalog $\cG_{q,K}$ specified in
Proposition~\ref{prop:grid}. Applying that proposition
with $P=U$ allows us to take $h=h_q=1/(4q^2)$. Since
$\cF\subseteq\mathcal C$ in both cases, we have
\[
  0\le R^*_{U,\cF}-R^*_{U,\mathcal C}\le h.
\]
On the event $E=\{\|\widehat p-p_U\|_\infty\le u\}$,
Section~\ref{subsec:paired-bounds} gives
$H_U(\theta_0;\cF)\le U_H$. Using~\eqref{eq:gateheadroom},
we obtain
\[
  R_U(\theta_0)-R^*_{U,\mathcal C}
  =H_U(\theta_0;\cF)
   +\bigl(R^*_{U,\cF}-R^*_{U,\mathcal C}\bigr)
  \le U_H+h.
\]

Before assessment, we also specify a training algorithm
that uses only the reserved records and public information
and returns a predictor in $\cF$. Our first decision rule,
\emph{rule~0}, uses $\theta_0$ as the sole reference
predictor. If $U_H+h<\gamma$, we retain $\theta_0$
without accessing the reserved records. If $U_H+h\ge\gamma$,
we run the training algorithm once on the reserved records
and return the predictor it fits. The inequality
$U_H+h\ge\gamma$ does not guarantee that training will
achieve the requested reduction. We compute any reported
diagnostics using only the private releases and public
information.

\begin{theorem}[Ruling out a requested risk reduction before training]
\label{thm:pairedgate}
Before sampling, we fix the public contract, fit
$\theta_0\in\cF$ on public data, and specify the requested
risk reduction $\gamma>0$, the comparison class $\mathcal C$,
and the training algorithm. The algorithm uses only the
reserved records and public information and returns a
predictor in $\cF$.
For $\mathcal C=\cF$, we take $h=0$. If $\mathcal C$
consists of all $\varepsilon$-locally private predictors
based on the permitted summaries, we require
$\cG_{q,K}\subseteq\cG$ as in Proposition~\ref{prop:grid}
and take $h=h_q=1/(4q^2)$.

The fixed pool contains $M\ge2$ records with binary targets.
We draw a set $\mathcal I_{\ra}$ of $n_{\ra}$ indices
uniformly without replacement from $[M]$, where
$1\le n_{\ra}<M$. The selection is independent of all
representations $H_i$ and targets $Y_i$. We use the records
with the selected indices for assessment and reserve the
remaining $n_{\rt}=M-n_{\ra}$ records for training.
Let $N^{\mathrm{raw}}$ and $\widetilde N$ denote the vectors
of observed and privately released counts, respectively,
as in Section~\ref{subsec:paired-bounds}.
Suppose the assessment mechanism uses only the assessment
records and public information.
For $\delta_s,\delta_z\in(0,1)$ and a fixed $t\ge0$,
suppose that, for every $\mathcal I\subseteq[M]$ with
$|\mathcal I|=n_{\ra}$,
\[
  \Prb\{E_t\mid\mathcal I_{\ra}=\mathcal I\}\ge1-\delta_z,
  \qquad
  E_t=\{\|\widetilde N-N^{\mathrm{raw}}\|_\infty\le t\}.
\]
For fixed $s$ and $\omega$ satisfying~\eqref{eq:gatesampling},
let $u=\omega/n_{\ra}$ and $\widehat p=\widetilde N/n_{\ra}$.
We define $\widetilde D_\theta$, $q_\theta$, and $U_H$
as in~\eqref{eq:pairedgatebound}.

\emph{Risk reduction.}
Conditional on the fixed pool and the public contract,
the event $E=\{\|\widehat p-p_U\|_\infty\le u\}$ has
probability at least $1-\delta_s-\delta_z$ over the choice
of assessment indices and the noise added to the observed
counts. On $E$, we have $H_U(\theta_0;\cF)\le U_H$ and
\[
  \widetilde D_\theta-q_\theta
  \le R_U(\theta_0)-R_U(\theta)
  \le\widetilde D_\theta+q_\theta
  \qquad\text{for every }\theta\in\cF.
\]
These bounds hold simultaneously and thus cover any predictor
in $\cF$ subsequently fitted on the reserved records.
On $E$, if rule~0 skips training because $U_H+h<\gamma$,
then
\[
  R_U(\theta_0)-R_U(\theta)
  \le R_U(\theta_0)-R^*_{U,\mathcal C}
  \le U_H+h<\gamma
  \qquad\text{for every }\theta\in\mathcal C.
\]

\emph{Number of records processed.}
Let $I_0=\ind\{U_H+h\ge\gamma\}$ indicate whether rule~0
runs training. For every partition and assessment release,
rule~0 processes at most $n_{\ra}+n_{\rt}I_0$ distinct
records. Let $q_{\max}=\max_{\theta\in\cF}q_\theta$.
If
\[
  H_U(\theta_0;\cF)+2q_{\max}+h<\gamma,
\]
then rule~0 skips training with probability at least
$1-\delta_s-\delta_z$, and the expected number of distinct
records processed is at most
$n_{\ra}+(\delta_s+\delta_z)n_{\rt}$.

\emph{Privacy.}
Suppose that the random draws used for training are
independent of those used to
select the assessment indices and to perturb the observed
counts.
For each fixed partition, assume that the assessment
and training mechanisms satisfy pure central differential
privacy with budgets $\alpha_{\ra}$ and $\alpha_{\rt}$,
respectively. For that partition, the joint
release of the noisy counts, risk bounds, training decision,
and returned predictor satisfies pure central differential
privacy with budget $\max\{\alpha_{\ra},\alpha_{\rt}\}$.
This budget also covers any diagnostics computed from the
private releases and public information. The channel of
every returned predictor satisfies pure $\varepsilon$-local
differential privacy as in~\eqref{eq:localprivacy}.
\end{theorem}

Appendix~\ref{app:pairedgate} proves Theorem~\ref{thm:pairedgate}.
Rule~0 compares $U_H+h$ with $\gamma$ to decide whether
to train. The sufficient condition for skipping training
with probability at least $1-\delta_s-\delta_z$ involves
the unknown pool risks through $H_U(\theta_0;\cF)$.
For a fixed pool, the probability that rule~0 skips
training and incorrectly rules out the requested reduction
is at most $\delta_s+\delta_z$. This bound need not hold
conditional on skipping training. Skipping training avoids
processing the reserved records at this stage. It leaves
the declared privacy budget and any costs already incurred
in acquiring the records unchanged.

%% file: sections/16_same_release_selection.tex
\subsection{Fitting and assessing a predictor using the same released counts}
\label{sec:same-release-selection}

Rule~0 assesses the predictor $\theta_0$ fitted on public data.
We now use the privately released assessment counts
$\widetilde N$ to fit a second predictor $\theta_A\in\cF$
and to bound the largest reduction in its pool risk
attainable within $\cF$. As in Section~\ref{subsec:paired-bounds},
let $\widehat p=\widetilde N/n_{\ra}$ and $u=\omega/n_{\ra}$.
On the event $E=\{\|\widehat p-p_U\|_\infty\le u\}$, the
simultaneous bound on the errors in the estimated risk
differences gives
\[
  R_U(\vartheta)-R_U(\theta)
  \le (c_\vartheta-c_\theta)^\top\widehat p
      +u\|c_\vartheta-c_\theta\|_1
  \qquad\text{for all }\vartheta,\theta\in\cF.
\]
Since this inequality holds for every pair on the same event,
we can use it with $\vartheta=\theta_A$ even though we select
$\theta_A$ using $\widetilde N$.

We select $\theta_A$ by minimizing the noisy empirical risk
$c_\theta^\top\widehat p$ over $\cF$. We use $\widehat p$
without adjustment, even if some entries are negative or the
entries for a given tree do not sum to one. For each reference
predictor $\vartheta\in\cF$, the maximum of
$R_U(\vartheta)-R_U(\theta)$ over $\theta\in\cF$ is
$R_U(\vartheta)-R^*_{U,\cF}$. To obtain an upper confidence
bound $B(\vartheta)$ on this difference, we maximize the
right-hand side of the preceding inequality over $\theta\in\cF$
and clip the result to $[0,1]$. Thus,
\begin{equation}\label{eq:assessment-erm-and-bound}
\begin{aligned}
  \theta_A&\in\argmin_{\theta\in\cF}c_\theta^\top\widehat p,\\
  B(\vartheta)&=\clip\!\left(
    \max_{\theta\in\cF}
    \bigl\{(c_\vartheta-c_\theta)^\top\widehat p
          +u\|c_\vartheta-c_\theta\|_1\bigr\}\right).
\end{aligned}
\end{equation}
We resolve ties in the minimization as specified
after~\eqref{eq:dp}. For $\vartheta=\theta_0$, the expression for
$B(\vartheta)$ reduces to $U_H$ in~\eqref{eq:pairedgatebound}.

Our second decision rule, \emph{rule~2}, uses the same
comparison class $\mathcal C$, bound $h$ on
$R^*_{U,\cF}-R^*_{U,\mathcal C}$, and requested risk
reduction $\gamma>0$ as rule~0. We select the reference
predictor with the smaller bound, resolving ties in favor
of $\theta_0$. Thus,
\[
  \vartheta_\dagger=
  \begin{cases}
    \theta_0, & B(\theta_0)\le B(\theta_A),\\
    \theta_A, & B(\theta_A)<B(\theta_0).
  \end{cases}
\]
If $B(\vartheta_\dagger)+h<\gamma$, we return
$\vartheta_\dagger$ without accessing the reserved records.
If $B(\vartheta_\dagger)+h\ge\gamma$, we run the training
algorithm specified in Section~\ref{subsec:public-rule}
once on the reserved records and return the predictor it
fits. If we retain $\theta_A$, we rule out a reduction of
at least $\gamma$ in the pool risk of $\theta_A$ within
$\mathcal C$. The predictor with the smaller upper bound on
the attainable risk reduction may have the larger pool risk.

\begin{proposition}[Comparison of rules~0 and~2]
\label{prop:same-release-selection}
Suppose the sampling, noise, and privacy assumptions of
Theorem~\ref{thm:pairedgate} hold. Rules~0 and~2 use the
same assessment indices $\mathcal I_{\ra}$, released counts
$\widetilde N$, and error bound $u=\omega/n_{\ra}$. They
also use the same predictor $\theta_0\in\cF$ fitted on
public data, comparison class $\mathcal C$, and requested
risk reduction $\gamma>0$. For $\mathcal C=\cF$, we set $h=0$.
If $\mathcal C$ consists of all $\varepsilon$-locally private
predictors based on the permitted summaries, we require
$\cG_{q,K}\subseteq\cG$ as in Proposition~\ref{prop:grid}
and set $h=h_q=1/(4q^2)$.

\emph{Risk reduction.}
Conditional on the fixed pool and the public contract,
the event $E=\{\|\widehat p-p_U\|_\infty\le u\}$ has
probability at least $1-\delta_s-\delta_z$ over the choice
of assessment indices and the noise added to the observed
counts. On $E$, we have
\begin{equation}\label{eq:adaptive-anchor-coverage}
  0\le R_U(\vartheta)-R^*_{U,\mathcal C}\le B(\vartheta)+h
  \qquad\text{for every }\vartheta\in\cF.
\end{equation}
In particular, if rule~2 skips training on $E$, then
\[
  R_U(\vartheta_\dagger)-R_U(\theta)
  \le B(\vartheta_\dagger)+h<\gamma
  \qquad\text{for every }\theta\in\mathcal C.
\]

\emph{Training decisions and record use.}
For this comparison, both rules use the same training
algorithm and the same random draws for training.
Let $\theta_T$ be the predictor that the algorithm would
return on the reserved records using these draws. Let $\Theta_0$ and $\Theta_2$
denote the predictors returned by rules~0 and~2, respectively.
Let $I_0$ and $I_2$ indicate whether the corresponding
rules run training. For every partition and assessment release,
\[
  I_2=\ind\{B(\vartheta_\dagger)+h\ge\gamma\}
  \le\ind\{U_H+h\ge\gamma\}=I_0.
\]
Thus, rule~2 processes no more reserved records than rule~0.
Whenever rule~2 runs training, both rules return the same
predictor, so $\Theta_2=\Theta_0=\theta_T$.

\emph{Risk comparison.}
On $E$, the pool risk of the predictor returned by rule~2
satisfies
\begin{equation}\label{eq:gate-risk-resource-comparison}
  R_U(\Theta_2)\le R_U(\Theta_0)+\gamma,
  \qquad
  R_U(\Theta_2)\le R_U(\theta_T)+\gamma.
\end{equation}
On $E$, both inequalities are strict when rule~2 skips training.

\emph{Privacy.}
For each fixed partition, the joint release of the noisy
counts, risk bounds, training decision, and predictor returned
by rule~2 satisfies pure central differential privacy with
budget $\max\{\alpha_{\ra},\alpha_{\rt}\}$. The channel of
every predictor returned by rule~2 satisfies pure
$\varepsilon$-local differential privacy as
in~\eqref{eq:localprivacy}.
\end{proposition}

The second inequality in~\eqref{eq:gate-risk-resource-comparison}
compares rule~2 with always training on the reserved records.
Neither rule computes $\theta_T$ when it skips training.
If rule~2 skips training, then $\Theta_2=\vartheta_\dagger$.
Since $\theta_A\in\cF\subseteq\mathcal C$, we have
$R^*_{U,\mathcal C}\le R_U(\theta_A)$. On $E$,
\eqref{eq:adaptive-anchor-coverage} therefore gives
\[
  R_U(\Theta_2)-R_U(\theta_A)
  \le R_U(\vartheta_\dagger)-R^*_{U,\mathcal C}
  \le B(\vartheta_\dagger)+h<\gamma.
\]
When rule~2 runs training, the proposition gives no such
comparison with $\theta_A$.

For each $\theta\in\cF$, let $\widetilde G_\theta$ denote
the amount by which its noisy empirical risk exceeds the
minimum attained by $\theta_A$. Let $D_A$ denote the largest
$\ell_1$ distance from $c_{\theta_A}$ to a loss vector
$c_\theta$ with $\theta\in\cF$. Thus,
\[
  \widetilde G_\theta=(c_\theta-c_{\theta_A})^\top\widehat p,
  \qquad
  D_A=\max_{\theta\in\cF}\|c_{\theta_A}-c_\theta\|_1.
\]
Since $\theta_A$ minimizes the noisy empirical risk,
$\widetilde G_\theta\ge0$ for every $\theta\in\cF$.
Substituting $\vartheta=\theta_A$ and
$(c_{\theta_A}-c_\theta)^\top\widehat p=-\widetilde G_\theta$
in~\eqref{eq:assessment-erm-and-bound} gives
\begin{equation}\label{eq:assessment-gap-certificate}
  B(\theta_A)
  =\clip\!\left(\max_{\theta\in\cF}
    \bigl\{u\|c_{\theta_A}-c_\theta\|_1-\widetilde G_\theta\bigr\}
  \right)
  \le\min\{1,uD_A\}.
\end{equation}
If $\widetilde G_\theta\ge u\|c_{\theta_A}-c_\theta\|_1$,
the term for $\theta$ cannot increase the maximum because
it is nonpositive and the term for $\theta_A$ is zero.
Appendix~\ref{app:same-release-selection} proves
Proposition~\ref{prop:same-release-selection} and
\eqref{eq:assessment-gap-certificate}. It also gives a
sufficient condition under which rule~0 runs training
and rule~2 skips training on $E$.

To compute $\theta_A$, we first sum the released counts
over the finest leaves in $\mathcal L(v)$ for each node
$v$ of the public tree $\cT$. The noisy node statistics are
\[
  \widetilde A_v=\frac{1}{n_{\ra}}
    \sum_{\ell\in\mathcal L(v)}\widetilde N_{\ell,0},
  \qquad
  \widetilde B_v=\frac{1}{n_{\ra}}
    \sum_{\ell\in\mathcal L(v)}\widetilde N_{\ell,1}.
\]
Since $Y_i^2=Y_i$ for binary targets, the noisy empirical
second moment is $\widetilde B_{\mathrm{root}}$. For
$\theta=(\pi,a,g)\in\cF$, the sets $\mathcal L(v)$ with
$v\in\pi$ partition the finest leaves of $\cT$. Grouping
the terms of $c_\theta^\top\widehat p$ by these sets and
using $c_{gj,0}=\nu_{gj}$ and $c_{gj,1}=1+w_{gj}$ gives
\[
  c_\theta^\top\widehat p
  =\widetilde B_{\mathrm{root}}
   +\sum_{v\in\pi}
     \bigl(\nu_{ga_v}\widetilde A_v+w_{ga_v}\widetilde B_v\bigr).
\]
Since $\widetilde B_{\mathrm{root}}$ is the same for every
$\theta\in\cF$, we minimize the sum over the leaves of $\pi$
using~\eqref{eq:leafcost} and~\eqref{eq:dp}. To compute
$B(\vartheta)$, we replace $\theta_0$ by $\vartheta$
in~\eqref{eq:pairedgatecost}, maximize
$\sum_{v\in\pi}b_{vga_v}(\vartheta)$ over
$\theta=(\pi,a,g)\in\cF$, and clip the maximum to $[0,1]$.

Rule~2 requires one minimization to fit $\theta_A$ and
at most two maximizations to compute
$B(\theta_0)$ and $B(\theta_A)$. If
$c_{\theta_A}=c_{\theta_0}$, the two bounds coincide and one
maximization suffices. If we always return $\theta_A$ and
report only $B(\theta_A)$, we also need just one maximization
and use only the assessment records.
For one public tree, we compute all node statistics in
$O(N)$ operations. We proceed from the finest leaves to
the root, adding the corresponding statistics of the two
children at each internal node. By
Proposition~\ref{prop:optimization}, computing $\theta_A$
from the released counts requires
$O(N\sum_{g\in\cG}k_g+|\cG|Nm^2)$ operations in total.
Each maximization has the computational cost derived in
Section~\ref{subsec:paired-bounds} for $U_H$. Reusing the
dynamic programming table requires $O(Nm+D)$ additional
storage. These operation counts exclude any separate
computation of $D_A$.

%% file: sections/06_implementation.tex
\section{Numerical Verification and Exact Private Releases}
\label{sec:implementation}

The bounds in Sections~\ref{sec:learning}
and~\ref{sec:certificates} account for sampling error and
the noise added to the released statistics. Numerical error
can also affect a decision. For example, rounding
$U_{\hat\theta}$ downward increases the lower bound
$L_B-U_{\hat\theta}$ on the feasible gain in~\eqref{eq:decisions}
and can make this bound reach the requested gain
$\gamma$ even when its exact value is below $\gamma$.
We show how to verify the optimization error, preserve
coverage when rounding risk bounds, and implement the
private release using integer arithmetic. We also bound
the effect of target quantization on risk and compare
releasing statistics at every node with releasing them
only at the finest leaves.

\subsection{Numerical error in training and assessment}

Given the released statistics and the public rules for
resolving ties, the dynamic program in~\eqref{eq:leafcost}
and~\eqref{eq:dp} selects a predictor deterministically.
If the codebook entries, randomized response probabilities,
and released statistics are rational, every feasible entry
in the dynamic programming table is rational. In this case,
we compute the minimum noisy reduced objective using exact
rational arithmetic. For the example in
Section~\ref{sec:validation}, we also verify the minima
in Table~\ref{tab:risks} by enumerating all permitted
prunings, index assignments, and codebooks.

Appendix~\ref{app:arithmetic} shows how to bound the optimization
error and round the confidence bounds while preserving coverage.

\subsection{Integer implementation of the private release}

For an integer $Q\ge1$, we round each target $Y_i$ to the
nearest point $\bar Y_i=j_i/Q$ on the grid
$\{0,1/Q,\ldots,1\}$, resolving ties by a fixed public rule.
Here $j_i\in\{0,\ldots,Q\}$. For a sample of $n$ records,
we compute the integer sums
\[
  A_v^{\mathrm{int}}=\sum_{i:H_i\in C_v}Q(Q-j_i),
  \qquad
  B_v^{\mathrm{int}}=\sum_{i:H_i\in C_v}Qj_i,
  \qquad
  T^{\mathrm{int}}=\sum_{i=1}^n j_i^2.
\]
Dividing each sum by $nQ^2$ gives the corresponding
statistic in~\eqref{eq:statistics} for the quantized targets.
For one public tree, the training vector contains the two
integer sums at each of the $N$ nodes. The assessment
vector also contains one copy of $T^{\mathrm{int}}$.
Multiplying the sensitivity bounds in
Proposition~\ref{prop:sensitivity} by $nQ^2$ gives
\[
  \Delta_{\rt}=2dQ^2,\qquad
  \Delta_{\ra}=(2d+1)Q^2.
\]

\paragraph{Privacy of the integer sums.}
Let $s_Q(S)$ denote either vector of integer sums and
$\Delta$ its corresponding $\ell_1$ sensitivity bound.
Before dividing by $nQ^2$, we add integer noise to each
entry. The noise draws are independent of one another
and of the sample. For a rational parameter $\beta\in(0,1)$,
each draw $\zeta$ has the two-sided geometric distribution
\begin{equation}\label{eq:geometric}
  \Prb\{\zeta=z\}
  =\frac{1-\beta}{1+\beta}\,\beta^{|z|},
  \qquad z\in\mathbb Z.
\end{equation}
For neighboring samples $S,S'$, let $p_S(x)$ and
$p_{S'}(x)$ denote the probabilities of releasing the
integer vector $x$ before normalization. Independence
of the noise draws and the triangle inequality give
\[
  \frac{p_S(x)}{p_{S'}(x)}
  =\beta^{\|x-s_Q(S)\|_1-\|x-s_Q(S')\|_1}
  \le\beta^{-\|s_Q(S)-s_Q(S')\|_1}
  \le\beta^{-\Delta}.
\]
Summing over any set of outputs proves pure central
differential privacy with budget
$\alpha_0=\Delta\log(1/\beta)$. Normalization preserves
this guarantee by postprocessing. For a prescribed
positive rational budget $\alpha$, we can take
$\beta=\Delta/(\Delta+\alpha)$. Since $\log(1+x)\le x$
for $x\ge0$, we have
$\alpha_0=\Delta\log(1+\alpha/\Delta)\le\alpha$.

Appendix~\ref{app:integer-procedures} describes how we sample the
noise in~\eqref{eq:geometric} using independent, exactly uniform
integer draws, verify the probability bounds, and implement
randomized response.

\paragraph{Bounds on the error due to noise.}
For any integer $t\ge1$, summing the two tails
of~\eqref{eq:geometric} gives
$\Prb\{|\zeta|\ge t\}=2\beta^t/(1+\beta)$.
For $p$ released sums and $\delta_z\in(0,1)$, the
condition $2p\beta^t\le\delta_z$ therefore suffices
to bound every absolute noise value by $t$ with
probability at least $1-\delta_z$. Since $|\zeta|>t$ is equivalent to
$|\zeta|\ge t+1$ for integer $t$, we can use the
sharper condition
\[
  p\Prb\{|\zeta|>t\}
  =\frac{2p\beta^{t+1}}{1+\beta}\le\delta_z,
  \qquad t\in\{0,1,\ldots\}.
\]
By the union bound over the $p$ sums, with probability
at least $1-\delta_z$ the absolute error in every
normalized statistic is at most $t/(nQ^2)$. We use
the sharper condition for the binary counts in
Section~\ref{sec:application}.

We choose the noise parameter and the error bound separately
for training and assessment. For one public tree, we release
$p_{\rt}=2N$ sums for training and $p_{\ra}=2N+1$ sums
for assessment when we include $T^{\mathrm{int}}$.
We denote the respective bounds on the absolute noise
in each sum by $t_{\rt}$ and $t_{\ra}$. Each pruning has at most $m$ leaves and
$\nu_{gj}+|w_{gj}|=2\mu_{gj}\le2$ by~\eqref{eq:moments}.
The common second moment has coefficient one
in~\eqref{eq:assessrisk}. Thus, for the integer release,
we replace $\eta_{\rt}$ in~\eqref{eq:trainingerrors}
and $\eta_{\ra}$ in~\eqref{eq:assessnoise} by
\begin{equation}\label{eq:discreteradii}
  \eta_{\rt}^{\mathrm{int}}=\frac{2m t_{\rt}}{n_{\rt}Q^2},
  \qquad
  \eta_{\ra}^{\mathrm{int}}=\frac{(2m+1)t_{\ra}}{n_{\ra}Q^2}.
\end{equation}
We choose $t_{\rt}$ and $t_{\ra}$ so that the respective
failure probabilities are at most $\delta_{\rt,z}$
and $\delta_{\ra,z}$. With these substitutions, the
proofs of Theorems~\ref{thm:selection} and~\ref{thm:assessment}
apply to the quantized targets.

Appendix~\ref{app:quantized-risk} bounds the effect of target
quantization on risks and risk differences.
Appendix~\ref{sec:alternativerelease} compares the error bounds for
releasing statistics at all nodes and at the finest leaves alone.

%% file: sections/07_validation.tex
\section{Exact Calculations and Simulation Results}
\label{sec:validation}

We first calculate how the leaf limit affects the minimum
risk under a fixed local privacy budget. We then check
whether reconstruction preserves the tree partition and
calculate the computational cost and sample requirements.
Finally, we simulate how often the assessment rules avoid
further training and measure the effect on prediction risk.

\subsection{Minimum risk with at most four leaves}
\label{subsec:four-leaf-example}

For $i=0,\ldots,7$, let $p_i=\Prb\{H=i\}$. We take
$Y=y_H$ almost surely, where
\[
  (p_0,\ldots,p_7)=\tfrac18(1,1,2,0,2,0,1,1),
  \qquad
  (y_0,\ldots,y_7)=(0,0,1,1,0,0,1,1).
\]
The public tree $\cT$ has depth three, $15$ nodes, and
eight finest leaves, one for each integer from $0$ to $7$.
The leaves for $3$ and $5$ have probability zero.
Each split divides the ordered integers into two groups
of equal size. We send a real input $h$ to the left if
$h$ is at most the midpoint between the two central
integers and to the right otherwise.
The root separates $0,\ldots,3$ from $4,\ldots,7$.
Since
\[
  \Prb\{Y=1\mid H\le 7/2\}
  =\Prb\{Y=1\mid H>7/2\}=\Prb\{Y=1\}=1/2,
\]
the binary target is independent of the first split.
The constant prediction $1/2$ therefore minimizes the
risk for both the one-leaf and the two-leaf summaries.
At depth two, the four leaves group the values into
$\{0,1\}$, $\{2,3\}$, $\{4,5\}$, and $\{6,7\}$,
with respective target values $0,1,0,1$.

For $\varepsilon=\log 4$, we use the same catalog
$\cG=\cG_{5,4}\cup\{(1/2)\}$ for $m=1,2,3,4$.
By~\eqref{eq:catalogcount}, $\cG_{5,4}$ contains
$209$ codebooks. We add $(1/2)$ because the grid
$\{0,1/5,\ldots,1\}$ omits the optimal constant.
We evaluate~\eqref{eq:leafcost} and~\eqref{eq:dp}
using the exact probabilities of $(H,Y)$ without noise.
Exhaustive enumeration of all permitted prunings, index
assignments, and codebooks in rational arithmetic gives
the same minima as the dynamic program (Table~\ref{tab:risks}).

\begin{table}[H]
\centering
\caption{Minimum risk over $\cF$ for each leaf limit $m$ at
$\varepsilon=\log 4$ with the same $210$ codebooks. The gain
is the one-leaf minimum $1/4$ minus the minimum for $m$.}
\label{tab:risks}
\begin{tabular}{@{}rrrr@{}}
\toprule
Leaf limit $m$ & Minimum risk & An optimal codebook & Gain over one leaf\\
\midrule
1 & $1/4$ & $(1/2)$ & $0$\\
2 & $1/4$ & $(1/2)$ & $0$\\
3 & $57/250$ & $(2/5,4/5)$ & $11/500$\\
4 & $4/25$ & $(1/5,4/5)$ & $9/100$\\
\bottomrule
\end{tabular}
\end{table}

We now show that the four-leaf predictor attains the
minimum risk available from $H$. Let $Z$ be the output of
any channel satisfying~\eqref{eq:localprivacy} with
$\varepsilon=\log 4$. For each measurable output set $B$,
let $P_y(B)=\Prb\{Z\in B\mid Y=y\}$. Averaging
\eqref{eq:localprivacy} over the laws of $H$ given $Y=0$
and $Y=1$, in both orders, gives
\[
  \tfrac14 P_0(B)\le P_1(B)\le 4P_0(B).
\]
Since the two target values are equally probable, Bayes'
rule gives $1/5\le p(Z)\le4/5$ almost surely, where
$p(Z)=\Prb\{Y=1\mid Z\}$. For any decoder $g$, the
conditional expected squared error satisfies
\[
  \E[(Y-g(Z))^2\mid Z]
  =p(Z)(1-p(Z))+(p(Z)-g(Z))^2\ge 4/25.
\]
Assigning indices $1,2,1,2$ to the four consecutive
leaves and using the codebook $(1/5,4/5)$ attains this
bound. By~\eqref{eq:rr}, the channel retains the
assigned index with probability $4/5$. The risk is
$(4/5)(1/5)^2+(1/5)(4/5)^2=4/25$. Thus, for $m=4$,
$\Rstar=\Wstar=V_{\log 4}(P;H)=4/25$.

We also compared the dynamic program with exhaustive
enumeration for $r=2$, all $55$ codebooks in
$\cG_{4,3}$, and leaf limits from one to eight.
Further checks covered repeated codebook entries, empty
leaves, $\varepsilon=0$, a tree with one leaf, zero
moments, negative released statistics, and parent
statistics that differed from the sums for the children.
For binary targets, the unperturbed statistics satisfy
$\sum_{v\in\pi}B_v=T=1/2$ for every pruning in this
example. With $m=2$ and the catalog in Table~\ref{tab:risks},
we increased $B_v$ at the left child of the root by $1/8$.
The one-leaf minimum remained $1/4$. For two leaves,
using the common value $T$ in~\eqref{eq:empiricalobjective}
gave a minimum of $31/200$. Substituting the sum of the
perturbed leaf statistics for $T$ increased this minimum
to $31/200+1/8=7/25$. Since $31/200<1/4<7/25$, the
minimizing leaf count changed from two to one.
The repository cited in Appendix~\ref{app:reproducibility}
records the enumeration counts and implementation checks.

Appendix~\ref{subsec:reconstruction-check} verifies that reconstruction
from two reference values preserves the partition of this tree.

\subsection{Computational cost and sample requirements}

For the $210$ codebooks in Table~\ref{tab:risks},
$\sum_{g\in\cG}k_g=721$. Evaluating~\eqref{eq:leafcost}
at all $N$ nodes therefore requires $721N$ index costs.
In Table~\ref{tab:resources}, we count an allocation
$(t,s-t)$ in~\eqref{eq:dp} only if both child subtrees
can attain the assigned leaf counts. To count predictor
descriptions exactly, we replace $\Cat_{s-1}$ in
\eqref{eq:modelcount} by $p_{\mathrm{root}}(s)$.

\begin{table}[H]
\centering
\caption{Counts for complete public trees of depth $L$ with
leaf limit $m$, before truncation. The index costs and
feasible allocations are counted over all $210$ codebooks.
The number of feasible pairs $(v,s)$ is for one codebook.
The description counts for $L=10$ are computed combinatorially.}
\label{tab:resources}
\begin{tabular}{@{}rrrrr@{}}
\toprule
$(L,m)$ & Index costs & Allocations & Feasible pairs & Predictor descriptions\\
\midrule
$(3,4)$ & $10{,}815$ & $3{,}780$ & $28$ & $208{,}509$\\
$(10,4)$ & $1{,}475{,}887$ & $643{,}860$ & $4{,}092$ & $208{,}509$\\
$(10,16)$ & $1{,}475{,}887$ & $3{,}200{,}400$ & $6{,}128$ &
  $4{,}233{,}919{,}546{,}631{,}910{,}653$\\
\bottomrule
\end{tabular}
\end{table}

With $m=4$, truncating the depth-ten tree at depth three
preserves every permitted pruning
(Section~\ref{sec:alternativerelease}). The number of
descriptions remains $208{,}509$, but the number of index
costs falls from $1{,}475{,}887$ to $10{,}815$. The counts
exclude encoder and predicate evaluation, computation of
the statistics, noise generation, verification, and the
bit complexity of rational arithmetic.

\paragraph{Risk bound for independent training and assessment.}
We calculate the risk bound for the depth-three tree with
$m=4$ and $\varepsilon=\log 4$ using the Laplace releases
of Proposition~\ref{prop:sensitivity}. For this calculation,
we use only the $209$ codebooks in $\cG_{5,4}$.
Omitting $(1/2)$ removes one description for each of the
nine permitted prunings, so~\eqref{eq:modelcount} gives
$M_{\cF}=208{,}500$. We take
$n_{\rt}=n_{\ra}=131{,}072$ and
$\alpha_{\rt}=\alpha_{\ra}=1$. For the sampling and noise
bounds, we use the failure probabilities
\[
  \delta_{\rt,s}=\delta_{\rt,z}=\delta_{\ra,z}
    =\delta_L=1/250,\qquad \delta_U=\delta_+=1/500.
\]
Substituting $N=15$, $d=4$, and the specified sample
sizes and budgets into~\eqref{eq:trainingerrors},
\eqref{eq:assessnoise}, and the one-sided sampling
bound $\rho$ in Section~\ref{sec:certificates} gives
\begin{equation}\label{eq:planningradii}
  \sigma_{\rt}\le\frac{35}{4096},\qquad
  \eta_{\rt}\le\frac9{2048},\qquad
  \rho(\delta_U)=s_+\le\frac{11}{2048},\qquad
  \eta_{\ra}\le\frac{729}{131072}.
\end{equation}
For exact minimization of the noisy training objective,
\eqref{eq:grid} and~\eqref{eq:selection} give
$R(\hat\theta)\le\Wstar+h_q+2e_{\rt}$.
Combining this bound with~\eqref{eq:coverage} and the
first inequality in~\eqref{eq:resolution} gives
\[
  R(\hat\theta)\le U_{\hat\theta}
    \le \Wstar+h_q+2e_{\rt}+u_{\ra}.
\]
The two training bounds, the three one-sided sampling
bounds for assessment, and the shared assessment noise
bound have total failure probability at most
$4/250+2/500=0.02$ by the union bound.
Thus, with probability at least $0.98$ over the two
independent samples and the Laplace noise, the bounds
in~\eqref{eq:coverage} hold together with the displayed
inequalities. For $\Wstar\le4/25$, as in
Section~\ref{subsec:four-leaf-example}, substituting
$h_q=1/100$ and the bounds in~\eqref{eq:planningradii}
gives
\begin{equation}\label{eq:planningresult}
  U_{\hat\theta}
  \le\frac4{25}+\frac1{100}
      +2\!\left(\frac{35}{4096}+\frac9{2048}\right)
      +2\!\left(\frac{11}{2048}+\frac{729}{131072}\right)
  =\frac{356753}{1638400}<0.22.
\end{equation}
The two sample sizes total $262{,}144$ labeled records.
We did not draw these samples.

\paragraph{Risk differences under the integer release.}
We return to the distribution and all $210$ codebooks
in Table~\ref{tab:risks}. For $n_{\ra}=10^6$ independent
assessment records and $m=4$, we calculate a simultaneous bound on
the absolute errors of the noisy risk estimates for all
$208{,}509$ predictor descriptions. Since the targets
are binary, we take $Q=1$. The $30$ node statistics and
the common second moment give $31$ integer sums before
normalization. The sensitivity bound is $2d+1=9$, so
$\beta=15/16$ in~\eqref{eq:geometric} gives the central
privacy budget $9\log(16/15)$.
We allocate failure probability $1/200$ each to the
sampling and noise bounds. By~\eqref{eq:sigma} and the
geometric tail formula in Section~\ref{sec:implementation},
\[
  \sigma(10^6,208{,}509,1/200)\le\frac1{320},
  \qquad
  \frac{2\cdot31\,(15/16)^{161}}{1+15/16}<\frac1{200}.
\]
Thus we can take $t_{\ra}=160$ in~\eqref{eq:discreteradii}.
Combining the sampling and noise bounds gives, with
probability at least $0.99$ over the sample and the noise,
\[
  \max_{\theta\in\cF}
    |\widetilde R_{\ra}(\theta)-R(\theta)|
  \le\frac1{320}+\frac{9\cdot160}{10^6}
  =\frac{913}{200000}=0.004565.
\]
For any nonempty subfamily of $\cF$, the minimum noisy
risk therefore differs from the minimum population risk by
at most $0.004565$ on the same event.

We illustrate the decision rules in~\eqref{eq:decisions}
using the one-leaf family as the baseline. Suppose the noisy
minima for $m=1,2$ and the noisy risk of the four-leaf
predictor in Table~\ref{tab:risks} equal their population
values. Subtracting $0.004565$ from each estimate for a
lower bound and adding $0.004565$ for an upper bound gives
\[
\begin{aligned}
  L_B-U_{\hat\theta}&=0.09-2(0.004565)=0.08087
    &&\text{for the four-leaf predictor},\\
  U_B-L_{\cF}&=0+2(0.004565)=0.00913
    &&\text{for the family with at most two leaves}.
\end{aligned}
\]
The second bound rules out a gain of $0.01$ within the
finite family with at most two leaves. The $0.99$ guarantee
concerns the error bound. It gives no probability for exact
agreement between the noisy estimates and the population risks.

In a separate run with $16$ public training records
and $16$ public assessment records, we checked the noise
sampler and the prediction procedure. The resulting risk
bounds were uninformative.

\input{sections/18_synthetic_comparison}

%% file: sections/18_synthetic_comparison.tex
\subsection{Effect of the assessment sample size on the benefit of training}
\label{subsec:synthetic-reuse}

We compare fitting $\theta_A$ from the released assessment
counts with training on the reserved records. We measure risk
under the uniform distribution $U$ over the entire public
synthetic pool and count the records each procedure would
process.

\paragraph{Pool and predictor families.}
For $h,y\in\{0,1\}$, the pool of $M=100{,}000$ records
contains $32{,}500$ copies of $(h,y)$ if $h=y$ and
$17{,}500$ if $h\ne y$.
The public tree splits at the root according to whether
$H=0$ or $H=1$. We take $m=2$ and $\varepsilon=\log 4$.
The catalog $\cG_{10,2}$ contains $11$ one-entry and $66$
two-entry codebooks, including those with repeated entries.
For a codebook of length $k$, there are $k$ assignments
to the root and $k^2$ assignments to the two leaves.
Enumerating all $11(1+1)+66(2+4)=418$ descriptions gives
$R^*_{U,\cF}=0.242$. We consider two choices of public
predictor $\theta_0$. The constant prediction $0.5$ has
pool risk $0.25$. Binary randomized response on $H$
with codebook $(0.4,0.6)$ attains the minimum $0.242$.

Let $\mathcal C$ consist of all $\log 4$-locally private
predictors based on the permitted summaries. Since the
two-leaf summary determines $H$, this class permits every
such predictor based on $H$. Since the two values of $H$ are
equally probable, the argument in
Section~\ref{subsec:four-leaf-example} gives
$0.2\le\Prb\{H=1\mid Z\}\le0.8$ almost surely.
The conditional means of $Y$ given $H=0$ and $H=1$ are
$0.35$ and $0.65$, respectively. Since $Y$ and $Z$ are
conditionally independent given $H$ for a fixed predictor,
\[
  M_Z=\E[Y\mid Z]=0.35+0.30\Prb\{H=1\mid Z\}
  \in[0.41,0.59]\quad\text{almost surely}.
\]
The conditional mean minimizes expected squared error.
Since $Y$ is binary, the risk of any decoder is at least
\[
  \E[M_Z(1-M_Z)]
  =\tfrac14-\E[(M_Z-0.5)^2]
  \ge\tfrac14-0.09^2=0.2419.
\]
Binary randomized response on $H$ gives the two posterior
probabilities $0.2$ and $0.8$. The decoder $(0.41,0.59)$
therefore attains equality \parencite{privacy2026}.
Thus $R^*_{U,\mathcal C}=0.2419$. The largest reductions
in pool risk are $0.25-0.2419=0.0081$ relative to the
constant predictor and $0.242-0.2419=0.0001$ relative
to the predictor with codebook $(0.4,0.6)$. We request
$\gamma=0.005$ in both cases. Only the constant predictor
admits an improvement of this size.

\paragraph{Sampling and private releases.}
Before the simulation, we specified the pool, catalog,
decision rules, random seeds, and six assessment sample
sizes. For each size in Table~\ref{tab:synthetic-two-anchor},
we ran $1{,}000$ paired replicates. In each replicate,
we sampled $n_{\ra}$ records uniformly without replacement
by drawing the four assessment counts from the multivariate
hypergeometric distribution. Subtracting these counts
from the pool counts gave the counts for the remaining
$n_{\rt}=M-n_{\ra}$ records. We added independent
two-sided geometric noise with $\beta=2/3$ to each
count in both samples. The replacement sensitivity of
each count vector is two. Under the independent uniform
draws specified in Section~\ref{sec:implementation},
each mechanism therefore satisfies pure central
differential privacy with budget $2\log(3/2)<1$.
The public simulation used the pseudorandom streams
specified in Appendix~\ref{app:reproducibility}.

For the four assessment counts, the geometric tail bound
gives $t=15$ at $\delta_z=0.01$. With $\delta_s=0.04$,
we used $\log(2p/\delta_s)=\log 200<5.3$ in
\eqref{eq:gatesampling} and rounded the resulting sampling
bound $s$ upward to the next multiple of $10^{-6}$.
Under the sampling and noise assumptions of
Theorem~\ref{thm:pairedgate}, the bounds on all pairwise
risk differences therefore hold simultaneously with
probability at least $95\%$ in each replicate over the
partition and the assessment noise. We verified
the rounding and the decisions using integer or rational
arithmetic.

\paragraph{Procedures compared.}
Within each replicate, we used the same partition and
noise draws for five procedures and both choices of
$\theta_0$. Retaining $\theta_0$ without assessment
requires no records from the pool. Returning $\theta_A$
fitted by~\eqref{eq:assessment-erm-and-bound} requires
only the $n_{\ra}$ assessment records. Rules~0 and~2
also use these records to decide whether to train.
The fifth procedure always performs the assessment
and then returns $\theta_T$, the predictor minimizing
the noisy empirical risk on the reserved records.
It processes all $M$ records. Training on the reserved
records alone would require $M-n_{\ra}$ records.
For both $\theta_A$ and $\theta_T$, the simulation code
resolves ties by codebook first and leaf count second.
We order codebooks by length and then lexicographically.
Giving priority to fewer leaves as specified
after~\eqref{eq:dp} selected the same predictors in all
$6{,}000$ assessment fits and all $6{,}000$ training fits.

Both rules use the general bound $h_q=1/400$ from
Proposition~\ref{prop:grid} on $R^*_{U,\cF}-R^*_{U,\mathcal C}$.
By Proposition~\ref{prop:same-release-selection}, the
conditions for skipping training are
\[
  B(\theta_0)+h_q<\gamma\quad\text{for rule~0},
  \qquad
  \min\{B(\theta_0),B(\theta_A)\}+h_q<\gamma
  \quad\text{for rule~2}.
\]
When training is skipped, rule~0 returns $\theta_0$.
Rule~2 returns the predictor with the smaller bound,
resolving ties in favor of $\theta_0$. When either
rule runs training, it returns $\theta_T$. We generated
the training counts and noise even when a rule skipped
training so that we could compare the procedures on
the same draws. For each rule, we report the number of
records it would process if run on its own.

\input{sections/synthetic_comparison_table}

\paragraph{Risk and number of records processed.}
The predictor $\theta_T$ attained the minimum pool risk
of $0.242$ in $\cF$ in every replicate at all six sample
sizes. With $n_{\ra}=50$, the mean pool risk of $\theta_A$
was $0.259166$. Both rules ran training in every replicate.
Training reduced the mean risk relative to $\theta_A$
by $0.017166$ and required $99{,}950$ additional records.
Since $R_U(\theta_T)$ was constant across replicates,
the Monte Carlo standard error was $0.00070694$ for
both the mean of $R_U(\theta_A)$ and the mean of the
paired differences $R_U(\theta_A)-R_U(\theta_T)$.
Relative to the two public predictors, the reductions
were $0.008$ for the constant predictor and zero for
the predictor with codebook $(0.4,0.6)$.

With $n_{\ra}=5{,}000$, $\theta_A$ attained the minimum
risk in $\cF$ in every replicate. The paired bound
$B(\theta_A)+h_q$ ruled out a further reduction of
$0.005$ in $873$ of the $1{,}000$ replicates. With the
constant public predictor, rule~0 processed all
$100{,}000$ records in every replicate. Rule~2 processed
$5{,}000+0.127\times95{,}000=17{,}065$ records on average.
Returning $\theta_A$ alone required $5{,}000$ records.
With $20{,}000$ or $50{,}000$ assessment records, rule~2
skipped training in every replicate and matched both
the risk and the record count of returning $\theta_A$
alone. Rule~0 continued to train in every replicate
when the public predictor was constant.

We also computed separate upper and lower bounds on
$R_U(\theta_A)$ and $R^*_{U,\cF}$, respectively.
We clipped each bound to $[0,1]$ and subtracted the lower
bound from the upper bound. We then clipped the difference
to $[0,1]$ and added $h_q$. The resulting
bound never ruled out the requested reduction at any
of the six sample sizes. The paired bound $B(\theta_A)+h_q$
ruled it out in $87.3\%$, $100\%$, and $100\%$ of the
replicates at the three largest sizes, respectively.
Using $B(\theta_A)+h_q$ alone gave the same training
decisions as rule~2 in every replicate. When $\theta_0$
attained the minimum in $\cF$, rule~0 also made the same
decisions. In this simulation, additionally computing
$B(\theta_0)$ reduced neither risk nor the
number of records processed.

%% file: sections/synthetic_comparison_table.tex
\begin{table}[H]
\centering
\caption{Pool risks and records processed in $1{,}000$ paired
replicates per assessment sample size. The Monte Carlo
standard error (SE) of the mean risk of $\theta_A$ is the
sample standard deviation divided by $\sqrt{1{,}000}$.
For each public predictor, the training fraction is the
proportion of replicates in which the rule ran training.
Rule~2 gave the same results for both public predictors.
Its record count includes assessment and any training.}
\label{tab:synthetic-two-anchor}
\setlength{\tabcolsep}{4pt}
\begin{tabular*}{\linewidth}{@{\extracolsep{\fill}}rrrrrrrr@{}}
\toprule
& \multicolumn{2}{c}{Pool risk of $\theta_A$}
& \multicolumn{2}{c}{Rule~0 training fraction}
& \multicolumn{3}{c}{Rule~2}\\
\cmidrule(lr){2-3}\cmidrule(lr){4-5}\cmidrule(lr){6-8}
$n_{\ra}$ & Mean & SE & Constant & $(0.4,0.6)$
& Mean risk & \shortstack{Training\\fraction}
& \shortstack{Mean\\records}\\
\midrule
$50$ & $0.259166$ & $0.00070694$ & $1.000$ & $1.000$ & $0.242000$ & $1.000$ & $100{,}000$\\
$200$ & $0.244594$ & $0.00010560$ & $1.000$ & $1.000$ & $0.242000$ & $1.000$ & $100{,}000$\\
$1{,}000$ & $0.242094$ & $0.00001948$ & $1.000$ & $1.000$ & $0.242000$ & $1.000$ & $100{,}000$\\
$5{,}000$ & $0.242000$ & $0$ & $1.000$ & $0.127$ & $0.242000$ & $0.127$ & $17{,}065$\\
$20{,}000$ & $0.242000$ & $0$ & $1.000$ & $0.000$ & $0.242000$ & $0.000$ & $20{,}000$\\
$50{,}000$ & $0.242000$ & $0$ & $1.000$ & $0.000$ & $0.242000$ & $0.000$ & $50{,}000$\\
\bottomrule
\end{tabular*}
\end{table}

%% file: sections/12_application.tex
\section{Private Prediction and Further Training on Covertype}
\label{sec:application}

We compare private predictors based on two public trees
and ask whether fitting on protected records reduces risk
relative to fitting on public data alone. On a disjoint set of
Covertype records, we then decide whether to use the records
reserved for further training. In each study, we report the
prespecified analysis separately from comparisons developed
after inspecting the assessment results.

\subsection{Prediction task, record allocation, and public trees}
\label{subsec:application-protocol}

Covertype contains $581{,}012$ records, each describing a
forest cell in one of four Colorado wilderness areas
\parencite{blackard1998covertype}. We use the identity encoder,
so $H$ consists of the $54$ integer cartographic features.
We predict whether the cover type is Lodgepole Pine, with
$Y=\ind\{\text{cover type}=2\}$. As in~\eqref{eq:risk},
we average the squared prediction error on each record over
the possible outputs of randomized response. We evaluate
this expectation exactly.

We recorded the original protocol locally before acquiring
the data file, without external preregistration. A PCG64
permutation of the record indices with seed $2401$ and no
target stratification assigned $20{,}000$ records to public
development, $200{,}000$ to protected training, and
$200{,}000$ to protected assessment. We reserved the
remaining $161{,}012$ records for the second study.
Covertype is publicly available. Our privacy guarantee
concerns the mechanisms' use of each complete feature--target
record in its fixed training or assessment role. It excludes
the public development sample.

We used only the development sample to construct both trees
before private fitting. We standardized the $54$ features and
fitted an $\ell_2$-regularized logistic regression with
$C=1$ and an intercept. We used L-BFGS with tolerance
$10^{-8}$ and at most $1{,}000$ iterations. For each input
$h$, we compute the fitted log-odds by summing the $54$
feature contributions in a fixed order using the stored
binary64 parameters and then adding the intercept. We
replace any nonfinite result by zero, multiply by $4096$,
clip to $[-2^{20},2^{20}]$, and round to the nearest
integer, resolving ties in favor of the even integer.
We denote this integer score by $u(h)$.

We used the classification and regression tree (CART)
algorithm to fit a \emph{score tree} that splits on $u(h)$
and an \emph{all-coordinate tree} that can split on any
of the $54$ original features. For both trees, we used
Gini impurity, maximum depth three, at least $100$
development records per leaf, and seed $2401$. We rounded
each threshold down to an integer and assigned equality
to the left child. The protocol allowed us to extend shorter
paths by adding predicates that always send inputs left.
Both fitted trees already had eight finest leaves at depth
three, each containing development records.
For each tree and each $m\in\{1,2,4\}$, we permit every
pruning with at most $m$ leaves and every index assignment. We use $r=e^\varepsilon=4$ in~\eqref{eq:rr} and the same
catalog $\cG_{10,4}$ at all three leaf limits. It contains
all $1{,}364$ nondecreasing codebooks of lengths one through
four on $\{0,1/10,\ldots,1\}$, including repeated entries.
In the main comparison, the all-coordinate family is the
baseline and $m=4$ for both trees. Reducing $m$ to two
restricts both families, so a gain at $m=2$ need not
persist at $m=4$.

Appendix~\ref{app:score-check} shows why each integer comparison in
the score tree gives the same split as a comparison of the
KAHM reconstructions of the scaled score and threshold.

\subsection{Private releases and the risks they estimate}
\label{subsec:application-releases}

In the first study, we measure risk under the uniform
distribution over the fixed assessment sample $S$ of
$n=200{,}000$ records. As in Appendix~\ref{app:application},
we denote this risk by $R_S(\theta)=\widehat R_S(\theta)$.
For a tree $\cT$ and a given leaf limit, we write
$\cF_{\cT}$ for its finite predictor family and
$R^*_{S,\cT}=\min_{\theta\in\cF_{\cT}}R_S(\theta)$ for
the minimum risk in that family.

We released two count vectors for the training sample and
two for the assessment sample. Each vector covers both
trees and both target values. The first contains $2\cdot8\cdot2=32$ counts at
the finest leaves and the second $2\cdot15\cdot2=60$
counts at all nodes. A record reaches one finest leaf
and visits four nodes in each tree. The respective
$\ell_1$ sensitivities under replacement are therefore
at most $4$ and $16$. For the release at all nodes,
we divide the released count for $Y=1$ at the root of
the score tree by $n$ to estimate the common second
moment in~\eqref{eq:assessrisk} for both trees, since
$Y^2=Y$.
We allocated a central privacy budget of $1/2$ to each
release on each sample. We added independent two-sided
geometric noise as in~\eqref{eq:geometric}, with
$\beta=8/9$ for the finest leaves and $\beta=32/33$ for
all nodes. By composition on each sample, the two releases
together satisfy pure central differential privacy with
budget
\[
  \alpha_{\mathrm{role}}=4\log(9/8)+16\log(33/32)<1.
\]
The training and assessment samples have disjoint sets
of record indices. By Proposition~\ref{prop:completeprivacy},
the same budget covers the four releases jointly, including
the predictors, bounds, and decisions computed from them.
We drew noise once for each vector under the assumptions
in Section~\ref{sec:implementation}. We did not release
raw counts, individual losses or paths, noise seeds,
numbers of calls to the sampler, or timings that depend
on protected records.

For each assessment release, we chose an absolute error
bound $t$ for all $p$ counts so that
$2p\beta^{t+1}/(1+\beta)\le1/200$. This gives $t=74$
for the finest leaves and $t=305$ for all nodes.
By Proposition~\ref{prop:note24-binary-envelope} and
the argument for all nodes in Appendix~\ref{app:application},
the respective bounds on absolute risk error are
\[
  \frac{8\cdot74}{200{,}000}=0.00296,\qquad
  \frac{(2m+1)\cdot305}{200{,}000}=0.013725\quad\text{at }m=4.
\]
Each risk bound holds for every predictor in the family
on the same event, so it also bounds the error in the
estimated minimum risk. Conditional on the records and training
output, the union bound gives joint coverage of at least
$1-2/200=0.99$ over the assessment noise for both trees,
all three leaf limits, and both release methods.

The population bounds additionally assume that the
assessment records are independent draws from a common
law $P$, independent of the public construction and training
output. The spatial sampling design does not establish
this assumption. For each of the $2\cdot3\cdot2=12$
combinations of tree, leaf limit, and release method,
we bound the upper tail of the empirical minimum as in
the proof of Theorem~\ref{thm:assessment}. We also bound
both tails of the empirical risk of the predictor fixed
before assessment. Its population risk bounds the family
minimum from above. Allocating failure probability $1/900$ to
each sampling bound gives joint coverage of at least
$1-36/900-2/200=0.95$ under the additional assumption.

\subsection{Results of the prespecified comparison}
\label{subsec:application-original}

We specified a risk target of $0.23$ and a requested gain
of $0.01$. For each release method, we minimized the
noisy training objective using~\eqref{eq:leafcost}
and~\eqref{eq:dp}. Table~\ref{tab:application_risk}
gives the original assessment intervals at $m=4$ and
the refinements derived in Section~\ref{subsec:application-refinement}.
With the finest-leaf release, the fitted score predictor
$\hat\theta$ uses two leaves and codebook $(0.3,0.6)$.
Its original upper risk bound of $0.23068178$ exceeds
$0.23$, so the interval does not certify the target.
The fitted all-coordinate predictor uses three leaves.

\input{sections/application_results_table}

Taking the finite all-coordinate family as $\cB$ and
the finite score family as $\cF$, we obtain from the
original finest-leaf intervals in Table~\ref{tab:application_risk}
and~\eqref{eq:decisions} the following lower bound on the
feasible gain and upper bound on the class gain,
\[
\begin{aligned}
  L_B-U_{\hat\theta}&=0.22951052-0.23068178=-0.00117126,\\
  U_B-L_{\cF}&=0.23543052-0.22476178=0.01066874.
\end{aligned}
\]
Since the lower bound is below $0.01$ and the upper
bound exceeds $0.01$, the comparison remains unresolved.
The release at all nodes also leaves it unresolved.

Appendix~\ref{app:leaf-comparisons} examines the effect of increasing
the leaf limit on the score tree from two to four.

\subsection{Refining the bounds after assessment}
\label{subsec:application-refinement}

\begin{figure}[htbp]
\centering
\includegraphics[width=\linewidth]{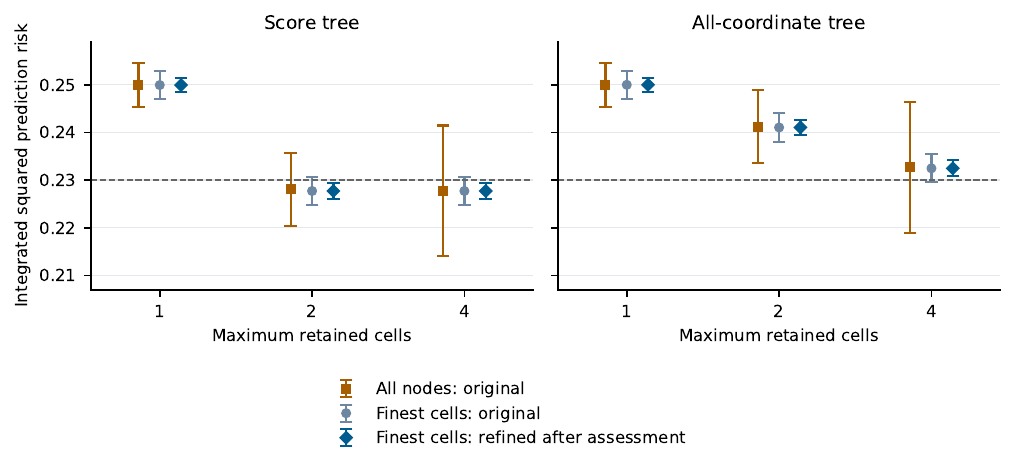}
\Description{Each panel shows intervals for the risk of fitted
predictors at leaf limits of one, two, and four. At limits of
two and four, the refined score-tree intervals lie below 0.23.
All original score-tree intervals cross or lie above 0.23.
No interval for the all-coordinate tree lies wholly below 0.23.}
\caption{Risk of the fitted predictors on the $200{,}000$ fixed
assessment records. The horizontal axis gives the leaf limit.
Squares and circles show the original estimates from the releases
at all nodes and at the finest leaves, respectively. Diamonds show
the unchanged finest-leaf estimates with the intervals refined
after assessment. The dashed line marks the risk target of $0.23$.
The intervals have joint coverage of at least $99\%$ over the
assessment noise.}
\label{fig:application_intervals}
\end{figure}

After inspecting the original intervals, we derived
tighter bounds from the same finest-leaf counts. For a
predictor $\theta$ based on $\cT$, the coefficient
$c_{\theta,\ell,y}$ in~\eqref{eq:note24-binary-histogram-risk}
is the expected squared error for target $y$ at finest
leaf $\ell$. On the event that every absolute count
error is at most $t=74$, we have
\[
  \widetilde N_{\cT,\ell,y}-t
  \le N^{\mathrm{raw}}_{\cT,\ell,y}
  \le \widetilde N_{\cT,\ell,y}+t.
\]
Since the loss coefficients are nonnegative, replacing
each observed count by its lower or upper bound gives
the corresponding risk bound in~\eqref{eq:note24-box-risks}.
We retain negative shifted counts. Minimizing the lower
and upper expressions separately over $\cF_{\cT}$ bounds
$R^*_{S,\cT}$. Proposition~\ref{prop:note24-box-refinement}
shows that each refined interval lies within the original
interval based on the uniform error bound $8t/n$.
For the fitted score predictor at $m=4$, the coefficients
sum to $4.4$ over the eight finest leaves and both target
values. The error bound falls to $4.4\cdot74/200{,}000=0.001628$.
With the same noisy risk estimate of $0.22772178$, we obtain
\[
  0.22609378\le R_S(\hat\theta)\le0.22934978<0.23.
\]
The refined interval certifies the risk target on the
fixed assessment sample (Figure~\ref{fig:application_intervals}).
It uses the same counts and the same simultaneous event,
so it requires no additional privacy budget or allocation
of failure probability.

\paragraph{Comparison with the all-coordinate tree.}
At the prespecified limit of four leaves, the refined
intervals in Table~\ref{tab:application_risk} give
\[
\begin{aligned}
  L_B-U_{\hat\theta}&=0.23081588-0.22934978=0.00146610,\\
  U_B-L_{\cF}&=0.23412516-0.22609378=0.00803138.
\end{aligned}
\]
The fitted score predictor improves on the finite
all-coordinate family by at least $0.00146610$, but
the class gain is at most $0.00803138$.
Thus, no predictor in the finite score family can achieve
a gain of $0.01$ over this baseline. If we allow all
$\log 4$-locally private predictors on the permitted
score-tree summaries, the upper bound increases to
$0.00803138+0.0025=0.01053138$, leaving the requested
gain unresolved. Within the score tree, the refined upper
bound on the reduction from increasing $m$ from two to
four is $0.22934978-0.22609378+0.0025=0.005756$,
including the grid allowance.
Appendix~\ref{app:leaf-comparisons} compares the two trees at
a limit of two leaves using the refined intervals.

\paragraph{Population risk.}
Under the additional sampling assumption in
Section~\ref{subsec:application-releases}, we add the
verified one-sided sampling bound $70185/16777216$ to
the refined upper endpoint for the fitted score predictor
at $m=4$. Rounding upward gives
\[
  R_P(\hat\theta)\le0.22934978+\frac{70185}{16777216}
  \le0.23353314.
\]
This bound does not certify the $0.23$ risk target.
The population intervals leave all reported comparisons
at the requested gain of $0.01$ unresolved.

\subsection{Retrospective comparison with fitting on public data alone}
\label{subsec:public-only}

To isolate the contribution of the $200{,}000$ protected
training records, we minimized the empirical risk on the
$20{,}000$ public development records alone for each tree
and leaf limit. We held the encoder, score, trees, catalog,
local privacy budget, and tie rules fixed. We specified
this comparison and fixed the six public predictors after
inspecting the original results and before computing the
new bounds.
For each public predictor and each corresponding private
fit, we computed the distribution of decoded predictions
at every finest leaf by summing the probabilities
in~\eqref{eq:rr} over indices with equal decoder values.
The distributions agreed exactly in all twelve comparisons,
even when the leaf counts differed (Table~\ref{tab:public-only}).
For example, at $m=4$ all three score predictors use
$(0.3,0.6)$. The public and finest-leaf fits assign indices
$1$ and $2$ to the left and right children of the root.
The all-node fit subdivides the left child into three
leaves, assigns index $1$ to each, and retains index $2$
for the right child.

\begin{table}[htbp]
\centering
\caption{Leaves retained for each tree, leaf limit, and training
method. Within each row, the three predictors give identical
distributions of decoded predictions for every input.}
\label{tab:public-only}
\begin{tabular}{@{}lrrrr@{}}
\toprule
& & & \multicolumn{2}{c}{Protected training sample}\\
\cmidrule(lr){4-5}
Tree & Leaf limit $m$ & Public sample & Finest leaves & All nodes\\
\midrule
Score & 1 & 1 & 1 & 1\\
Score & 2 & 2 & 2 & 2\\
Score & 4 & 2 & 2 & 4\\
All-coordinate & 1 & 1 & 1 & 1\\
All-coordinate & 2 & 2 & 2 & 2\\
All-coordinate & 4 & 3 & 3 & 4\\
\bottomrule
\end{tabular}
\end{table}

Since the prediction distributions agree for every input,
\eqref{eq:risk} gives equal risks for the three predictors
in each row under every joint law of $(H,Y)$ on
the specified domain. This equality requires no confidence
event. Differences in interval width reflect assessment
precision. The protected training records produced no risk
reduction for these fits. This conclusion need not hold
for other development samples, tasks, or families.
At $m=4$, the refined interval $[0.22609378,0.22934978]$
therefore also certifies the $0.23$ target for the public
score predictor on the fixed assessment sample. Subtracting
the lower bound on each finite family's minimum risk from
the upper bound on the public predictor's risk limits the
attainable reduction to $0.003256$ for the score tree and
$0.00330928$ for the all-coordinate tree. These bounds use
the original finest-leaf release and its simultaneous
count event.

\subsection{Prospective assessment before further training}
\label{subsec:prospective-gate}

In the second study, we applied rule~0 of
Section~\ref{subsec:public-rule} to decide whether to train
on the reserved records. We fixed the implementation,
the six public predictors, and the decision rule before
examining the new assessment results. We measure $R_U$
under the uniform distribution $U$ over all $M=161{,}012$
records set aside in Section~\ref{subsec:application-protocol},
including those reserved for training. We selected
$n_{\ra}=100{,}000$ assessment indices uniformly without
replacement by a partial Fisher--Yates permutation using
independent uniform integer draws. We drew this public
partition once, independently of the record values and
without a fixed seed. The remaining $n_{\rt}=61{,}012$
records were reserved for training.

The primary decision concerned the public score predictor
$\theta_0$ at $m=4$. We would skip training if
$U_H+h_q<0.01$, where $U_H$ is the paired upper bound
in~\eqref{eq:pairedgatebound} and $h_q=1/400$ accounts
for the decoder grid. On the simultaneous event in Theorem~\ref{thm:pairedgate},
the strict inequality rules out a reduction of at least
$0.01$ in $R_U(\theta_0)$ by any $\log 4$-locally private
predictor based on a permitted score-tree summary. If
$U_H+h_q\ge0.01$, we would train once on the reserved
records.

\paragraph{Privacy and coverage.}
We jointly released the $32$ finest-leaf counts for both
trees using two-sided geometric noise with $\beta=4/5$.
The replacement sensitivity is at most $4$, giving a
central privacy budget of $4\log(5/4)<1$. Training, if
required, would use the same mechanism on the reserved
records with independent noise. By Theorem~\ref{thm:pairedgate},
the budget $4\log(5/4)$ covers the entire procedure,
including the decision, for every fixed partition.

For $\delta_z=0.01$, Proposition~\ref{prop:note24-binary-envelope}
gives an absolute error bound of $t=36$ for all $32$
counts. For $\delta_s=0.04$, we used $s=187/50000$
in~\eqref{eq:gatesampling}. To verify this choice in
rational arithmetic, we set
$x=2n_{\ra}s^2/(1-(n_{\ra}-1)/M)$ and checked that
\[
  e^x\ge\sum_{i=0}^{15}\frac{x^i}{i!}
  >1600=\frac{2\cdot32}{\delta_s}.
\]
Thus $\omega=t+n_{\ra}s=410$. Conditional on the fixed
pool and public construction, the bounds for $U$ hold
simultaneously with probability at least
$1-\delta_s-\delta_z=0.95$ over the partition and noise.
For the uniform distribution on the selected assessment
sample alone, only the count errors enter the bounds,
giving at least $99\%$ coverage over the noise.

\paragraph{Decision for the full pool.}
For the public score predictor $\theta_0$, a maximizer
$\theta$ in~\eqref{eq:pairedgatebound} uses four leaves and the
codebook $(0.4,0.7)$. Its estimated risk reduction is
$\widetilde D_\theta=-0.00285992$. Since
$\|c_{\theta_0}-c_\theta\|_1=1.56$, the error bound is
$q_\theta=(410/100{,}000)\cdot1.56=0.006396$.
The paired bound, including the grid allowance, is
\[
  U_H+h_q
  =\underbrace{-0.00285992+0.006396}_{0.00353608}
    +1/400
  =0.00603608<0.01.
\]
We therefore retained $\theta_0$ without processing
any of the $61{,}012$ reserved records. The procedure processed
$100{,}000$ records. Unconditional training after assessment
would have required all $161{,}012$. This difference concerns
only the reserved training stage. We had already read
the public source file and used a separate sample of
$200{,}000$ training records in the first study.

In the second study, skipping training reduced the number
of records processed by the procedure. The same central
privacy budget applied whether or not we trained on the
reserved records.

\begin{table}[htbp]
\centering
\caption{Risk of the public score predictor $\theta_0$ at $m=4$
and upper bounds on the largest attainable risk reduction.
Both bounds include $h_q=1/400$. The prespecified decision uses
the paired bound for the full pool. Coverage is over the noise
for the selected sample and over both the partition and noise
for the full pool.}
\label{tab:prospective-gate}
\begin{tabular}{@{}llcrr@{}}
\toprule
& & & \multicolumn{2}{c}{Upper bound on reduction}\\
\cmidrule(lr){4-5}
Records & Coverage & Risk of $\theta_0$ & Paired & Separate\\
\midrule
Assessment sample & $\ge99\%$ & $[0.22561958,0.22878758]$ & $0.00250000$ & $0.00566800$\\
Full pool & $\ge95\%$ & $[0.20916358,0.24524358]$ & $0.00603608$ & $0.03858000$\\
\bottomrule
\end{tabular}
\end{table}

Table~\ref{tab:prospective-gate} also reports bounds based
on separate risk intervals. For the full pool, the lower
bound on the minimum risk $R^*_{U,\cF}$ in the finite
score family equals the lower bound on
$R_U(\theta_0)$. Subtracting the bound on $R^*_{U,\cF}$ from the upper
bound on $R_U(\theta_0)$ and adding $h_q$ gives
\[
   0.24524358-0.20916358+0.0025=0.03858.
\]
This bound leaves the requested reduction unresolved.
The paired bound uses the difference in loss coefficients
for each finest leaf and target value, so common
contributions cancel. It rules out
a reduction of $0.01$ over the full pool even though the
interval for $R_U(\theta_0)$ extends above $0.23$. Only
the interval for the selected assessment sample certifies
the absolute risk target of $0.23$.

\input{sections/19_retained_selection}

Appendix~\ref{subsec:application-resources} gives the computational
cost of the Covertype studies and describes the independent
verification of the results.

%% file: sections/application_results_table.tex
\begin{table}[htbp]
\centering\small
\caption{Risk intervals on the $200{,}000$ fixed assessment
records at $m=4$. The leaf count refers to the fitted predictor
and the minimum to its finite family. Joint coverage is at
least $99\%$ over the two assessment releases. The last two
rows use the original counts and predictors.}
\label{tab:application_risk}
\setlength{\tabcolsep}{3pt}
\begin{tabular*}{\linewidth}{@{\extracolsep{\fill}}llrcc@{}}
\toprule
Release and bound & Tree & Leaves & Fitted risk & Minimum risk \\
\midrule
All nodes, original & Score & 4 & $[0.21399801,0.24144801]$ & $[0.21399801,0.24144801]$ \\
All nodes, original & All-coordinate & 4 & $[0.21900930,0.24645930]$ & $[0.21862905,0.24607905]$ \\
Finest leaves, original & Score & 2 & $[0.22476178,0.23068178]$ & $[0.22476178,0.23068178]$ \\
Finest leaves, original & All-coordinate & 3 & $[0.22951052,0.23543052]$ & $[0.22951052,0.23543052]$ \\
\midrule
Finest leaves, refined & Score & 2 & $[0.22609378,0.22934978]$ & $[0.22609378,0.22934978]$ \\
Finest leaves, refined & All-coordinate & 3 & $[0.23081588,0.23412516]$ & $[0.23081588,0.23412516]$ \\
\bottomrule
\end{tabular*}
\end{table}

%% file: sections/19_retained_selection.tex
\subsection{Retrospective selection from the same assessment release}
\label{subsec:retained-selection}

After inspecting the second study's assessment results,
we fitted $\theta_A$ from the same released counts using
\eqref{eq:assessment-erm-and-bound} with the original
catalog and tie rules. For each tree and leaf limit,
$\theta_A$ and $\theta_0$ give identical distributions of
decoded predictions at every finest leaf. Their risks
therefore agree under any joint law of $(H,Y)$ on the
specified domain. Since $c_{\theta_A}=c_{\theta_0}$,
we also have $B(\theta_A)=B(\theta_0)$, so rule~2
selects $\theta_0$ on each tie. For the score tree at
$m=4$, both predictors give the same full-pool bounds
of $0.00603608$ and $0.03858$ in Table~\ref{tab:prospective-gate}.
The simultaneous event in
Proposition~\ref{prop:same-release-selection} covers
$\theta_A$ even though we selected it using the assessment
release. This retrospective comparison required no new
protected records, privacy budget, or failure probability.
Returning $\theta_A$ alone would have given the same risk
and bound using the same $100{,}000$ records. Since we
skipped training, we cannot report the risk of the predictor
that training on the reserved records would have produced.

%% file: sections/08_related.tex
\section{Related Work}
\label{sec:related-work}

We use privately released statistics to select a summary of $H$,
fit a predictor, and assess how much further training could
reduce prediction risk within $\cF$.

\subsection{Private prediction and assessment of attainable risk}

For $Y\in[0,1]$ and $0<\varepsilon<\infty$,
\textcite[Lemma~1 and Theorem~2]{privacy2026} show that a finite
codebook and randomized response suffice to attain the minimum
risk $V_\varepsilon(P;H)$ under $\varepsilon$-local differential
privacy. They characterize the deterministic summaries of $H$
that preserve this minimum. Averaging the squared loss over the
randomized response channel gives~\eqref{eq:lossdecomp}.
For a finite representation space, their calibration procedure
orders representation values by private estimates of the
conditional target means from a pilot sample. Private statistics
from the remaining records determine the groups of consecutive
values, the number of outputs, and the decoder values
\parencite[Section~6.2 and Proposition~10]{privacy2026}.
For $0\le\varepsilon\le\log 4$, their Corollary~13 bounds the
expected excess risk relative to $V_\varepsilon(P;H)$ for a
finite summary fixed independently of training. Their minimax
bounds for a fixed finite input space (Theorem~9) do not
establish a minimax rate for selecting a pruning of $\cT$.

We select the pruning $\pi$, index assignment $a$, and codebook
$g$ from one private release of training statistics. Thus, the
summary $T_\pi$ depends on the training release.
Theorem~\ref{thm:selection} bounds $R(\hat\theta)-\Rstar$ with
high probability over the training sample and noise. When $\cG$
contains the grid catalog of Proposition~\ref{prop:grid},
\eqref{eq:adaptation} also bounds $R(\hat\theta)-V_\varepsilon(P;H)$.

\textcite[Proposition~5]{certificates2026} derive a lower
confidence bound on the infimum of population risk from a lower
bound on the empirical infimum valid for every assessment sample.
For Lipschitz decoders on a fixed representation, their Theorem~6
also gives an upper confidence bound on the risk of a predictor
fitted independently of assessment. Our dynamic program computes the
noisy minimum $\widetilde a_{\ra}$. By~\eqref{eq:assessnoise},
$\widetilde a_{\ra}-\eta_{\ra}\le a_{\ra}$ with probability at
least $1-\delta_{\ra,z}$ over the noise. For a fixed population
minimizer $\theta^*\in\cF$, $a_{\ra}\le\widehat R_{\ra}(\theta^*)$. A
one-sided Hoeffding bound for $\theta^*$ therefore suffices to
control the sampling error in the lower confidence bound on
$\Rstar$ in Theorem~\ref{thm:assessment}. Theorem~\ref{thm:useful} gives
sufficient conditions for certifying the requested gain of
$\hat\theta$ over the baseline class or ruling out that gain
for every predictor in $\cF$.

\textcite{muller2025falsification} show how a class's ability to
interpolate data limits the probability that a distribution-free
lower confidence bound on its infimum risk is positive.
\textcite[Section~2.1]{angelopoulos2025ltt} use multiple testing on
calibration data independent of model fitting to identify prediction
rules that meet a risk threshold.
\textcite[Section~3.3]{LecuyerEtAl2019} privately test whether
a model meets an accuracy requirement. An inconclusive test can
lead to training with more data or a larger privacy budget.
In Section~\ref{sec:training-gate}, we sample uniformly without
replacement from a fixed pool of records with binary targets.
Our bound on the errors in the estimated pool risk differences
holds for all pairs in $\cF$ simultaneously. We can therefore
use the same privately released counts to fit $\theta_A$ and
bound the largest attainable reduction in its pool risk,
$R_U(\theta_A)-R^*_{U,\cF}$ (Proposition~\ref{prop:same-release-selection}).

\subsection{Private statistics and tree optimization}

\textcite[Sections~3.1, 5.3.3, and~5.4.2]{PonomarevaEtAl2023}
explain why a privacy analysis must specify the unit of protection
and account for all uses of protected data that affect the outputs.
Under replacement of one complete record without changing its role,
central differential privacy covers the statistics, fitted
predictor, risk bounds, and decision about further training. Local
differential privacy protects each new input when we release the
randomized index or its decoded value
(Proposition~\ref{prop:completeprivacy} and
Theorem~\ref{thm:pairedgate}).

\textcite[Section~4]{HayEtAl2009} release noisy counts at each
level of a hierarchy and adjust them so that each parent count
equals the sum of its children's counts \parencite{HayEtAl2010}.
Adding or removing a record changes one count per level. In $\cT$,
a replacement can affect two paths of at most $d$ nodes each. At
each node on its path, a record contributes $1/n$ in total to $A_v$
and $B_v$. Proposition~\ref{prop:sensitivity} therefore bounds the
$\ell_1$ sensitivity of the node statistics by $2d/n$. Including
the empirical second moment $T$ increases the bound to $(2d+1)/n$.
\textcite[Sections~6.2 and~7]{CormodeEtAl2012} account for
privacy costs along each path in a spatial decomposition and
use noisy counts to prune the tree for range queries. We fix
the split predicates before accessing protected records and
minimize the noisy reduced objective subject to the limit of $m$
leaves.

\textcite[Section~5.1, Algorithm~4, and
Theorem~6]{JagannathanEtAl2012} construct random trees
independently of the training records and add Laplace noise to the
class counts at each leaf. \textcite[Section~5,
Algorithm~2]{MaYang2024} construct a partition from public data and
use locally privatized training reports to prune a classification
tree. \textcite[Sections~4--5]{LebedaEtAl2026} use private
heavy-hitter detection to decide which nodes to split in a random
forest based on the number of records reaching each node. Their
mechanism satisfies approximate differential privacy. Our training
mechanism satisfies pure central differential privacy and uses both
record counts and target sums to compare prunings.

\textcite[Sections~III-D and~VI]{ScottNowak2006} derive an oracle
inequality for classifiers that minimize penalized empirical risk
over dyadic decision trees. When the split coordinates follow a
fixed cycle, the optimization reduces to bottom-up pruning. More
generally, \textcite[Proposition~4.3 and
Theorems~4.6--4.7]{VanDerLindenEtAl2023} characterize when
optimizing the child subtrees separately yields an optimal tree.
In~\eqref{eq:dp}, we fix the codebook and the number of leaves in
each child subtree. Since the noisy leaf costs add and $\cF$
permits every index assignment, we can optimize the two prunings
and their index assignments independently. At the root, we minimize
over the permitted leaf counts and codebooks.
\textcite[Sections~7 and~9]{SchidlerSzeider2024} combine heuristic
tree construction with exact local optimization using Boolean
satisfiability and study the effect of subsequent pruning.
Table~\ref{tab:resources} compares our dynamic program with
exhaustive search on the same public tree. We count index costs
and feasible leaf allocations for the dynamic program and predictor
descriptions $(\pi,a,g)$ for exhaustive search.

\subsection{Public split predicates from kernel reconstruction}

\textcite[Sections~4.2--4.3 and~5]{KumarMoserFischer2024} use KAHM
for classification after adding noise to the training data and
applying geometric smoothing. Their Definition~10 allows a bounded
change to one entry of the training matrix. We allow replacement of
a complete record and separately protect each new input.

\textcite[Proposition~2.2]{geometry2026} derive a lower confidence
bound on the minimum population root-mean-square error in
predicting the soft coordinates of the next state from those of the
current state. They fix the map from states to coordinates and
constrain the spectral norm of the linear predictor. In
Section~\ref{subsec:kahm}, we use KAHM reconstruction errors to
define the features in~\eqref{eq:kahmpredicates}. The kernel ridge
regression in~\eqref{eq:kahmcompilation} fits the reference
coordinates and a column of ones to compute the numerator and
denominator of the reconstruction. The reference sets,
reconstruction parameters, and split thresholds are all public. The
risk bounds for predicting $Y$ apply to any public tree satisfying
the assumptions of Section~\ref{sec:formulation}.

%% file: sections/09_discussion.tex
\section{Discussion}
\label{sec:discussion}

On the fixed pool of $161{,}012$ Covertype records, the
confidence interval for the risk of the public score predictor
$\theta_0$ left open whether $R_U(\theta_0)\le0.23$. The same
privately released counts allowed us to rule out a risk reduction of at
least $0.01$ (Table~\ref{tab:prospective-gate}). The paired
upper confidence bound on the largest attainable reduction was
$0.00603608$, compared with $0.03858$ from separate risk
intervals. The paired bound has at least $95\%$ coverage over
the random partition and noise. It applies to all $\log 4$-locally
private predictors based on prunings of the score tree with at
most four leaves. In~\eqref{eq:pairedgatebound}, each estimated
pool proportion is multiplied by the difference in expected
losses for the corresponding finest leaf and target value.
An error in the proportion has little effect when the losses
are close and cancels when they are equal.
The evidence justified skipping further training even though
it left open whether the predictor met the risk target for
the full pool.

Rule~0 retained $\theta_0$ without training on the $61{,}012$
reserved records. The risk of the predictor that training
would have produced remains unknown. In a retrospective
analysis, we fitted $\theta_A$ from the released assessment
counts
(Section~\ref{subsec:retained-selection}). At every finest leaf,
$\theta_A$ and $\theta_0$ gave identical distributions of decoded
predictions. Their bounds were equal, so rule~2 would also
have retained $\theta_0$.

In the simulation, the largest risk reduction attainable by
a $\log 4$-locally private predictor using a permitted summary
was $0.0081$ relative to the constant public predictor and
$0.0001$ relative to a minimizer in $\cF$
(Section~\ref{subsec:synthetic-reuse}). With the constant
predictor as $\theta_0$, the requested reduction of $0.005$
was attainable, and rule~0 ran training in every replicate.
The benefit of training depended on the assessment sample size
(Table~\ref{tab:synthetic-two-anchor}). With $50$ assessment
records, training on the remaining $99{,}950$ records reduced
mean pool risk by $0.017166$ relative to $\theta_A$. With
$5{,}000$ assessment records, $\theta_A$ minimized pool risk
in $\cF$ in all $1{,}000$ replicates. We could rule out
a further reduction of $0.005$ relative to $\theta_A$ in only
$873$ replicates, so rule~2 ran training in the remaining $127$.
With $20{,}000$ assessment records, $\theta_A$ attained the
minimum and rule~2 skipped training in all $1{,}000$ replicates.

A smaller upper bound on the attainable reduction need not
indicate lower risk. Under the assumptions of
Proposition~\ref{prop:same-release-selection}, rule~2 processes
no more reserved records than rule~0. If rule~2 skips training
and the simultaneous bounds on risk differences hold, switching
to rule~0 or to training after every assessment cannot lower
pool risk by the requested amount $\gamma$ or more.

The method is model-agnostic because we access the encoder
only through its representation values. These values determine
which finest leaf each input reaches. Increasing
the leaf limit $m$ can reduce the minimum deficiency
in~\eqref{eq:adaptation} while increasing the sampling and
noise bounds in~\eqref{eq:trainingerrors} and the computational
cost in~\eqref{eq:cost}. No pruning can separate inputs in
the same finest leaf. If $\E[Y\mid H]$ varies substantially
within these leaves, the bound in~\eqref{eq:structure} may be
loose even for the full tree. In exact arithmetic,
\eqref{eq:kahmcompilation} preserves the specified KAHM split
predicates. It gives no risk comparison between independently
constructed trees.

On Covertype, we used the identity encoder and constructed
both trees from the same $20{,}000$ labeled public records.
Generalizing beyond the pool requires a sampling model.
Learning splits from protected records would require accounting
for that choice in the privacy analysis. Choosing a tree after
inspecting assessment results would require independent
assessment or simultaneous bounds covering the candidate trees.
Future work could compare trees at a fixed public labeling
budget and study how to choose sample sizes and privacy
budgets for training and assessment.

For trustworthy AI, the decision to skip further training
and the decision to deploy a predictor require different
evidence. We may be able to rule out the requested risk
reduction within the permitted family while still lacking
sufficient evidence to recommend the existing predictor
for deployment.

Central differential privacy protects training and assessment
records, and local differential privacy protects each new input.
The confidence bounds quantify uncertainty about risk and
attainable improvement within the specified family. Fairness,
robustness to distribution shifts, and safety in use require
separate evaluation \parencite[Sections~3.1, 3.2, and~3.7]{Tabassi2023}.

%% file: sections/10_proofs.tex
\section{Supporting Details and Boundary Cases}
\label{app:details}

We derive confidence bounds for the baseline class, justify the
integer noise sampler and the probability calculations in
Section~\ref{sec:implementation}, and identify the limits of
the risk comparisons.

\subsection{Confidence bounds for the baseline class}
\label{app:baseline}

As in Theorem~\ref{thm:assessment}, we use the statistics
released for $n_{\ra}$ independent assessment records drawn from
$P$. Suppose a publicly specified, nonempty finite family
$\cB_q\subseteq\cF$ approximates the baseline class $\cB$ with
a known bound $h_B$ on the increase in infimum risk,
so that $0\le R^*_{\cB_q}-R^*_{\cB}\le h_B$.
If $\cB$ is itself a public subfamily of $\cF$, we can take
$\cB_q=\cB$ and $h_B=0$. We denote the empirical and noisy
assessment minima over $\cB_q$ by
\[
  a_B=\min_{\theta\in\cB_q}\widehat R_{\ra}(\theta),
  \qquad
  \widetilde a_B=\min_{\theta\in\cB_q}\widetilde R_{\ra}(\theta).
\]
We assume that we can compute $\widetilde a_B$ exactly
from~\eqref{eq:assessrisk} without further access to the records.

For $\delta_{B,L},\delta_{B,s}\in(0,1)$, we use
$\rho_B=\sqrt{\log(1/\delta_{B,L})/(2n_{\ra})}$ and
$\sigma_B=\sigma(n_{\ra},|\cB_q|,\delta_{B,s})$, where
$\sigma$ is defined in~\eqref{eq:sigma}.
Since $\cB_q$ is finite and specified before assessment, we can
choose a fixed $\theta_B^*\in\cB_q$ with
$R(\theta_B^*)=R^*_{\cB_q}$. The inequality
$a_B\le\widehat R_{\ra}(\theta_B^*)$ and the one-sided
Hoeffding bound used in Theorem~\ref{thm:assessment} give
\[
  \Prb\{a_B>R^*_{\cB_q}+\rho_B\}\le\delta_{B,L}.
\]
Applying the two-sided Hoeffding inequality to each predictor in
$\cB_q$ and taking a union bound gives, with probability at least
$1-\delta_{B,s}$,
\[
  |a_B-R^*_{\cB_q}|
  \le\max_{\theta\in\cB_q}
    |\widehat R_{\ra}(\theta)-R(\theta)|
  \le\sigma_B.
\]
Since $\cB_q\subseteq\cF$, the noise bound in~\eqref{eq:assessnoise}
gives $|\widetilde a_B-a_B|\le\eta_B$ with probability at
least $1-\delta_{\ra,z}$. We can take $\eta_B=\eta_{\ra}$.

We define the confidence bounds on $R^*_{\cB}$ by
\begin{equation}\label{eq:baselineendpoints}
  L_B=\clip(\widetilde a_B-\eta_B-\rho_B-h_B),\qquad
  U_B=\clip(\widetilde a_B+\eta_B+\sigma_B),
\end{equation}
where $\clip$ restricts each bound to $[0,1]$. We choose the
failure probabilities so that
$\delta_B=\delta_{B,L}+\delta_{B,s}+\delta_{\ra,z}<1$.
By the union bound, the two sampling bounds and the noise bound
hold simultaneously with probability at least $1-\delta_B$
over the assessment sample and the noise. On this event,
\[
  \widetilde a_B-\eta_B-\rho_B-h_B
  \le a_B-\rho_B-h_B\le R^*_{\cB_q}-h_B\le R^*_{\cB},
  \quad
  R^*_{\cB}
  \le R^*_{\cB_q}\le a_B+\sigma_B
   \le\widetilde a_B+\eta_B+\sigma_B.
\]
Since $R^*_{\cB}\in[0,1]$, clipping gives
$L_B\le R^*_{\cB}\le U_B$. To bound the distance from each
endpoint to $R^*_{\cB}$, we use
$|\widetilde a_B-R^*_{\cB_q}|\le\eta_B+\sigma_B$ on the same
event. Applying the approximation bound gives
\[
  R^*_{\cB}-\sigma_B-\eta_B
  \le\widetilde a_B
  \le R^*_{\cB}+h_B+\sigma_B+\eta_B.
\]
Clipping cannot increase either distance, so~\eqref{eq:baselineendpoints}
gives
\begin{equation}\label{eq:baselinewidths}
  R^*_{\cB}-L_B\le h_B+\sigma_B+2\eta_B+\rho_B,\qquad
  U_B-R^*_{\cB}\le h_B+2\sigma_B+2\eta_B.
\end{equation}
These bounds give $w_B^-$ and $w_B^+$ in Theorem~\ref{thm:useful}
with $\delta_{B,w}=0$. When we apply the union bound directly to
the sampling and noise events for both families, we count
$\delta_{\ra,z}$ only once.

If we instead use an upper confidence bound $U_B$ on the risk
of a fitted predictor $\hat\theta_B\in\cB$, then
\[
  U_B-R^*_{\cB}
  =\bigl[U_B-R(\hat\theta_B)\bigr]
   +\bigl[R(\hat\theta_B)-R^*_{\cB}\bigr].
\]
A bound on the first term alone does not control the excess
risk of the fitted baseline predictor.

\paragraph{Assessment on several public trees.}
If $\cF$ and $\cB$ use different trees, we can compute
the node statistics for a fixed finite collection $\mathfrak T$
of public trees from the same $n_{\ra}$ assessment records. For each
$\cT\in\mathfrak T$, let $d(\cT)$ be the maximum number of nodes
on a path from the root to a finest leaf. By
Proposition~\ref{prop:sensitivity}, replacing one record changes
the node statistics of $\cT$ by at most $2d(\cT)/n_{\ra}$ in
$\ell_1$ norm. The empirical second moment $T$ changes by at
most $1/n_{\ra}$. Including $T$ only once gives the joint
$\ell_1$ sensitivity bound
\[
  \Delta=\frac{2\sum_{\cT\in\mathfrak T}d(\cT)+1}{n_{\ra}}.
\]
Let $p$ count the two statistics at each node of every tree
and one copy of $T$. For $\alpha_{\ra}>0$, we add independent
centered Laplace noise of scale $b=\Delta/\alpha_{\ra}$ to
each of these $p$ statistics. With probability at least
$1-\delta_{\ra,z}$, the absolute noise in every statistic is at
most $t=b\log(p/\delta_{\ra,z})$. For each family with leaf
limit $m$, the argument in~\eqref{eq:assessnoise} then bounds
the error due to noise in every assessment risk by $(2m+1)t$.

\subsection{Sampling integer noise and verifying tail bounds}
\label{app:exact}

For $\beta\in(0,1)$, let $G_1,G_2$ be independent random
variables with $\Prb\{G_i=j\}=(1-\beta)\beta^j$ for integers
$j\ge0$. For each integer $z\ge0$, the noise
$\zeta=G_1-G_2$ satisfies
\[
  \Prb\{\zeta=z\}
  =\sum_{j=0}^{\infty}\Prb\{G_1=j+z\}\Prb\{G_2=j\}
  =(1-\beta)^2\beta^z\sum_{j=0}^{\infty}\beta^{2j}
  =\frac{1-\beta}{1+\beta}\beta^z.
\]
Interchanging $G_1$ and $G_2$ gives~\eqref{eq:geometric} for
negative $z$. Summing both tails gives
\[
  \Prb\{|\zeta|\ge t\}=\frac{2\beta^t}{1+\beta}
    \quad(t=1,2,\ldots),\qquad
  \Prb\{|\zeta|>t\}=\frac{2\beta^{t+1}}{1+\beta}
    \quad(t=0,1,\ldots).
\]
For $p$ sums, the union bound gives probability at most
$2p\beta^{t+1}/(1+\beta)$ that any absolute error exceeds $t$.

For rational $\beta=a/b$ with positive integers $a<b$, we
generate each $G_i$ by counting successes before the first
failure in independent trials. In each trial we draw an integer
uniformly from $\{0,\ldots,b-1\}$ and count a success if it is
less than $a$. Including the two terminal failures, the number
of draws for one noise value is $G_1+G_2+2$. Its expectation
is $2\beta/(1-\beta)+2=2/(1-\beta)$.
Although the distribution of the draw count is independent of
the records, releasing it with the noisy sum can reveal the
protected sum. For example, exactly two draws imply
$G_1=G_2=0$, so the released sum equals the protected sum.

\paragraph{Verifying the sampling bounds.}
For $x\ge0$ and an integer $j\ge0$, the exponential series has
nonnegative terms, so $S_j(x)=\sum_{i=0}^j x^i/i!\le e^x$.
For a sample of size $n$, at most $M_0$ predictors, and
$\delta\in(0,1)$, a candidate $\bar\sigma\ge0$ satisfies
\[
  S_j(2n\bar\sigma^2)\ge\frac{2M_0}{\delta}
  \quad\Longrightarrow\quad
  2M_0 e^{-2n\bar\sigma^2}\le\delta
  \quad\Longrightarrow\quad
  \bar\sigma\ge\sigma(n,M_0,\delta).
\]
The last implication follows from~\eqref{eq:sigma}. For sampling
without replacement, we can verify that a proposed $s\ge0$
satisfies~\eqref{eq:gatesampling} by checking
$S_j(x)\ge2p/\delta_s$ for
$x=2n_{\ra}s^2/(1-(n_{\ra}-1)/M)$, where $M$ is the pool size
and $p$ is the number of released counts. For rational inputs,
we can evaluate the partial sums and geometric tail probabilities
exactly. Like the rational optimization in
Section~\ref{sec:implementation}, these checks use only public
parameters and privately released statistics. If we reach a
public limit on $j$ without verifying a proposed bound, we can
report the risk interval $[0,1]$.

\subsection{Boundary cases and limits of the comparison}

\paragraph{Tree structure.}
For $m=1$, the root is the only leaf of the pruned tree.
Every input receives the same index, so the distribution of
the prediction is independent of the input even when the
codebook has several entries. The dynamic program evaluates
no splits in~\eqref{eq:dp}. If the public tree itself has only one
node, then $L=0$ and $d=1$, and the sensitivity and sampling
bounds still apply. A requested leaf limit above $D$ can be
reduced to $D$ without changing the permitted prunings.
The Catalan bound in~\eqref{eq:modelcount} applies to every
full binary tree, including unbalanced trees. If a tree also
allows nodes with only one child, we can contract each such
node whose child receives the entire parent region. Contraction
preserves the attainable partitions but can change the number
of pruning descriptions. If we count stopping at a node $v$
and retaining its only child $w$ as distinct choices, the
recurrence for the number of prunings in
Section~\ref{sec:learning} becomes
$p_v(s)=\ind\{s=1\}+p_w(s)$ at $v$.

\paragraph{Privacy budgets and codebooks.}
A one-entry codebook gives a constant prediction and satisfies
local differential privacy with budget zero. At $\varepsilon=0$,
\eqref{eq:rr} assigns probability $1/k$ to each output index
regardless of the input. More generally, \eqref{eq:localprivacy}
at $\varepsilon=0$ requires the same output distribution for
all inputs. Since the channel uses only the input and its
own independent randomness, $Z$ is then independent of $Y$.
Thus $\E[Y\mid Z]=\E[Y]$ almost surely, and the minimum risk
over all such channels and decoders is $\Var(Y)$ for every
summary. Rounding $\E[Y]$ to the nearest grid point gives
the one-entry codebook used
in Proposition~\ref{prop:grid}. Repeated codebook entries are
allowed, and we assign an index to every leaf, including leaves
with empty regions. For any nonempty region of probability zero,
the privacy inequality still applies to every input in that region.

The noise calibrations in Sections~\ref{sec:construction}
and~\ref{sec:implementation} require positive central privacy
budgets. At $\alpha_{\rt}=0$, we can return a fixed public
predictor without accessing the training records. At
$\alpha_{\ra}=0$, we can report the risk interval $[0,1]$
without accessing the assessment records.

\paragraph{Privacy at prediction time.}
The randomized response channel in~\eqref{eq:rr} satisfies
\eqref{eq:localprivacy}, and decoding preserves this guarantee.
Suppose $h$ reaches leaf $v$ and $h'$ reaches a different
leaf. If we release the leaf itself, the probability of
releasing $v$ is one for $h$ and zero for $h'$. This violates~\eqref{eq:localprivacy} for every
finite $\varepsilon$.

Suppose the prediction inputs remain fixed when we replace a
training or assessment record and the prediction draws are
independent of the randomness used for training and assessment.
The predictions then preserve the central privacy guarantee
of Proposition~\ref{prop:completeprivacy} by postprocessing.
If we reuse a training record as a prediction input, replacing
it can change the representation supplied to the predictor.
For any fixed training and assessment release, the selected
channel satisfies~\eqref{eq:localprivacy} for the two
representations. By sequential composition, one such prediction
adds at most $\varepsilon$ to the training privacy budget.

\paragraph{Limits on attainable gains.}
If $Y$ is independent of $H$, then $\E[Y\mid H]=\E[Y]$ almost
surely. The constant prediction $\E[Y]$ minimizes squared error
even with access to $H$ without privacy restrictions. No summary
can therefore yield a positive gain over a baseline class
containing this constant. More generally, we can apply any
$\varepsilon$-locally private channel on a deterministic summary
to $H$ by first computing the summary. For any two inputs, the privacy inequality for their summaries
then gives~\eqref{eq:localprivacy} for the inputs.
In particular, $V_\varepsilon(P;T_\pi)\ge V_\varepsilon(P;H)$.

Computing the KAHM reconstruction by~\eqref{eq:kahmcompilation}
in exact arithmetic with the specified extension outside its
domain preserves every split decision in~\eqref{eq:kahmpredicates}.
Each input therefore reaches the same leaf. For fixed index
assignments, codebooks, and distribution $P$, each predictor
has the same risk under either implementation.

If $\cB$ contains $\cF$, then $R^*_{\cB}\le\Rstar$ and the
class gain $R^*_{\cB}-\Rstar$ is nonpositive. An exclusion
applies only to the specified family and distribution. In
Table~\ref{tab:risks}, the minimum risk is $1/4$ for both
$m=1$ and $m=2$. Increasing the leaf limit to four while
keeping $\varepsilon=\log 4$ and the same catalog reduces
the minimum risk to $4/25$. The gain over the one-leaf
baseline increases from zero to $1/4-4/25=9/100$.
If $\cG$ contains the grid catalog specified in
Proposition~\ref{prop:grid}, subtracting $h_q$ before clipping
in~\eqref{eq:continuouslower} gives the lower bound $L_W$ on
$\Wstar$. To rule out a gain of at least $\gamma$ over $\cB$
for all $\varepsilon$-locally private predictors based on the
permitted summaries, it suffices to have $U_B-L_W<\gamma$.
This exclusion still concerns the specified tree, leaf limit,
privacy budget, and distribution.

\subsection{Prior results and their use in this work}

Table~\ref{tab:dependencies} relates the assumptions and prior
results to the comparisons and numerical checks they support.
\input{sections/dependency_table}

%% file: sections/dependency_table.tex
\begin{table}[H]
\centering
\small
\setlength{\tabcolsep}{5pt}
\renewcommand{\arraystretch}{1.10}
\caption{Prior results and assumptions used in the analysis and
the scope of the numerical checks.}
\label{tab:dependencies}
\begin{tabularx}{\linewidth}{@{}>{\raggedright\arraybackslash}p{0.18\linewidth}
 >{\raggedright\arraybackslash}X >{\raggedright\arraybackslash}X@{}}
\toprule
Topic & Prior result or assumption & Use in this work \\
\midrule
Private prediction &
For $Y\in[0,1]$ and squared loss, a finite codebook
suffices for optimal private prediction. The bound on the
cost of a summary uses the error in reconstructing $\E[Y\mid H]$
\parencite[Lemma~1 and Theorem~6]{privacy2026}. &
We account for the cost of the best permitted summary,
decoder rounding, and selection from private training
statistics in~\eqref{eq:adaptation}. \\
Risk assessment &
A lower bound on the infimum of empirical risk for every
sample yields a lower confidence bound on the infimum of
population risk
\parencite[Proposition~5]{certificates2026}. &
We use one noisy release to bound the minimum risk and
the risk of a predictor fitted independently of assessment
(Theorem~\ref{thm:assessment}). \\
Private statistics &
A record contributes to counts along one path in a
hierarchy \parencite{HayEtAl2009,CormodeEtAl2012}. &
We bound the effect of replacing a complete record on
all node statistics and one common second moment
(Appendix~\ref{app:baseline}). \\
Tree optimization &
With additive leaf costs and separate constraints, we can
optimize the two subtrees independently
\parencite{ScottNowak2006,VanDerLindenEtAl2023}. &
For a fixed codebook, we minimize the noisy objective
using~\eqref{eq:dp} or maximize an upper bound on a risk
difference using~\eqref{eq:pairedgatecost}. \\
Kernel reconstruction &
KAHM normalizes the weights of the reference vectors
\parencite[Section~3.2]{geometry2026}. &
In~\eqref{eq:kahmcompilation}, we divide the fitted coordinates
by the fitted value for the column of ones whenever this
value is nonzero. \\
Selection from assessment counts &
We bound the errors in all estimated pool proportions
simultaneously for the fixed public trees. &
The bound covers every pair of predictors in $\cF$, so we
can fit and assess $\theta_A$ using the same released counts
(Proposition~\ref{prop:same-release-selection}). \\
Exact calculations &
The distribution, tree, and codebooks in
Section~\ref{subsec:four-leaf-example} are fixed. &
Enumeration verifies the minima in Table~\ref{tab:risks}.
We count predictor descriptions for the larger tree in
Table~\ref{tab:resources} by recursion. \\
Simulation and Covertype &
Sections~\ref{sec:validation} and~\ref{sec:application} specify
the synthetic pool, the Covertype assessment sample, and a
separate Covertype pool. &
The comparisons of risk and record use concern the specified
procedures and distributions. They do not establish performance
in other populations. \\
\bottomrule
\end{tabularx}
\end{table}

%% file: sections/13_application_proofs.tex
\section{Risk Bounds for Covertype and Thresholds on Reconstructed Scores}
\label{app:application}

For the first Covertype study in Section~\ref{sec:application},
we bound the errors in estimating risk on a fixed assessment
sample from privately released counts. We show why the integer
score and its KAHM reconstruction give identical splits. We
then derive the refined intervals reported after assessment
and state the additional assumption needed to bound population risk.

\paragraph{Risk on the fixed assessment sample.}
Let $S=((H_i,Y_i))_{i=1}^n$ be a fixed sample of $n\ge1$ records
with $Y_i\in\{0,1\}$. We assign probability $1/n$ to each record
index. Averaging over the record indices gives the empirical risk
in~\eqref{eq:empiricalobjective},
\[
  R_S(\theta)=\widehat R_S(\theta)
  =\frac1n\sum_{i=1}^n\ell_\theta(H_i,Y_i).
\]
Each loss averages over the randomized output $Z$.
In Section~\ref{sec:training-gate}, $R_U(\theta)$ instead averages
the losses over all $M$ records in the pool, including those
reserved for training.

Before accessing the protected records, we fix a finite collection
$\mathfrak T$ of public partition trees. As in
Section~\ref{subsec:paired-bounds}, let $D(\cT)$ denote the number
of finest leaves of $\cT\in\mathfrak T$. For each finest leaf
$\ell$ of $\cT$ and $y\in\{0,1\}$, we denote the number of records
in $S$ with $H_i\in C_\ell$ and $Y_i=y$ by
$N^{\mathrm{raw}}_{\cT,\ell,y}$ and the privately released count
by $\widetilde N_{\cT,\ell,y}$. We index the vectors
$N^{\mathrm{raw}}$ and $\widetilde N$ by the same ordered list
of $p=2\sum_{\cT\in\mathfrak T}D(\cT)$ triples $(\cT,\ell,y)$.

We consider predictors $\theta$ for which the channel specifies
one output distribution per finest leaf of $\cT$. Every predictor
in the family defined in Section~\ref{subsec:publiccontract}
has this property because the path to each finest leaf contains
exactly one leaf of the pruning. We write
$\mu_{\theta,\ell}$ and $\nu_{\theta,\ell}$ for the first and
second moments of $g_\theta(Z)$ under the distribution specified
for $\ell$, even if no record in $S$ reaches $\ell$.
Expanding the squared loss in~\eqref{eq:risk} for the two target
values gives
\[
  c_{\theta,\ell,0}=\nu_{\theta,\ell},\qquad
  c_{\theta,\ell,1}=1-2\mu_{\theta,\ell}+\nu_{\theta,\ell}.
\]
Every record counted by $N^{\mathrm{raw}}_{\cT,\ell,y}$ has
expected loss $c_{\theta,\ell,y}$. Grouping the records by
finest leaf and target value gives
\begin{equation}\label{eq:note24-binary-histogram-risk}
  R_S(\theta)=\frac1n
  \sum_{\ell\in\mathcal L(\mathrm{root})}\sum_{y=0}^1
  c_{\theta,\ell,y}N^{\mathrm{raw}}_{\cT,\ell,y},
\end{equation}
where $\mathrm{root}$ is the root of $\cT$. We obtain
$\widetilde R_S(\theta)$ by replacing each observed count
in~\eqref{eq:note24-binary-histogram-risk} by its released
value, retaining negative values.

\begin{proposition}[Uniform risk bound from binary counts]
\label{prop:note24-binary-envelope}
For a fixed sample $S$ of $n$ records with binary targets,
the vector $N^{\mathrm{raw}}$ of counts at the finest leaves of
the public trees in $\mathfrak T$ has $\ell_1$ sensitivity at
most $2|\mathfrak T|$ under replacement of one complete record.
Suppose we add independent two-sided geometric noise with
parameter $\beta\in(0,1)$ and probability mass
function~\eqref{eq:geometric} to each of the $p$ counts.
The joint release satisfies pure central differential privacy
with budget $2|\mathfrak T|\log(1/\beta)$.

For $\delta_z\in(0,1)$, suppose the nonnegative integer $t$
satisfies $2p\beta^{t+1}/(1+\beta)\le\delta_z$. Then the event
\[
  E_t=\{\|\widetilde N-N^{\mathrm{raw}}\|_\infty\le t\}
\]
has probability at least $1-\delta_z$ over the noise added to
the counts. On $E_t$,
\begin{equation}\label{eq:note24-binary-envelope}
  \left|\widetilde R_S(\theta)-R_S(\theta)\right|
  \le\eta_{\cT},\qquad \eta_{\cT}=\frac{D(\cT)t}{n}
\end{equation}
simultaneously for every $\cT\in\mathfrak T$ and every predictor
$\theta$ with predictions in $[0,1]$ whose channel is constant
within each finest leaf of $\cT$.
\end{proposition}
\begin{proof}
Each record increments one count in each tree. Replacing the
record removes one such contribution and adds another, so the
$\ell_1$ change in the vector is at most $2|\mathfrak T|$.
For neighboring samples $S,S'$, let $p_S(x)$ and $p_{S'}(x)$
denote the probabilities of releasing the count vector $x$.
Multiplying the probabilities in~\eqref{eq:geometric} for the
independent noise draws and using the triangle inequality gives
\[
  \frac{p_S(x)}{p_{S'}(x)}
  \le\beta^{-\|N^{\mathrm{raw}}(S)-N^{\mathrm{raw}}(S')\|_1}
  \le\beta^{-2|\mathfrak T|}.
\]
Summing over any set of released vectors gives the stated
privacy guarantee. By Appendix~\ref{app:exact}, the probability
that a single noise draw has absolute value greater than $t$ is
$2\beta^{t+1}/(1+\beta)$. The union bound over the $p$ counts
gives $\Prb\{E_t^c\}\le2p\beta^{t+1}/(1+\beta)\le\delta_z$.

Both loss coefficients are nonnegative. Since
$0\le g_\theta(Z)^2\le g_\theta(Z)\le1$, we have
$\nu_{\theta,\ell}\le\mu_{\theta,\ell}$ and hence
\[
  c_{\theta,\ell,0}+c_{\theta,\ell,1}
  =1-2\mu_{\theta,\ell}+2\nu_{\theta,\ell}\le1.
\]
On $E_t$, applying the triangle inequality
to~\eqref{eq:note24-binary-histogram-risk} therefore gives
\[
  |\widetilde R_S(\theta)-R_S(\theta)|
  \le\frac{t}{n}\sum_{\ell\in\mathcal L(\mathrm{root})}
       (c_{\theta,\ell,0}+c_{\theta,\ell,1})
  \le\frac{D(\cT)t}{n}.
\]
Since $E_t$ constrains only the count errors, the inequality
holds simultaneously for all the stated trees and predictors.
\end{proof}

For each node $v$ of $\cT$, we sum the released counts over
the finest leaves in $\mathcal L(v)$. Since $Y_i^2=Y_i$, we
can also estimate the empirical second moment $T$ from these
counts. For $y\in\{0,1\}$, we obtain
\[
  \widetilde N_{\cT,v,y}
  =\sum_{\ell\in\mathcal L(v)}\widetilde N_{\cT,\ell,y},
  \qquad
  \widetilde T_{\cT}
  =\frac{\widetilde N_{\cT,\mathrm{root},1}}{n}.
\]
Each parent count equals the sum of its children's counts.
All prunings of $\cT$ use the same $\widetilde T_{\cT}$.
Different trees can give different estimates of $T$ because
we add noise separately to their counts.

\begin{proposition}[Simultaneous bounds on minimum and fitted risks]
\label{prop:note24-finite-endpoints}
Under the assumptions of Proposition~\ref{prop:note24-binary-envelope},
let $\cF_{\cT}$ be a fixed nonempty finite family of permitted
predictors on each tree $\cT\in\mathfrak T$. For each family,
let $\widehat\theta_{\cT}\in\cF_{\cT}$ be a predictor fitted
before assessment. We define
\[
  R^*_{S,\cT}=\min_{\theta\in\cF_{\cT}}R_S(\theta),
  \qquad
  \widetilde a_{\cT}
  =\min_{\theta\in\cF_{\cT}}\widetilde R_S(\theta),
  \qquad
  \widetilde r_{\cT}=\widetilde R_S(\widehat\theta_{\cT}).
\]
For $\eta_{\cT}=D(\cT)t/n$, let
\[
\begin{aligned}
  L_{\cT}&=\clip(\widetilde a_{\cT}-\eta_{\cT}),&
  U_{\cT}&=\clip(\widetilde a_{\cT}+\eta_{\cT}),\\
  L^{\mathrm{fit}}_{\cT}&=\clip(\widetilde r_{\cT}-\eta_{\cT}),&
  U^{\mathrm{fit}}_{\cT}&=\clip(\widetilde r_{\cT}+\eta_{\cT}).
\end{aligned}
\]
On $E_t$, the bounds
\[
  L_{\cT}\le R^*_{S,\cT}\le U_{\cT},\qquad
  L^{\mathrm{fit}}_{\cT}\le R_S(\widehat\theta_{\cT})
  \le U^{\mathrm{fit}}_{\cT}
\]
hold simultaneously for all trees and all specified leaf limits
and catalogs, which we omit from the subscripts. For fixed $S$,
the probability of simultaneous coverage is at least $1-\delta_z$
over the assessment noise.
\end{proposition}
\begin{proof}
On $E_t$,~\eqref{eq:note24-binary-envelope} gives
\[
  \widetilde R_S(\theta)-\eta_{\cT}
  \le R_S(\theta)
  \le\widetilde R_S(\theta)+\eta_{\cT}
  \qquad\text{for every }\theta\in\cF_{\cT}.
\]
Minimizing all three expressions over $\cF_{\cT}$ gives
$|\widetilde a_{\cT}-R^*_{S,\cT}|\le\eta_{\cT}$.
Substituting $\widehat\theta_{\cT}$ gives
$|\widetilde r_{\cT}-R_S(\widehat\theta_{\cT})|\le\eta_{\cT}$.
Clipping preserves both bounds because the risks lie in $[0,1]$.
\end{proof}

For a baseline tree $\cT_B$ and a candidate tree $\cT_F$,
substituting the bounds of Proposition~\ref{prop:note24-finite-endpoints}
into the comparison in~\eqref{eq:decisions} gives, on $E_t$,
\[
  L_{\cT_B}-U^{\mathrm{fit}}_{\cT_F}
  \le R^*_{S,\cT_B}-R_S(\widehat\theta_{\cT_F})
  \le R^*_{S,\cT_B}-R^*_{S,\cT_F}
  \le U_{\cT_B}-L_{\cT_F}.
\]
For either tree, suppose the family permits every pruning and
index assignment specified in Section~\ref{subsec:publiccontract}
and its catalog contains $\cG_{q,K}$ as specified in
Proposition~\ref{prop:grid}.
Applied to the uniform distribution on $S$, the proposition
shows that allowing all $\varepsilon$-locally private predictors
on the permitted summaries can reduce the minimum risk by at
most $h_q=1/(4q^2)$. We therefore use
$\clip(\widetilde a_{\cT}-\eta_{\cT}-h_q)$ as the lower bound
for this larger class. Since it contains $\cF_{\cT}$, the upper
bound $U_{\cT}$ remains valid.
We use the adjusted lower bound for $\cT_B$ when certifying
a gain over the larger baseline class and for $\cT_F$ when
excluding a gain within the larger candidate class.

\paragraph{Joint privacy and coverage for the two release methods.}
In the first Covertype study, we also added independent noise
to the counts for both target values at every node. If each path contains at most $d$
nodes, a record increments at most $d$ counts in each tree.
The joint $\ell_1$ sensitivity for this release is therefore at
most $2d|\mathfrak T|$. For both trees we estimated $T$ by
dividing the released count for $Y=1$ at the root of the score
tree by $n$. This requires no additional release.
Let $E^{\mathrm{all}}_t$ denote the event that each count in the
release at all nodes has absolute error at most $t$. Dividing
the counts for $y=0$ and $y=1$ at node $v$ by $n$ gives estimates
of $A_v$ and $B_v$ in~\eqref{eq:statistics}. On
$E^{\mathrm{all}}_t$, the absolute errors in these estimates and
in the common estimate of $T$ are at most $t/n$.
For a predictor $\theta=(\pi,a,g)$ with at most $m$ leaves,
the absolute error in~\eqref{eq:assessrisk} is at most
\[
  \frac{t}{n}\left[1+\sum_{v\in\pi}
       \bigl(\nu_{ga_v}+|w_{ga_v}|\bigr)\right]
  \le\frac{(2m+1)t}{n},
\]
since $\nu_{gj}+|w_{gj}|=2\mu_{gj}\le2$ by~\eqref{eq:moments}.
The argument does not require the released parent counts to
equal the sums of the corresponding child counts.

For the two trees in Section~\ref{subsec:application-protocol},
$d=4$. We allocated a central privacy budget of $1/2$ to each
release on each sample. The sensitivities are at most $4$ for
the finest leaves and $16$ for all nodes. We used $\beta=8/9$
for the finest leaves and $\beta=32/33$ for all nodes.
By sequential composition, the two releases together satisfy
pure central differential privacy with budget
\[
  \alpha_{\mathrm{role}}=4\log(9/8)+16\log(33/32)<1
\]
on each sample. The training and assessment samples have
disjoint sets of record indices, and the mechanisms use
independent randomness. By Proposition~\ref{prop:completeprivacy},
the same budget covers all four releases when replacement
preserves the role of the record.

For the $32$ counts at the finest leaves and the $60$ counts at
all nodes, the tail bound in Appendix~\ref{app:exact} gives
\[
  \frac{2\cdot32(8/9)^{75}}{1+8/9}\le\frac1{200},
  \qquad
  \frac{2\cdot60(32/33)^{306}}{1+32/33}\le\frac1{200}.
\]
Conditional on $S$ and the training output, the union bound gives
\[
  \Prb\{E_{74}\cap E^{\mathrm{all}}_{305}\}
  \ge 1-2/200=0.99
\]
over the assessment noise. On this event, the risk bounds hold
for both trees, both release methods, and $m\in\{1,2,4\}$.
For example, at $m=4$ and $n=200{,}000$, the absolute risk
errors are at most $8\cdot74/n=0.00296$ for the finest leaves
and $9\cdot305/n=0.013725$ for all nodes. Each bound holds
for every predictor in the corresponding family and therefore
also bounds the error in its minimum risk.

\paragraph{Thresholds on a reconstructed score.}
The score tree in Section~\ref{subsec:application-protocol}
splits on the integer score $u(h)$. We show that the
reconstruction in~\eqref{eq:kahmcompilation} preserves the
ordering of the score and its threshold when we use the
same kernel and ridge parameter for both.

\begin{proposition}[Strict monotonicity of the two-reference reconstruction]
\label{prop:native_threshold_compilation}
For the reference values $\mathbf X=(0,1)^\top$ and the Gaussian
kernel $k(s,x)=e^{-c(s-x)^2}$ with $c>0$, let $K$ be the Gram
matrix of the two reference values and let
$k_s=(k(s,0),k(s,1))^\top$. For $\lambda>0$, let
$B=(K+\lambda I)^{-1}$. The reconstruction
\[
  A(s)=\mathcal A_{\mathbf X}(s)
  =\frac{(0,1)Bk_s}{\mathbf 1^\top Bk_s}
\]
has a positive denominator for every $s\in\R$. For all
$s,s'\in\R$, we have $A(s)\le A(s')$ if and only if $s\le s'$.
\end{proposition}
\begin{proof}
The diagonal entries of $K+\lambda I$ are $a_\lambda=1+\lambda$
and the off-diagonal entries are $b_c=e^{-c}$. Since
$a_\lambda>b_c>0$, inversion gives
\[
  B=\frac1{a_\lambda^2-b_c^2}
     \begin{pmatrix}a_\lambda&-b_c\\-b_c&a_\lambda\end{pmatrix},
  \qquad
  \mathbf 1^\top Bk_s=\frac{k(s,0)+k(s,1)}{a_\lambda+b_c}>0.
\]
Substituting $k(s,1)/k(s,0)=e^{c(2s-1)}$ into the expression for
$A(s)$ gives
\[
  A(s)=\frac{a_\lambda k(s,1)-b_c k(s,0)}
             {(a_\lambda-b_c)(k(s,0)+k(s,1))}
      =\frac12+\frac{a_\lambda+b_c}{2(a_\lambda-b_c)}
        \tanh\bigl(c(s-\tfrac12)\bigr).
\]
Thus
\[
  A'(s)=\frac{c(a_\lambda+b_c)}{2(a_\lambda-b_c)}
        \operatorname{sech}^2\bigl(c(s-\tfrac12)\bigr)>0
        \qquad\text{for every }s\in\R.
\]
Strict monotonicity proves the equivalence, including equality
at the threshold.
\end{proof}

The one-dimensional KAHM encoding maps the references $0,1$
to $0,1$ or $0,-1$, depending on the sign of the unit eigenvector.
In either case the sample variance is
$((0-1/2)^2+(1-1/2)^2)/(2-1)=1/2$.
The KAHM kernel and ridge formulas
\parencite[Definition~1, Eqs.~(35)--(36) and~(40)--(42)]{KumarMoserFischer2024}
therefore give
\[
  c=\frac{1}{2(1/2)}=1,\qquad
  \lambda_X^*=\widehat e+\frac{2\|\mathbf X\|_F^2}{1\cdot2}
             =\widehat e+1\ge1,
\]
where $\widehat e$ is a mean squared residual. The Gram matrix
has rank two since $\det K=1-e^{-2c}>0$.
Proposition~\ref{prop:native_threshold_compilation} holds for
every positive ridge parameter, so we need not solve the
fixed-point equation for $\widehat e$ to compare scores.
For each integer threshold $a$,
\[
  A\!\left(\frac{u(h)}{4096}\right)
  \le A\!\left(\frac{a}{4096}\right)
  \quad\Longleftrightarrow\quad u(h)\le a.
\]
We compare the integers directly and assign equality to the
left child. This gives the exact split and avoids rounding
and underflow in the evaluation of the Gaussian kernel.

\paragraph{Refining the bounds from the finest-leaf release.}
The two loss coefficients at a finest leaf can sum to less
than one. After assessment, we used each predictor's coefficients
to tighten the intervals based on $\eta_{\cT}=D(\cT)t/n$
in Section~\ref{subsec:application-refinement}. For each original
family $\cF_{\cT}$ and $\theta\in\cF_{\cT}$, we define
\begin{equation}\label{eq:note24-box-risks}
  R_{\cT}^{\pm}(\theta)
  =\frac1n\sum_{\ell\in\mathcal L(\mathrm{root})}\sum_{y=0}^1
   c_{\theta,\ell,y}(\widetilde N_{\cT,\ell,y}\pm t).
\end{equation}
We retain negative shifted counts and divide by the original
sample size $n$. We minimize the two expressions separately,
writing $a_{\cT}^{\pm}=\min_{\theta\in\cF_{\cT}}R_{\cT}^{\pm}(\theta)$.
The minimizing predictors may differ. For the fitted risk,
we evaluate both expressions at the same predictor
$\widehat\theta_{\cT}$ fitted before assessment.

\begin{proposition}[Refined bounds from the same released counts]
\label{prop:note24-box-refinement}
Under the assumptions of Proposition~\ref{prop:note24-finite-endpoints},
on the event $E_t$ we have
\[
  R_{\cT}^-(\theta)\le R_S(\theta)\le R_{\cT}^+(\theta)
  \qquad\text{for every }\cT\in\mathfrak T
  \text{ and }\theta\in\cF_{\cT}.
\]
For every specified family and its fitted predictor, we
therefore have
\[
  \clip(a_{\cT}^-)\le R^*_{S,\cT}\le\clip(a_{\cT}^+),
  \qquad
  \clip(R_{\cT}^-(\widehat\theta_{\cT}))
  \le R_S(\widehat\theta_{\cT})
  \le\clip(R_{\cT}^+(\widehat\theta_{\cT})).
\]
Each interval is contained in the corresponding interval
of Proposition~\ref{prop:note24-finite-endpoints}.
\end{proposition}
\begin{proof}
On $E_t$, for every tree $\cT$, finest leaf $\ell$, and target
value $y$,
\[
  \widetilde N_{\cT,\ell,y}-t\le N^{\mathrm{raw}}_{\cT,\ell,y}
  \le\widetilde N_{\cT,\ell,y}+t.
\]
Multiplying by $c_{\theta,\ell,y}\ge0$, summing over $\ell$
and $y$, and dividing by $n$ gives the bounds on $R_S(\theta)$
by~\eqref{eq:note24-binary-histogram-risk}
and~\eqref{eq:note24-box-risks}. Taking minima over $\cF_{\cT}$
gives $a_{\cT}^-\le R^*_{S,\cT}\le a_{\cT}^+$. Evaluating the
bounds at $\widehat\theta_{\cT}$ gives the inequalities for
the fitted predictor. Clipping preserves coverage since the
risks lie in $[0,1]$.

To compare the intervals, we write~\eqref{eq:note24-box-risks} as
\[
  R_{\cT}^{\pm}(\theta)=\widetilde R_S(\theta)
  \pm\frac{t}{n}\sum_{\ell\in\mathcal L(\mathrm{root})}
       (c_{\theta,\ell,0}+c_{\theta,\ell,1}).
\]
By the proof of Proposition~\ref{prop:note24-binary-envelope},
the sum lies in $[0,D(\cT)]$. Hence, for every $\theta\in\cF_{\cT}$,
\[
  \widetilde R_S(\theta)-\eta_{\cT}
  \le R_{\cT}^-(\theta)\le R_{\cT}^+(\theta)
  \le\widetilde R_S(\theta)+\eta_{\cT}.
\]
Taking minima gives
$\widetilde a_{\cT}-\eta_{\cT}\le a_{\cT}^-\le a_{\cT}^+
\le\widetilde a_{\cT}+\eta_{\cT}$.
Substituting $\widehat\theta_{\cT}$ in the displayed inequalities
gives the corresponding comparison for the fitted predictor.
The clipping function is nondecreasing, so it preserves both
comparisons.
\end{proof}

The Covertype families in Section~\ref{subsec:application-protocol}
permit every pruning up to the leaf limit and every index
assignment. For each sign in~\eqref{eq:note24-box-risks}, we
therefore minimize over the original family using~\eqref{eq:leafcost}
and~\eqref{eq:dp}. At node $v$, the shifted counts are
\[
  \sum_{\ell\in\mathcal L(v)}
  (\widetilde N_{\cT,\ell,y}\pm t)
  =\widetilde N_{\cT,v,y}\pm|\mathcal L(v)|t.
\]
Dividing the shifted counts for $y=0$ and $y=1$ by $n$ gives
the two statistics used in~\eqref{eq:leafcost}. After minimizing
the reduced objective with the original tie rules, we add the
shifted second moment $\widetilde T_{\cT}\pm D(\cT)t/n$ once.
This is the shifted root count for $y=1$ divided by $n$.
For the release at all nodes, the independently perturbed
child counts need not sum to the corresponding parent count. Moreover, the
coefficients $w_{gj}$ in~\eqref{eq:leafcost} can be negative.
The argument using nonnegative loss coefficients therefore
does not justify shifting all released node counts in the
same direction.

For a family satisfying the assumptions of
Proposition~\ref{prop:grid}, the refined bounds on the minimum
risk over all $\varepsilon$-locally private predictors on the
permitted summaries are $\clip(a_{\cT}^- -h_q)$ and
$\clip(a_{\cT}^+)$. As in~\eqref{eq:decisions}, the lower bound on the feasible gain
uses the upper bound on the fitted candidate's risk. The upper
bound on the class gain uses the lower bound on the minimum
risk in the candidate class.

\paragraph{Population risk under independent assessment.}
Suppose the $n$ assessment records are independent draws from
$P$ and the public construction and training output are jointly
independent of the assessment sample and the assessment noise.
The spatial sampling design of Covertype does not establish
these assumptions. We condition on the public construction
and training output. For each tree, leaf limit, and release
method, the family $\cF_{\cT}$ and the fitted predictor
$\widehat\theta_{\cT}$ are then fixed. We omit the leaf
limit and release method from the subscripts.
Let $R^*_{P,\cT}=\min_{\theta\in\cF_{\cT}}R_P(\theta)$.
As in the proof of Theorem~\ref{thm:assessment}, the empirical
minimum is at most the empirical risk of a fixed population
minimizer. We apply the one-sided Hoeffding inequality to the
upper tail of that predictor's empirical risk and separately
to each tail of the fitted predictor's empirical risk. We
obtain the sampling bounds
\[
  R^*_{S,\cT}\le R^*_{P,\cT}+\rho_{\cT},
  \qquad
  |R_S(\widehat\theta_{\cT})-R_P(\widehat\theta_{\cT})|
  \le u_{\cT}.
\]
For $n=200{,}000$, we used $\rho_{\cT}=u_{\cT}=70185/16777216$.
The partial sum in Appendix~\ref{app:exact} gives
$e^{2n\rho_{\cT}^2}\ge S_{96}(2n\rho_{\cT}^2)\ge900$.
Each one-sided failure probability is therefore at most $1/900$.

When both sampling bounds hold and $E_t$ occurs for the
finest-leaf release, the inequalities before clipping in
the proof of Proposition~\ref{prop:note24-box-refinement} give
\[
  a_{\cT}^- -\rho_{\cT}
  \le R^*_{S,\cT}-\rho_{\cT}\le R^*_{P,\cT},
  \qquad
  R_{\cT}^-(\widehat\theta_{\cT})-u_{\cT}
  \le R_P(\widehat\theta_{\cT})
   \le R_{\cT}^+(\widehat\theta_{\cT})+u_{\cT}.
\]
Since $R^*_{P,\cT}\le R_P(\widehat\theta_{\cT})$, the refined
population bounds are
\[
\begin{aligned}
  L^P_{\cT}&=\clip(a_{\cT}^- -\rho_{\cT}),&
  U^P_{\cT}&=U^{P,\mathrm{fit}}_{\cT},\\
  L^{P,\mathrm{fit}}_{\cT}
    &=\clip(R_{\cT}^-(\widehat\theta_{\cT})-u_{\cT}),&
  U^{P,\mathrm{fit}}_{\cT}
    &=\clip(R_{\cT}^+(\widehat\theta_{\cT})+u_{\cT}).
\end{aligned}
\]
These bounds satisfy
\[
  L^P_{\cT}\le R^*_{P,\cT}\le R_P(\widehat\theta_{\cT})
  \le U^P_{\cT},\qquad
  L^{P,\mathrm{fit}}_{\cT}\le R_P(\widehat\theta_{\cT})
  \le U^{P,\mathrm{fit}}_{\cT}.
\]
The upper bound $\clip(a_{\cT}^+)$ on the empirical minimum
contains no sampling allowance. A minimizer defining
$a_{\cT}^+$ may depend on the assessment release, so adding
the sampling allowance for a fixed predictor would not justify
a population upper bound. Under the assumptions
of Proposition~\ref{prop:grid}, the lower bound for all
$\varepsilon$-locally private predictors on the permitted
summaries is $\clip(a_{\cT}^- -\rho_{\cT}-h_q)$.

For each original release method, we subtract $\rho_{\cT}$
from the lower bound on the empirical minimum and widen the
interval for the fitted predictor by $u_{\cT}$ on each side
before clipping. The upper bound on the fitted predictor's
population risk again bounds the minimum population risk
from above.
For each of the $2\cdot3\cdot2=12$ combinations of tree, leaf
limit, and release method, we use three one-sided sampling
bounds. Applying the union bound to the failure probabilities
of these $36$ bounds and the two assessment noise bounds gives
simultaneous coverage of at least
$1-36/900-2/200=0.95$ over the assessment sample and noise.
The refinement uses the original finest-leaf counts, families,
fitted predictors, and sampling and noise events. Reporting both
sets of intervals requires no further private release or allocation
of failure probability.

%% file: sections/23_covertype_calculations.tex
\subsection{Additional comparisons at two and four leaves}
\label{app:leaf-comparisons}

\paragraph{Original intervals for the score tree.}
We separately asked how much increasing the leaf limit
from two to four can reduce the minimum risk on the score
tree. At $m=2$, the finest-leaf release gives an upper
bound of $0.23068178$. At $m=4$, we subtract the grid
allowance $h_q=1/(4q^2)=0.0025$ in Proposition~\ref{prop:grid}
from the finite family's lower bound. The reduction is
therefore at most
\[
  0.23068178-(0.22476178-0.0025)=0.00842<0.01.
\]
This exclusion covers all $\log 4$-locally private predictors
based on the permitted score-tree summaries. It concerns
only this tree, representation, and privacy budget.

\paragraph{Refined intervals for the two trees.}
When both trees have a limit of two leaves, the refined
lower bound on the gain of the fitted score predictor
over the finite all-coordinate family is
$0.23949340-0.22934978=0.01014362$. This certifies the
requested gain of $0.01$. If the baseline includes all
$\log 4$-locally private predictors based on the permitted
all-coordinate summaries, the lower bound falls to
$0.01014362-0.0025=0.00764362$. The comparison with this
larger baseline remains unresolved.

\subsection{Computational cost and verification}
\label{subsec:application-resources}

One pass over $\cG_{10,4}$ gives the minima for all three
leaf limits on one tree. The $1{,}364$ codebooks contain
$5{,}005$ entries in total, giving $15\cdot5{,}005=75{,}075$
index costs in~\eqref{eq:leafcost}. For the current codebook,
we store a minimum and a minimizing choice for each of
$28$ feasible pairs $(v,s)$. There are $18$ feasible allocations of leaves
between child subtrees per codebook in~\eqref{eq:dp},
or $18\cdot1{,}364=24{,}552$ per pass.
The original comparison required eight passes, one for
each combination of tree, sample, and release method.
The refinement required four more passes, one for each
tree and each of the two bounds in~\eqref{eq:note24-box-risks}.
These counts exclude data acquisition, fitting the public
models, evaluating the score, traversing the trees, and
the bit complexity of arithmetic. The implementation also
stores arrays and record lists whose lengths depend on
the sample size, so the $28$ table entries do not bound
peak memory use. Evaluating the logistic score requires
more operations than testing one feature. The integer
comparison in Section~\ref{subsec:application-protocol}
avoids evaluating the Gaussian kernel or solving for
the ridge parameter and requires no additional release.

Independent verification scripts compute the loss directly
from the randomized response probabilities. They check the
original and refined bounds, the six public fits, and the
twelve equalities of decoded prediction distributions.
The original audit also reconstructed the paths of the
public development records from the source file. For each
public predictor, the scripts verify the paired lower and
upper bounds on the largest attainable risk reduction in
its finite family for both the assessment sample and the
full pool. For each of the $24$ endpoints, they verify
that the recorded candidate attains the corresponding
maximum. These prospective checks use only public information
and released statistics. Appendix~\ref{app:reproducibility}
describes the retained results and their verification.

%% file: sections/15_training_gate_proofs.tex
\section{Proofs for Assessment Before Further Training}
\label{app:pairedgate}

We bound the error in estimating pool risk differences
simultaneously for all pairs of predictors in $\cF$. This
allows us to assess both the predictor $\theta_0$ fitted on
public data and the predictor $\theta_A$ fitted from the
privately released assessment counts.

\begin{proof}[Proof of Theorem~\ref{thm:pairedgate}]
\emph{Risk reduction.}
We condition on the fixed pool and the public contract.
For each finest leaf $\ell$ of a public tree $\cT$ and each
$y\in\{0,1\}$, the indicator $\ind\{H_i\in C_\ell,\,Y_i=y\}$
has mean $p_{U,\ell,y}$ over the pool and mean
$N^{\mathrm{raw}}_{\ell,y}/n_{\ra}$ over the assessment
sample. Since we sample uniformly without replacement,
we use the moment-generating function bound of
\textcite{Serfling1974} stated in
\textcite[Proposition~2.2]{BardenetMaillard2015}.
We apply it to the indicator and its negative, each of
which takes values in an interval of length one.
Applying Markov's inequality to the
exponential of the centered sample sum gives, for either
sign and every $\lambda>0$,
\[
  \Prb\!\left\{
    \pm\left(\frac{N^{\mathrm{raw}}_{\ell,y}}{n_{\ra}}
             -p_{U,\ell,y}\right)>s
  \right\}
  \le \exp\!\left\{-\lambda n_{\ra}s
    +\frac{\lambda^2 n_{\ra}}{8}
     \left(1-\frac{n_{\ra}-1}{M}\right)\right\}.
\]
The choice $\lambda=4s/\bigl(1-(n_{\ra}-1)/M\bigr)$
minimizes the exponent. By~\eqref{eq:gatesampling}, the
resulting bound on each tail probability is
\[
  \exp\!\left\{-\frac{2n_{\ra}s^2}{1-(n_{\ra}-1)/M}\right\}
  \le\frac{\delta_s}{2p}.
\]
Applying the union bound to both tails of each of the $p$
proportions across the public trees gives
\[
  \Prb\!\left\{
    \left\|\frac{N^{\mathrm{raw}}}{n_{\ra}}-p_U\right\|_\infty>s
  \right\}\le\delta_s.
\]

For every possible set $\mathcal I$ of assessment indices,
the assumption on the noise added to the observed counts gives
$\Prb\{E_t^c\mid\mathcal I_{\ra}=\mathcal I\}\le\delta_z$.
Averaging over the choice of $\mathcal I_{\ra}$ gives
$\Prb\{E_t^c\}\le\delta_z$. When the sampling error in every
proportion is at most $s$ and $E_t$ occurs, we have
\[
  \|\widehat p-p_U\|_\infty
  \le \left\|\frac{N^{\mathrm{raw}}}{n_{\ra}}-p_U\right\|_\infty
     +\frac{\|\widetilde N-N^{\mathrm{raw}}\|_\infty}{n_{\ra}}
  \le s+\frac{t}{n_{\ra}}=\frac{\omega}{n_{\ra}}=u.
\]
Thus $E=\{\|\widehat p-p_U\|_\infty\le u\}$ occurs whenever
both error bounds hold. Applying the union bound to the
failures of the sampling and noise bounds gives
$\Prb\{E\}\ge1-\delta_s-\delta_z$, where the probability
is over the choice of assessment indices and the noise
added to the observed counts.

By Section~\ref{subsec:paired-bounds}, the pool risk of each
$\theta\in\cF$ is $R_U(\theta)=c_\theta^\top p_U$.
On $E$, H\"older's inequality gives, for every pair
$\vartheta,\theta\in\cF$,
\[
  \bigl|R_U(\vartheta)-R_U(\theta)
        -(c_\vartheta-c_\theta)^\top\widehat p\bigr|
  =\bigl|(c_\vartheta-c_\theta)^\top(p_U-\widehat p)\bigr|
  \le u\|c_\vartheta-c_\theta\|_1.
\]
Taking $\vartheta=\theta_0$ and using~\eqref{eq:pairedgatebound}
gives
\[
  \widetilde D_\theta-q_\theta
  \le R_U(\theta_0)-R_U(\theta)
  \le\widetilde D_\theta+q_\theta
  \qquad\text{for every }\theta\in\cF.
\]
These inequalities hold simultaneously and hence apply to
any predictor in $\cF$ fitted later on the reserved records.
Maximizing the upper bounds
over $\theta$ and using~\eqref{eq:gateheadroom} gives
\[
  H_U(\theta_0;\cF)
  =\max_{\theta\in\cF}\{R_U(\theta_0)-R_U(\theta)\}
  \le\max_{\theta\in\cF}\{\widetilde D_\theta+q_\theta\}.
\]
Since $\theta_0\in\cF$ and all pool risks lie in $[0,1]$,
we have $0\le H_U(\theta_0;\cF)\le1$. Clipping the maximum
on the right to $[0,1]$ therefore gives
$H_U(\theta_0;\cF)\le U_H$.

For $\mathcal C=\cF$, we have $R^*_{U,\cF}=R^*_{U,\mathcal C}$
and $h=0$. If $\mathcal C$ consists of all
$\varepsilon$-locally private predictors based on the
permitted summaries, Proposition~\ref{prop:grid} with
$P=U$ and $\cG_{q,K}\subseteq\cG$ gives
$0\le R^*_{U,\cF}-R^*_{U,\mathcal C}\le h_q=h$.
Thus, in either case, if rule~0 skips training on $E$,
then for every $\theta\in\mathcal C$,
\[
  R_U(\theta_0)-R_U(\theta)
  \le R_U(\theta_0)-R^*_{U,\mathcal C}
  =H_U(\theta_0;\cF)+\bigl(R^*_{U,\cF}-R^*_{U,\mathcal C}\bigr)
  \le U_H+h<\gamma.
\]

\emph{Number of records processed.}
Rule~0 processes the $n_{\ra}$ assessment records. It
accesses no reserved records if $I_0=0$ and at most
$n_{\rt}$ if $I_0=1$. For every partition and assessment
release, the number of distinct records processed is
therefore at most $n_{\ra}+n_{\rt}I_0$.
To bound the probability that rule~0 runs training, we use
the lower endpoint of each paired interval. On $E$, adding
$2q_\theta$ to both sides of
$\widetilde D_\theta-q_\theta\le R_U(\theta_0)-R_U(\theta)$
gives
\[
  \widetilde D_\theta+q_\theta
  \le R_U(\theta_0)-R_U(\theta)+2q_\theta
  \le H_U(\theta_0;\cF)+2q_{\max},
  \qquad q_{\max}=\max_{\theta\in\cF}q_\theta.
\]
The last bound is nonnegative and independent of $\theta$.
Maximizing over $\cF$ and clipping the result to $[0,1]$
therefore gives $U_H\le H_U(\theta_0;\cF)+2q_{\max}$.
If $H_U(\theta_0;\cF)+2q_{\max}+h<\gamma$, then
$U_H+h<\gamma$ on $E$. Consequently,
\[
  \Prb\{I_0=0\}\ge\Prb\{E\}\ge1-\delta_s-\delta_z.
\]
The expected number of distinct records processed is then
at most
\[
  \E[n_{\ra}+n_{\rt}I_0]
  =n_{\ra}+n_{\rt}\Prb\{I_0=1\}
  \le n_{\ra}+(\delta_s+\delta_z)n_{\rt}.
\]

\emph{Privacy.}
For a fixed partition, let $\theta_T$ denote the predictor
that the training algorithm would return on the reserved
records. We first consider a mechanism that always runs
training and releases $(\widetilde N,\theta_T)$. The
assessment and training mechanisms use disjoint sets of
record indices and independent random draws. Replacing
one record without changing its index affects only one
of the two mechanisms. By Proposition~\ref{prop:completeprivacy},
the joint release satisfies pure central differential
privacy with budget $\max\{\alpha_{\ra},\alpha_{\rt}\}$.
We can obtain the outputs of rule~0 by postprocessing this
pair. We compute the risk bounds and the training decision
$I_0=\ind\{U_H+h\ge\gamma\}$ from $\widetilde N$ and
public information. We return $\theta_0$ and withhold
$\theta_T$ if $I_0=0$, and return $\theta_T$ if $I_0=1$.
For the fixed partition, the training algorithm uses only
the reserved records and public information, and its random
draws are independent of $\widetilde N$. Running training
only when $I_0=1$ therefore gives the same distribution of
released outputs. The privacy budget also covers any
diagnostics computed from the private releases and public
information.

Since the choice of assessment indices is independent of
the representations and targets, the distribution of the
partition is the same for any two pools differing in one
record. For any event concerning the partition and the
released outputs, we apply the privacy inequality for each
fixed partition to the set of outputs for which the event
occurs. Averaging over this common distribution shows that
the central privacy guarantee also holds if we release the
partition. Every predictor
returned by rule~0 belongs to $\cF$. Its randomized response
channel in~\eqref{eq:rr} satisfies pure $\varepsilon$-local
differential privacy as in~\eqref{eq:localprivacy}.
\end{proof}

\paragraph{Maximization over prunings.}
We now show how to compute $B(\vartheta)$
in~\eqref{eq:assessment-erm-and-bound} for the family $\cF$
based on one public tree $\cT$. We hold the reference
predictor $\vartheta\in\cF$ fixed during the maximization,
even when we have selected it using $\widetilde N$. If the
release includes counts for other trees, the entries of
both $c_\vartheta$ and $c_\theta$ for those trees are zero
for every $\theta\in\cF$.
Let $b_{vgj}(\vartheta)$ denote the contribution
in~\eqref{eq:pairedgatecost} with $\vartheta$ in place of
$\theta_0$. For $\theta=(\pi,a,g)$, the sets $\mathcal L(v)$
with $v\in\pi$ partition the finest leaves of $\cT$. For
each $\ell\in\mathcal L(v)$, we have
$c_{\theta,\ell,y}=c_{ga_v,y}$. Substituting
$\widehat p=\widetilde N/n_{\ra}$ and $u=\omega/n_{\ra}$
and grouping the terms by the leaves of $\pi$ gives
\[
  (c_\vartheta-c_\theta)^\top\widehat p
  +u\|c_\vartheta-c_\theta\|_1
  =\sum_{v\in\pi}b_{vga_v}(\vartheta).
\]

For a fixed codebook $g$, let $F_g^{\max}(v,m')$ denote the
maximum sum of the leaf contributions over all prunings of
the subtree rooted at $v$ with exactly $m'$ leaves and all
assignments of indices to those leaves. We set
$F_g^{\max}(v,m')=-\infty$ if no such pruning exists.
Retaining $v$ as a leaf gives
\[
  F_g^{\max}(v,1)=\max_{j\in[k_g]}b_{vgj}(\vartheta).
\]
At a finest leaf, only $m'=1$ is feasible.
For an internal node $v$ with children $v_0,v_1$, every
pruning with $m'\ge2$ leaves retains both children. If
the pruned subtree rooted at $v_0$ has $m_0$ leaves,
the one rooted at $v_1$ has $m'-m_0$. Conversely, we can
combine any two such prunings and their index assignments
because $\cF$ permits every assignment. For each feasible
allocation of leaves, we can therefore attain both child
maxima simultaneously. Since the contributions add, we obtain
\[
  F_g^{\max}(v,m')
  =\max_{1\le m_0<m'}
    \{F_g^{\max}(v_0,m_0)+F_g^{\max}(v_1,m'-m_0)\},
  \qquad 2\le m'\le m.
\]
Induction from the finest leaves to the root proves that
the recurrence gives the maximum for each feasible leaf
count. Maximizing at the root over the permitted leaf counts
and codebooks and clipping the result to $[0,1]$ gives
\[
  B(\vartheta)=\clip\!\left(
    \max_{g\in\cG}\max_{1\le m'\le m}
    F_g^{\max}(\mathrm{root},m')\right).
\]
In particular, $B(\theta_0)=U_H$ by~\eqref{eq:pairedgatebound}.

For each codebook $g$ and index $j\in[k_g]$, we add the
contribution of each finest leaf in~\eqref{eq:pairedgatecost}
to every node on its path to the root. Each of the $D$ paths
contains at most $L+1$ nodes. As we process the indices, we
retain the largest contribution at each node. For each
codebook, the recurrence considers at most $m-1$ allocations
of leaves between the two child subtrees for each of at most
$Nm$ pairs $(v,m')$. Computing $B(\vartheta)$ for one tree
therefore requires
\[
  O\!\left(D(L+1)\sum_{g\in\cG}k_g+|\cG|Nm^2\right)
\]
unit-cost arithmetic operations, comparisons, and node
updates. We store two loss coefficients per finest leaf
for $\vartheta$ and reuse the table for each codebook.
Processing one codebook and one index at a time requires
$O(Nm+D)$ additional storage. The operation count excludes
the costs of evaluating the encoder and the split predicates,
generating the private release, and the bit complexity of
rational arithmetic.

\paragraph{Implementation of the release.}
The privacy guarantee does not cover diagnostics computed
directly from protected records, timings that depend on those
records, noise seeds, or the number of iterations of the noise
sampler. We do not release these quantities. The implementation
records the start of each release to prevent repeated draws.
If postprocessing fails, we can resume it using the retained
release without drawing new noise. For the two-sided geometric
distribution in~\eqref{eq:geometric}, we assume independent,
exactly uniform integer draws as in the sampling procedure
in Appendix~\ref{app:exact}.

%% file: sections/17_same_release_proofs.tex
\subsection{Fitting and assessing a predictor using the same released counts}
\label{app:same-release-selection}

\begin{proof}[Proof of Proposition~\ref{prop:same-release-selection}]
\emph{Risk reduction.}
Conditional on the fixed pool and the public contract,
the proof of Theorem~\ref{thm:pairedgate} gives
$\Prb\{E\}\ge1-\delta_s-\delta_z$. In that proof, we bounded
the error in each estimated risk difference on $E$.
Taking the upper endpoint of each interval gives
\[
  R_U(\vartheta)-R_U(\theta)
  \le (c_\vartheta-c_\theta)^\top\widehat p
      +u\|c_\vartheta-c_\theta\|_1
  \qquad\text{for all }\vartheta,\theta\in\cF.
\]
For each $\vartheta\in\cF$, maximizing the left-hand side
over $\theta\in\cF$ gives $R_U(\vartheta)-R^*_{U,\cF}$.
This difference lies in $[0,1]$. Maximizing the right-hand
side over $\theta\in\cF$ and clipping the result as
in~\eqref{eq:assessment-erm-and-bound} therefore gives
\[
  0\le R_U(\vartheta)-R^*_{U,\cF}\le B(\vartheta).
\]
Adding $0\le R^*_{U,\cF}-R^*_{U,\mathcal C}\le h$
from Section~\ref{subsec:public-rule}
gives~\eqref{eq:adaptive-anchor-coverage}. Since the
inequality holds for every $\vartheta\in\cF$ on the same
event $E$, it applies to both $\theta_A$ and
$\vartheta_\dagger$ even though we select them using
$\widetilde N$. If rule~2 skips training on $E$, then for
every $\theta\in\mathcal C$,
\[
  R_U(\vartheta_\dagger)-R_U(\theta)
  \le R_U(\vartheta_\dagger)-R^*_{U,\mathcal C}
  \le B(\vartheta_\dagger)+h<\gamma.
\]

\emph{Training decisions and record use.}
For every partition and assessment release, the choice of
$\vartheta_\dagger$ gives
\[
  B(\vartheta_\dagger)
  =\min\{B(\theta_0),B(\theta_A)\}\le B(\theta_0)=U_H.
\]
Since both rules use the same $h$ and $\gamma$, we have
\[
  I_2=\ind\{B(\vartheta_\dagger)+h\ge\gamma\}
  \le\ind\{U_H+h\ge\gamma\}=I_0.
\]
If $I_2=0$, rule~2 accesses no reserved records.
If $I_2=1$, then $I_0=1$. Both rules run the same training
algorithm on the same reserved records with the same random
draws. They therefore access identical records and return
the same predictor $\theta_T$, even if the algorithm uses
only part of the reserved sample. Thus rule~2 processes no
more reserved records than rule~0, whether or not $E$ occurs.

\emph{Risk comparison.}
If $I_2=1$, then $\Theta_2=\Theta_0=\theta_T$, so both
inequalities in~\eqref{eq:gate-risk-resource-comparison}
hold. If $I_2=0$, then $\Theta_2=\vartheta_\dagger$ and
$B(\vartheta_\dagger)+h<\gamma$. On $E$,
\eqref{eq:adaptive-anchor-coverage} gives
\[
  R_U(\Theta_2)
  \le R^*_{U,\mathcal C}+B(\vartheta_\dagger)+h
  <R^*_{U,\mathcal C}+\gamma
  \le\min\{R_U(\Theta_0),R_U(\theta_T)\}+\gamma.
\]
The last inequality holds because
$\Theta_0,\theta_T\in\cF\subseteq\mathcal C$. This proves
both strict inequalities when rule~2 skips training on $E$.
The comparison with $\theta_T$ holds even when neither rule
computes the predictor that training would return.

\emph{Privacy.}
For each fixed partition, the proof of
Theorem~\ref{thm:pairedgate} establishes pure central
differential privacy with budget
$\max\{\alpha_{\ra},\alpha_{\rt}\}$ for the joint release
$(\widetilde N,\theta_T)$. We compute $\theta_A$,
$B(\theta_0)$, $B(\theta_A)$, $\vartheta_\dagger$, and $I_2$
from $\widetilde N$ and public information. If $I_2=0$,
we return $\vartheta_\dagger$ and withhold $\theta_T$.
If $I_2=1$, we return $\theta_T$. These operations preserve
the central privacy guarantee by postprocessing. Since the
random draws for training are independent of $\widetilde N$
for the fixed partition, running training only when $I_2=1$
gives the same distribution of released outputs. Every
predictor returned by rule~2 belongs to $\cF$, so its channel
satisfies pure $\varepsilon$-local differential privacy
as in~\eqref{eq:localprivacy}.
\end{proof}

\paragraph{Upper bound on the reduction in the risk of $\theta_A$.}
By~\eqref{eq:assessment-erm-and-bound}, $\theta_A$ minimizes
$c_\theta^\top\widehat p$ over $\cF$. Thus, even if some
released counts are negative, we have
\[
  \widetilde G_\theta
  =(c_\theta-c_{\theta_A})^\top\widehat p\ge0
  \qquad\text{for every }\theta\in\cF.
\]
For $\vartheta=\theta_A$, the quantity maximized
in~\eqref{eq:assessment-erm-and-bound} satisfies
\[
  (c_{\theta_A}-c_\theta)^\top\widehat p
     +u\|c_{\theta_A}-c_\theta\|_1
  =u\|c_{\theta_A}-c_\theta\|_1-\widetilde G_\theta
  \le uD_A,
\]
where $D_A=\max_{\theta\in\cF}\|c_{\theta_A}-c_\theta\|_1$.
The term for $\theta=\theta_A$ is zero. The maximum therefore
lies in $[0,uD_A]$. Clipping it to $[0,1]$ gives
$B(\theta_A)\le\min\{1,uD_A\}$ and proves
\eqref{eq:assessment-gap-certificate}.

\paragraph{A sufficient condition for processing fewer records.}
For the family $\cF$ based on the public tree $\cT$, let
\[
  D_{\cF}=\max_{\vartheta,\theta\in\cF}
           \|c_\vartheta-c_\theta\|_1.
\]
Since $\theta_A\in\cF$, we have $D_A\le D_{\cF}$ for
every release. As shown in the proof of
Proposition~\ref{prop:note24-binary-envelope}, the two loss
coefficients at each finest leaf are nonnegative and sum
to at most one. The entries of $c_\theta$ associated with
other trees are zero. Thus, for every $\theta\in\cF$,
\[
  \|c_\theta\|_1
  =\sum_{\ell\in\mathcal L(\mathrm{root})}
    (c_{\theta,\ell,0}+c_{\theta,\ell,1})\le D(\cT).
\]
The triangle inequality gives $D_{\cF}\le2D(\cT)$.

Suppose the requested reduction satisfies
\[
  uD_{\cF}+h<\gamma
  \le R_U(\theta_0)-R^*_{U,\mathcal C}.
\]
For every release, the choice of $\vartheta_\dagger$,
\eqref{eq:assessment-gap-certificate}, and the assumption
$uD_{\cF}+h<\gamma$ give
\[
  B(\vartheta_\dagger)+h
  \le B(\theta_A)+h\le uD_A+h\le uD_{\cF}+h<\gamma.
\]
Thus rule~2 skips training for every release.
On $E$, applying~\eqref{eq:adaptive-anchor-coverage}
to $\theta_0$ and using the assumed upper bound on
$\gamma$ gives
\[
  U_H+h=B(\theta_0)+h
  \ge R_U(\theta_0)-R^*_{U,\mathcal C}\ge\gamma.
\]
Hence rule~0 runs training on $E$, including when
$U_H+h=\gamma$. The sufficient condition involves unknown
pool risks. Both rules make their decisions using only
the released counts and public information.
The two rules process the same assessment records. If every
training run processes all $n_{\rt}$ reserved records,
using rule~2 in place of rule~0 reduces the number of
distinct records processed by $n_{\rt}(I_0-I_2)$.
Under the stated condition, $I_0-I_2=1$ on $E$ and
$I_0-I_2\ge0$ for every release. Taking expectations over
the choice of assessment indices and the noise added to
the observed counts gives
\[
  n_{\rt}\E[I_0-I_2]
  \ge n_{\rt}\Prb\{E\}
  \ge (1-\delta_s-\delta_z)n_{\rt}.
\]

\paragraph{Computation from the released counts.}
For $\theta=(\pi,a,g)\in\cF$, the sets $\mathcal L(v)$
with $v\in\pi$ partition the finest leaves of $\cT$.
For each $\ell\in\mathcal L(v)$, the loss coefficients
are $c_{\theta,\ell,0}=\nu_{ga_v}$ and
$c_{\theta,\ell,1}=1+w_{ga_v}$. Grouping the terms of
$c_\theta^\top\widehat p$ by the retained leaves gives
\[
\begin{aligned}
  c_\theta^\top\widehat p
  &=\frac{1}{n_{\ra}}\sum_{v\in\pi}
     \sum_{\ell\in\mathcal L(v)}
      \bigl[\nu_{ga_v}\widetilde N_{\ell,0}
            +(1+w_{ga_v})\widetilde N_{\ell,1}\bigr]\\
  &=\sum_{v\in\pi}\widetilde B_v
    +\sum_{v\in\pi}\bigl(\nu_{ga_v}\widetilde A_v
                         +w_{ga_v}\widetilde B_v\bigr).
\end{aligned}
\]
In the first sum on the last line, each released count
$\widetilde N_{\ell,1}$ occurs exactly once with coefficient
$1/n_{\ra}$. Hence
$\sum_{v\in\pi}\widetilde B_v=\widetilde B_{\mathrm{root}}$
for every pruning. By Proposition~\ref{prop:optimization},
minimizing the second sum using~\eqref{eq:leafcost}
and~\eqref{eq:dp} gives $\theta_A$ even when some
released counts are negative. We resolve ties as
specified after~\eqref{eq:dp}.
After fitting $\theta_A$, we use the recurrence for
$F_g^{\max}$ in Appendix~\ref{app:pairedgate} to compute
$B(\theta_0)$ and $B(\theta_A)$. This requires at most two
maximizations. If $c_{\theta_0}=c_{\theta_A}$, the quantity
maximized in~\eqref{eq:assessment-erm-and-bound} is the same
for either reference predictor, so one maximization suffices.
Reusing the table for the minimization and the maximizations
requires $O(Nm+D)$ additional storage. The training decision
does not require a separate computation of $D_A$.

%% file: sections/20_reconstruction.tex
\section{Public Split Predicates and Kernel Reconstruction}

\subsection{KAHM reconstruction via multi-output kernel ridge regression}
\label{subsec:kahm}

We illustrate how to define split predicates for the public tree
$\cT$ using the reconstruction errors of the Kernel Affine Hull
Machine (KAHM) \parencite[Definition~1]{KumarMoserFischer2024}.
Let $\mathbf X^1,\ldots,\mathbf X^c$ be public reference sets
satisfying the assumptions for KAHM reconstruction in
\textcite{geometry2026}. We fix the reference sets and all
parameters of the construction before accessing any protected
records. For each reference set $\mathbf X^j$, KAHM assigns a
weight to each reference vector as a function of the representation
value $h\in\mathcal H$. When the sum of the weights is nonzero,
KAHM reconstructs $h$ by dividing the weighted sum of the reference
vectors by the sum of the weights.

For each reference set $\mathbf X^j$, let $\mathcal T_j(h)\in[0,1]$
denote the score that combines the Euclidean and angular errors
in reconstructing $h$ from $\mathbf X^j$. Let $D_j$ be the set of
all $h\in\mathcal H$ for which the sum of the weights and both
norms used to compute the angular error are nonzero. Since each
split predicate must be defined on all of $\mathcal H$, we set
$\overline{\mathcal T}_j(h)=\mathcal T_j(h)$ for $h\in D_j$
and $\overline{\mathcal T}_j(h)=1$ otherwise. For fixed public
parameters $\tau>0$ and $\omega>0$, we use the extended scores
to define one feature per reference set,
\begin{equation}\label{eq:kahmpredicates}
  \phi_j(h)=
  \frac{(1-\overline{\mathcal T}_j(h)+\tau)^\omega}
       {\sum_{i=1}^c(1-\overline{\mathcal T}_i(h)+\tau)^\omega},
  \qquad j=1,\ldots,c.
\end{equation}
Since $\overline{\mathcal T}_j(h)\in[0,1]$ and $\tau>0$, the
denominator is positive for every $h\in\mathcal H$. Each $\phi_j$
is measurable and takes values in $[0,1]$. For a given $h$, the
feature values sum to one, and a smaller extended reconstruction
score gives a larger feature value. At each internal node $v$,
we fix a public index $j(v)\in\{1,\ldots,c\}$ and a public
threshold $t_v$. For $h\in C_v$, the predicate
$\phi_{j(v)}(h)\le t_v$ determines which child of $v$ is reached.
We use these features only to partition $\mathcal H$.

KAHM reconstruction admits an equivalent implementation through
multi-output kernel ridge regression. For each public reference
set, a single regression supplies both the numerator and the
denominator of the reconstruction. To establish this equivalence,
we fix a reference set $\mathbf X^j$ and omit the index $j$ for ease
of notation. Let $\mathbf X$ be the matrix whose rows are the
reference vectors. Using the same encoding and kernel as in the
KAHM reconstruction, we form the Gram matrix $K$ of the encoded
reference vectors. Let $k_h$ be the column vector of kernel
evaluations between the encoding of $h$ and the encoded reference
vectors, in the order of the rows of $\mathbf X$. Let $\lambda>0$
be the ridge parameter used in the KAHM reconstruction and define
$B=(K+\lambda I)^{-1}$. The entries of $Bk_h$ are the unnormalized
weights assigned to the reference vectors.

We use the encoded reference vectors as regression inputs and
$[\mathbf X,\mathbf 1]$ as the response matrix, where $\mathbf 1$
is a column of ones. Let $\widehat x(h)$ denote the vector of
fitted values for the coordinate columns and $\widehat 1(h)$
the fitted value for the column of ones. For
$\mathbf 1^\top Bk_h\ne 0$, the KAHM reconstruction and the
fitted outputs satisfy
\begin{equation}\label{eq:kahmcompilation}
  \mathcal A_{\mathbf X}(h)=
  \frac{\mathbf X^\top Bk_h}{\mathbf 1^\top Bk_h},
  \qquad
  [\widehat x(h)^\top,\widehat 1(h)]
  =k_h^\top B[\mathbf X,\mathbf 1].
\end{equation}
Since $B$ is symmetric, $\widehat x(h)=\mathbf X^\top Bk_h$
and $\widehat 1(h)=\mathbf 1^\top Bk_h$. Thus the fitted value
for the column of ones equals the sum of the unnormalized weights.
Dividing $\widehat x(h)$ by this sum gives the KAHM reconstruction
$\mathcal A_{\mathbf X}(h)$ whenever $\widehat 1(h)\ne 0$.
We can compute the coefficient matrix $B[\mathbf X,\mathbf 1]$
once for each public reference set.
In exact arithmetic, the identity in~\eqref{eq:kahmcompilation}
preserves each reconstruction score on its domain $D_j$. With
the specified extension outside $D_j$, the features
in~\eqref{eq:kahmpredicates} are therefore unchanged for every
$h\in\mathcal H$. Consequently, every representation value follows
the same path through $\cT$, including when a feature value equals
a threshold. The summary map $T_\pi$ is thus unchanged for every
permitted pruned tree $\pi$, as are the predictor family $\cF$
and its minimum attainable risk. The operation count in
Proposition~\ref{prop:optimization} excludes the cost of
evaluating the public predicates.

\subsection{Reconstruction from two reference values}
\label{subsec:reconstruction-check}

We verify the reconstruction identity
in~\eqref{eq:kahmcompilation} for the tree in
Section~\ref{subsec:four-leaf-example}. For this check,
we specify the reference values $\mathbf X=(0,7)^\top$,
the Gaussian kernel $\kappa(h,x)=2^{-(h-x)^2}$, and
the ridge parameter $\lambda=1/2$. The response matrix
$[\mathbf X,\mathbf 1]$ has rows $(0,1)$ and $(7,1)$.
With $\kappa_{07}=\kappa(0,7)=2^{-49}$, we have
\[
  K+\lambda I=
  \begin{pmatrix}3/2&\kappa_{07}\\ \kappa_{07}&3/2\end{pmatrix},
  \qquad
  k_h=\kappa(h,0)\begin{pmatrix}1\\ \psi(h)\end{pmatrix},
  \qquad
  \psi(h)=\frac{\kappa(h,7)}{\kappa(h,0)}=2^{14h-49}.
\]
Inverting $K+\lambda I$ and cancelling the common factor
$\kappa(h,0)$ in~\eqref{eq:kahmcompilation} gives
\begin{equation}\label{eq:matchedkernel}
  \mathcal A_{\mathbf X}(h)
  =7\frac{(3/2)\psi(h)-\kappa_{07}}
          {(3/2-\kappa_{07})(1+\psi(h))}.
\end{equation}
The denominator is positive for every real $h$. As a
function of $x=\psi(h)$, the right-hand side has derivative
$7(3/2+\kappa_{07})/[(3/2-\kappa_{07})(1+x)^2]>0$.
Since $\psi$ is strictly increasing in $h$, for every
real input $h$ and threshold $a$ we have
\[
  h\le a\quad\Longleftrightarrow\quad
  \mathcal A_{\mathbf X}(h)\le\mathcal A_{\mathbf X}(a).
\]
Replacing each input and threshold by its reconstruction
therefore preserves every region of the tree, including
the assignment of inputs outside the support of $H$.

At the $15$ inputs $0,1/2,\ldots,7$, the exponent $14h-49$
is an integer. After cancelling $\kappa(h,0)$, we can
therefore evaluate both the matrix expression and
\eqref{eq:matchedkernel} in rational arithmetic. The two
values agreed at all $15$ inputs. The original and
reconstructed predicates also agreed in all $56$
comparisons of the eight integer inputs with the seven
internal thresholds.

\subsection{Reconstruction of the Covertype score}
\label{app:score-check}

Section~\ref{subsec:application-protocol} defines the integer score
and the thresholds used in the Covertype studies.
We can also express each score-tree split as a threshold
on a reconstructed score. For the public reference values
$0$ and $1$, the KAHM construction of
\textcite{geometry2026} gives the kernel
$k(s,x)=e^{-(s-x)^2}$ and the ridge parameter
$\lambda_X^*=\widehat e+1\ge1$. Let $A$ denote the scalar
reconstruction in Proposition~\ref{prop:native_threshold_compilation}.
Since $A$ is strictly increasing for every positive ridge
parameter, for each integer threshold $a$ we have
\[
  u(h)\le a
  \quad\Longleftrightarrow\quad
  \frac{u(h)}{4096}\le\frac{a}{4096}
  \quad\Longleftrightarrow\quad
  A\!\left(\frac{u(h)}{4096}\right)
    \le A\!\left(\frac{a}{4096}\right).
\]
We use the integer comparison, which preserves every
split decision, including the decision at equality.
We do not use the features in~\eqref{eq:kahmpredicates}
based on reconstruction errors.

%% file: sections/21_optimization_and_assessment_proofs.tex
\section{Proofs for Optimal Pruning and Independent Assessment}
\label{app:optimization-assessment-proofs}

\subsection{Exact minimization and computational cost (Proposition~\ref{prop:optimization})}
\label{app:pruning-proof}

\begin{proof}
For a fixed codebook $g\in\cG$, we prove by induction
from the finest leaves to the root that the dynamic
program computes $F_g(v,s)$ for every node $v$ and every
feasible leaf count $s$. For $s=1$, the minimum cost
is $c_g(v)$ by~\eqref{eq:leafcost}. This establishes
the claim for every finest leaf. Suppose the claim holds
for both children $v_0$ and $v_1$ of an internal node $v$.
Every pruning of the subtree rooted at $v$ with $s\ge2$
leaves determines a pair of prunings of the two child
subtrees with $t$ and $s-t$ leaves, respectively, for
some $1\le t<s$. Conversely, any two such prunings and
their index assignments can be combined to obtain a
feasible pruning with $s$ leaves and an index assignment
to those leaves. For each feasible $t$, the two minima
$F_g(v_0,t)$ and $F_g(v_1,s-t)$ can therefore be attained
simultaneously. Since the leaf contributions add, the
minimum cost for this allocation of leaves is
$F_g(v_0,t)+F_g(v_1,s-t)$. Minimizing over $t$ gives
$F_g(v,s)$ as in~\eqref{eq:dp}, completing the induction.
Minimizing $F_g(\mathrm{root},s)$ over $g\in\cG$ and
$1\le s\le m$ then gives the minimum of the noisy reduced
objective over $\cF$. 

Each record contributes to the statistics of at most
$d$ nodes. Updating the node statistics for all $n$
records therefore requires $O(nd)$ operations. For each
codebook $g$, computing the sum of its entries and the
sum of their squares requires $O(k_g)$ operations.
Using these two sums, we can compute $\mu_{gj}$,
$\nu_{gj}$, and $w_{gj}$ in~\eqref{eq:moments} in
constant time for each index $j$. Evaluating
\eqref{eq:leafcost} for all $N$ nodes therefore requires
$O(Nk_g)$ operations. For each of at most $Nm$ pairs
$(v,s)$, we consider at most $m-1$ values of $t$
in~\eqref{eq:dp}. Computing the minima for all such
pairs requires $O(Nm^2)$ operations per codebook.
Selecting a minimizing leaf count at the root and
recovering the corresponding pruned tree and index
assignment require $O(m)$ operations because a pruned
binary tree with at most $m$ leaves has at most $2m-1$
nodes. Summing these costs over all $J$ codebooks
gives~\eqref{eq:cost}.
For each feasible pair $(v,s)$, we store the minimum
cost and a minimizing choice. After processing a
codebook, we retain the best predictor found so far
and reuse the same table for the next codebook.
The dynamic program thus requires $O(Nm)$ storage.
For a new input, the path from the root to the
corresponding leaf contains at most $L$ internal
nodes. At that leaf, the channel randomizes the
assigned index according to~\eqref{eq:rr}, and the
decoder maps the randomized index to a prediction.
\end{proof}

\subsection{Risk bounds from independent assessment (Theorem~\ref{thm:assessment})}
\label{app:assessment-proof}

\begin{proof}
We condition on the information used to select
$\hat\theta$. Under this conditioning, $\hat\theta$ is
fixed and the assessment records remain independent
draws from $P$. For each fixed predictor $\theta\in\cF$,
the losses $\ell_\theta(H_i,Y_i)$ are independent,
take values in $[0,1]$, and have mean $R(\theta)$.
Each loss in~\eqref{eq:risk} already averages over
the randomized output $Z$. Since $\cF$ is finite, we can fix a predictor
$\theta^*\in\cF$ such that $R(\theta^*)=\Rstar$. Following the argument of
\textcite[Proposition~5]{certificates2026}, we use the
fact that, for every assessment sample,
\[
  a_{\ra}
  =\min_{\theta\in\cF}\widehat R_{\ra}(\theta)
  \le\widehat R_{\ra}(\theta^*).
\]
Applying the one-sided Hoeffding inequality to the
empirical risk of $\theta^*$ gives
\[
  \Prb\{a_{\ra}>\Rstar+\rho(\delta_L)\}
  \le\Prb\{\widehat R_{\ra}(\theta^*)
       >R(\theta^*)+\rho(\delta_L)\}
  \le\delta_L.
\]
Thus, to bound $a_{\ra}$ from above, it suffices to
control the sampling error for a single population
minimizer. To bound $R(\hat\theta)$ from above, we apply the
one-sided Hoeffding inequality to the lower tail of
the empirical risk of $\hat\theta$. This gives
\[
  \Prb\{\widehat R_{\ra}(\hat\theta)
          <R(\hat\theta)-\rho(\delta_U)\}
  \le\delta_U.
\]
By the union bound, the probability that either of these
two sampling deviations occurs or that the noise bound
in~\eqref{eq:assessnoise} fails is at most
$\delta_L+\delta_U+\delta_{\ra,z}$.
When none of these events occurs, we have
\[
  \widetilde a_{\ra}-\eta_{\ra}-\rho(\delta_L)
  \le a_{\ra}-\rho(\delta_L)
   \le\Rstar,
  \qquad
  R(\hat\theta)
  \le\widehat R_{\ra}(\hat\theta)+\rho(\delta_U)
  \le\widetilde R_{\ra}(\hat\theta)
       +\eta_{\ra}+\rho(\delta_U).
\]
If $\cG$ contains the grid catalog $\cG_{q,K}$,
Proposition~\ref{prop:grid} gives
$\Rstar-\Wstar\le h_q$. Combining this inequality
with the preceding lower bound on $\Rstar$ gives
\[
  \widetilde a_{\ra}-\eta_{\ra}-\rho(\delta_L)-h_q
  \le\Rstar-h_q\le\Wstar.
\]
Since $\hat\theta\in\cF$, we also have
$\Rstar\le R(\hat\theta)$. The clipping function is
nondecreasing and leaves every value in $[0,1]$
unchanged. Since all population risks lie in this
interval, clipping preserves the preceding inequalities.
The definitions in~\eqref{eq:endpoints}
and~\eqref{eq:continuouslower} therefore
give~\eqref{eq:coverage}.
\end{proof}

\subsection{Certification and exclusion of a requested gain (Theorem~\ref{thm:useful})}
\label{app:gain-proof}

\begin{proof}
Let $E$ denote the event on which the assessment noise
bound in~\eqref{eq:assessnoise} holds simultaneously
with the two sampling bounds
\[
  a_{\ra}\le\Rstar+\rho(\delta_L),
  \qquad
  \widehat R_{\ra}(\hat\theta)
  \ge R(\hat\theta)-\rho(\delta_U)
\]
and the two baseline bounds
\[
  R^*_{\cB}-w_B^-\le L_B\le R^*_{\cB},
  \qquad
  R^*_{\cB}\le U_B\le R^*_{\cB}+w_B^+.
\]
As shown in the proof of Theorem~\ref{thm:assessment},
the failure probabilities of the two sampling bounds
are at most $\delta_L$ and $\delta_U$, respectively.
By assumption, the probability that either baseline
bound fails is at most $\delta_B+\delta_{B,w}$.
By the union bound,
\[
  \Prb\{E\}\ge
  1-\bigl(\delta_{\ra,z}+\delta_L+\delta_U
     +\delta_B+\delta_{B,w}\bigr).
\]
On $E$, the confidence bounds in~\eqref{eq:coverage}
hold.

\emph{Certification.}
Combining Theorem~\ref{thm:selection} with
Proposition~\ref{prop:grid} gives, with probability
at least $1-\delta_{\rt,s}-\delta_{\rt,z}$,
\[
  R(\hat\theta)
  \le\Rstar+2e_{\rt}+\xi_{\rt}
  \le\Wstar+h_q+2e_{\rt}+\xi_{\rt}
  =\Wstar+a_{\rt}.
\]
Since $\hat\theta$ is selected independently of the
assessment sample, the one-sided Hoeffding inequality
gives, with probability at least $1-\delta_+$,
\[
  \widehat R_{\ra}(\hat\theta)
  \le R(\hat\theta)+s_+.
\]
Suppose that $E$ occurs and that the preceding upper
bounds on the population risk $R(\hat\theta)$ and the
empirical assessment risk $\widehat R_{\ra}(\hat\theta)$
both hold. Since $E$ includes the assessment noise bound
in~\eqref{eq:assessnoise}, the first inequality
in~\eqref{eq:resolution} gives
\[
  U_{\hat\theta}
  \le R(\hat\theta)+u_{\ra}
  \le\Wstar+a_{\rt}+u_{\ra}.
\]
Combining this inequality with
$L_B\ge R^*_{\cB}-w_B^-$ gives
\[
  L_B-U_{\hat\theta}
  \ge R^*_{\cB}-w_B^--\Wstar-a_{\rt}-u_{\ra}
  \ge\gamma,
\]
where the last inequality follows
from~\eqref{eq:usefulaccept}. By~\eqref{eq:decisions},
\[
  R^*_{\cB}-R(\hat\theta)
  \ge L_B-U_{\hat\theta}\ge\gamma.
\]
Thus, we certify that $\hat\theta$ achieves a gain
of at least $\gamma$ relative to the baseline class
$\cB$. By the union bound, the probability that $E$ occurs
and the upper bounds on $R(\hat\theta)$ and
$\widehat R_{\ra}(\hat\theta)$ both hold is at least
\[
  \Prb\{E\}
  -\delta_{\rt,s}-\delta_{\rt,z}-\delta_+.
\]
Substituting the lower bound on $\Prb\{E\}$ gives
the stated probability guarantee for certification.

\emph{Exclusion.}
With probability at least $1-\delta_{\ra,s}$, the
empirical assessment risk of every predictor in $\cF$
differs from its population risk by at most
$\sigma_{\ra}$. This follows from Hoeffding's inequality
and a union bound over $\cF$. On this event,
\[
  \widehat R_{\ra}(\theta)
  \ge R(\theta)-\sigma_{\ra}
  \qquad\text{for every }\theta\in\cF.
\]
Taking the minimum over $\theta\in\cF$ gives
\[
  a_{\ra}\ge\Rstar-\sigma_{\ra}.
\]
Suppose that $E$ occurs and that the preceding lower
bound on the minimum empirical assessment risk
$a_{\ra}$ holds. Since $E$ includes the assessment
noise bound in~\eqref{eq:assessnoise}, we have
\[
  \widetilde a_{\ra}
  \ge a_{\ra}-\eta_{\ra}
  \ge\Rstar-\sigma_{\ra}-\eta_{\ra}.
\]
Substituting this lower bound
into~\eqref{eq:continuouslower} gives
\[
  L_W
  \ge\Rstar-\sigma_{\ra}-2\eta_{\ra}
       -\rho(\delta_L)-h_q
  =\Rstar-w_{\ra}-h_q
  \ge\Wstar-w_{\ra}-h_q,
\]
where the equality follows from the definition of
$w_{\ra}$ in~\eqref{eq:resolution} and the last
inequality follows from $\Wstar\le\Rstar$. Combining this inequality with
$U_B\le R^*_{\cB}+w_B^+$ gives
\[
  U_B-L_W
  \le R^*_{\cB}-\Wstar+w_B^++w_{\ra}+h_q
  <\gamma,
\]
where the last inequality follows
from~\eqref{eq:usefulexclude}. Since $E$ also implies
$R^*_{\cB}\le U_B$ and $L_W\le\Wstar$, we obtain
\[
  R^*_{\cB}-\Wstar\le U_B-L_W<\gamma.
\]
Thus, we rule out a gain of at least $\gamma$ for all
$\varepsilon$-locally private predictors based on the
permitted summaries. For the finite family $\cF$, the second inequality
in~\eqref{eq:resolution} gives
\[
  L_{\cF}\ge\Rstar-w_{\ra}.
\]
Combining this inequality with
$U_B\le R^*_{\cB}+w_B^+$ and using~\eqref{eq:decisions}
gives
\[
  R^*_{\cB}-\Rstar
  \le U_B-L_{\cF}
  \le R^*_{\cB}-\Rstar+w_B^++w_{\ra}.
\]
If the right-hand side is less than $\gamma$, we rule
out a gain of at least $\gamma$ for every predictor
in $\cF$. By the union bound, the probability that $E$ occurs
and $a_{\ra}\ge\Rstar-\sigma_{\ra}$ holds is at least
\[
  \Prb\{E\}-\delta_{\ra,s}.
\]
Substituting the lower bound on $\Prb\{E\}$ gives
the stated joint probability guarantee for the two
exclusion rules.
\end{proof}

\subsection{Privacy of training and independent assessment (Proposition~\ref{prop:completeprivacy})}
\label{app:privacy-proof}

\begin{proof}
Let $\mathcal M_{\rt}$ and $\mathcal M_{\ra}$ denote
the training and assessment mechanisms, respectively.
For a dataset $S=(S_{\rt},S_{\ra})$, we denote their
joint release by
\[
  \mathcal M(S)
  =\bigl(\mathcal M_{\rt}(S_{\rt}),
         \mathcal M_{\ra}(S_{\ra})\bigr).
\]
Let $S'=(S'_{\rt},S'_{\ra})$ be a neighbor of $S$,
and let $E$ be any measurable set of possible outputs
of the joint mechanism $\mathcal M$. The training
and assessment samples have disjoint sets of record
indices. Since replacing a record preserves its
assignment to training or assessment, exactly one
of the following two cases occurs.
\begin{enumerate}
\item $S_{\rt}$ and $S'_{\rt}$ are neighboring
samples, and $S_{\ra}=S'_{\ra}$.
\item $S_{\ra}$ and $S'_{\ra}$ are neighboring
samples, and $S_{\rt}=S'_{\rt}$.
\end{enumerate}
In the first case, the assessment release has the
same probability distribution under $S$ and $S'$.
We denote this common distribution by $\mu_{\ra}$.
For each possible assessment release $y$, we define
the measurable set of training releases
\[
  E_y=\{x:(x,y)\in E\}.
\]
Since $S_{\rt}$ and $S'_{\rt}$ are neighboring
samples, the pure $\alpha_{\rt}$-central differential
privacy of $\mathcal M_{\rt}$ gives
\[
  \Prb\{\mathcal M_{\rt}(S_{\rt})\in E_y\}
  \le e^{\alpha_{\rt}}
  \Prb\{\mathcal M_{\rt}(S'_{\rt})\in E_y\}.
\]
Using the independence of the training and assessment
releases for each fixed dataset, we integrate the
preceding inequality with respect to $\mu_{\ra}$
to obtain
\[
\begin{aligned}
  \Prb\{\mathcal M(S)\in E\}
  &=\int
    \Prb\{\mathcal M_{\rt}(S_{\rt})\in E_y\}
    \,\mu_{\ra}(dy)\\
  &\le e^{\alpha_{\rt}}\int
    \Prb\{\mathcal M_{\rt}(S'_{\rt})\in E_y\}
    \,\mu_{\ra}(dy)
   =e^{\alpha_{\rt}}
    \Prb\{\mathcal M(S')\in E\}.
\end{aligned}
\]
In the second case, the training release has the
same probability distribution under $S$ and $S'$.
We denote this common distribution by $\mu_{\rt}$.
For each possible training release $x$, we define
the measurable set of assessment releases
\[
  E^x=\{y:(x,y)\in E\}.
\]
Since $S_{\ra}$ and $S'_{\ra}$ are neighboring
samples, the pure $\alpha_{\ra}$-central differential
privacy of $\mathcal M_{\ra}$ gives
\[
  \Prb\{\mathcal M_{\ra}(S_{\ra})\in E^x\}
  \le e^{\alpha_{\ra}}
  \Prb\{\mathcal M_{\ra}(S'_{\ra})\in E^x\}.
\]
Using the independence of the training and assessment
releases for each fixed dataset, we integrate the
preceding inequality with respect to $\mu_{\rt}$
to obtain
\[
\begin{aligned}
  \Prb\{\mathcal M(S)\in E\}
  &=\int
    \Prb\{\mathcal M_{\ra}(S_{\ra})\in E^x\}
    \,\mu_{\rt}(dx)\\
  &\le e^{\alpha_{\ra}}\int
    \Prb\{\mathcal M_{\ra}(S'_{\ra})\in E^x\}
    \,\mu_{\rt}(dx)
   =e^{\alpha_{\ra}}
    \Prb\{\mathcal M(S')\in E\}.
\end{aligned}
\]
Taking the larger of the two privacy budgets gives,
for every pair of neighboring datasets $S,S'$ and
every measurable set $E$ of possible joint releases,
\[
  \Prb\{\mathcal M(S)\in E\}
  \le e^{\max\{\alpha_{\rt},\alpha_{\ra}\}}
  \Prb\{\mathcal M(S')\in E\}.
\]
We compute the selected predictor $\hat\theta$, the
confidence bounds, the decisions, and any indications
of numerical failure using only the output
$\mathcal M(S)$ of the joint mechanism and public
information. By the postprocessing property of
differential privacy, releasing these quantities
together with $\mathcal M(S)$ preserves pure central
differential privacy with budget
$\max\{\alpha_{\rt},\alpha_{\ra}\}$. Conditional on the jointly released training and
assessment statistics $\mathcal M(S)$, the selected
predictor $\hat\theta$ is fixed. Let $k$ denote the
number of entries in its codebook. For each new
input, the channel draws the randomized index $Z$
using fresh randomness. By~\eqref{eq:rr}, for every
pair of representation values $h,h'\in\mathcal H$
and every output index $z\in[k]$, we have
\[
  Q_{\hat\theta}(z\mid h)
  \le\frac{e^\varepsilon}{k+e^\varepsilon-1}
  \le e^\varepsilon Q_{\hat\theta}(z\mid h').
\]
Summing over all $z\in B$ gives
\[
  Q_{\hat\theta}(B\mid h)
  \le e^\varepsilon Q_{\hat\theta}(B\mid h')
  \qquad\text{for every }B\subseteq[k].
\]
Thus, the channel satisfies the pure
$\varepsilon$-local differential privacy requirement
in~\eqref{eq:localprivacy}. Since the decoded
prediction $g_{\hat\theta}(Z)$ is a deterministic
function of $Z$ for a fixed predictor $\hat\theta$,
releasing it preserves the same local privacy
guarantee by postprocessing.
\end{proof}

%% file: sections/22_implementation_details.tex
\section{Numerical Verification and Error Bounds for Private Releases}

\subsection{Optimization error and rounding of confidence bounds}
\label{app:arithmetic}

For approximate minimization, the noisy reduced objective
at a feasible predictor $\hat\theta$ gives an upper bound
on its minimum over $\cF$. To bound the optimization error,
we also need a lower bound on this minimum. Suppose we
verify that
\[
  \underline L_{\rt}
  \le\min_{\theta\in\cF}\widetilde L_{\rt}(\theta)
  \le\widetilde L_{\rt}(\hat\theta)
  \le\overline L_{\rt}.
\]
Then the optimization error is at most
$\overline L_{\rt}-\underline L_{\rt}$. To use a fixed
tolerance $\xi_{\rt}$ in Theorems~\ref{thm:selection}
and~\ref{thm:useful}, it suffices to verify that
$\overline L_{\rt}-\underline L_{\rt}\le\xi_{\rt}$
for every training release.

For independent assessment, suppose a floating-point
implementation gives verified bounds
\[
  \underline a_{\ra}\le\widetilde a_{\ra},
  \qquad
  \overline r_{\ra}\ge\widetilde R_{\ra}(\hat\theta).
\]
We substitute $\underline a_{\ra}$ for the minimum noisy
assessment risk in~\eqref{eq:endpoints}
and~\eqref{eq:continuouslower}, and $\overline r_{\ra}$
for the noisy risk of $\hat\theta$ in~\eqref{eq:endpoints}.
We round the error bounds upward, the lower confidence
bounds downward, and the upper confidence bounds upward
before clipping to $[0,1]$. These changes can only decrease
$L_{\cF}$ and $L_W$ and increase $U_{\hat\theta}$, so they
preserve coverage in~\eqref{eq:coverage}. We apply the
same rounding rules to the baseline bounds.

To apply Theorem~\ref{thm:useful}, we also need fixed
upper bounds on how much numerical error can change the
quantities used to decide whether to certify or exclude a
gain. For certification in~\eqref{eq:usefulaccept}, we add
a bound on the decrease in $L_B-U_{\hat\theta}$ to
$u_{\ra}+w_B^-$. For exclusion in~\eqref{eq:usefulexclude},
we add a bound on the increase in $U_B-L_W$ to
$w_B^++w_{\ra}$. For exclusion within $\cF$, we use
the corresponding bound on the increase in $U_B-L_{\cF}$.

\subsection{Sampling and verification for the integer implementation}
\label{app:integer-procedures}

We use the noise distribution in~\eqref{eq:geometric}
and the randomized response channel in~\eqref{eq:rr}.

\paragraph{Exact sampling.}
We generate $\zeta$ as the difference of two independent
random variables $G_1,G_2$ with
$\Prb\{G_i=j\}=(1-\beta)\beta^j$ for integers $j\ge0$.
Appendix~\ref{app:exact} derives~\eqref{eq:geometric}
for $G_1-G_2$. To generate each $G_i$, we count the
successes before the first failure in independent
Bernoulli trials with success probability $\beta$.
For rational $\beta$, each trial requires one uniform
integer draw. The implementation uses
\texttt{secrets.randbelow} for these draws. The privacy
guarantee assumes independent, exactly uniform draws
and excludes hardware side channels.
The sampler terminates almost surely and requires
$2/(1-\beta)$ uniform integer draws in expectation per
noise value. The number of draws has no fixed upper
bound. We neither truncate the noise nor impose an
observable limit on the number of attempts. We release
only the noisy statistics, public metadata, and the
predictors, bounds, and decisions computed from them.
We do not release noise seeds, iteration counts,
timings that depend on the records, or diagnostics
computed directly from protected records.

\paragraph{Verification of probability bounds.}
For rational $\beta$ and $\delta_z$, we verify the
noise bound by computing the integer power of $\beta$
in the tail probability exactly. To verify that a
nonnegative rational number $\bar\sigma$ is at least
$\sigma(n,M_0,\delta)$ in~\eqref{eq:sigma}, we use
the partial sums of the exponential series in
Appendix~\ref{app:exact}. It suffices to find an
integer $j\ge0$ such that
\[
  S_j(2n\bar\sigma^2)
  =\sum_{i=0}^j\frac{(2n\bar\sigma^2)^i}{i!}
  \ge\frac{2M_0}{\delta}.
\]
Since $S_j(x)\le e^x$ for $x\ge0$, this inequality
implies $2M_0\exp(-2n\bar\sigma^2)\le\delta$. For the
sampling bound in~\eqref{eq:gatesampling}, the
corresponding test for a nonnegative candidate $s$ is
\[
  S_j\!\left(\frac{2n_{\ra}s^2}{1-(n_{\ra}-1)/M}\right)
  \ge\frac{2p}{\delta_s}.
\]
For rational inputs, both tests require only rational
arithmetic.

\paragraph{Randomized response.}
Suppose $r=e^\varepsilon=r_1/r_2$ for positive integers
$r_1\ge r_2$. For a codebook of length $k$, we partition
the integers from $0$ to $r_1+(k-1)r_2-1$ into $k$
consecutive blocks, one for each index. The block for
the index assigned to the leaf reached by $H$ contains
$r_1$ integers. Each other block contains $r_2$ integers.
We draw an integer uniformly from all $r_1+(k-1)r_2$
integers and take the index of its block as $Z$. This
gives the probabilities in~\eqref{eq:rr} exactly, with
local privacy budget $\varepsilon=\log(r_1/r_2)$.
The implementation takes a finest-leaf identifier as input.
For a general representation, we account separately for
the cost of evaluating the public predicates to obtain
this identifier. We release only $Z$ or its decoded value.

If we approximate an irrational $e^\varepsilon$ by a
rational ratio $r'$, we require $1\le r'\le e^\varepsilon$
to respect the prescribed budget. We report $\log r'$ as
the local privacy budget and use the implemented ratio
in~\eqref{eq:rr} and~\eqref{eq:moments}. The risk comparisons
at a common local privacy budget then use $\log r'$ for
both the predictor and the benchmark. A small absolute
error in the output probabilities alone does not establish
\eqref{eq:localprivacy}.

\subsection{Risk bounds for quantized targets}
\label{app:quantized-risk}

Let $\bar R(\theta)=\E[\ell_\theta(H,\bar Y)]$ denote
the risk of $\theta$ when we replace $Y$ by $\bar Y$
and keep the channel and decoder fixed. Suppose
$|Y-\bar Y|\le h_Y\le1$ almost surely. For
$\lambda=|Y-\bar Y|$, we have
$\lambda\le Y+\bar Y\le2-\lambda$. Hence, for every
prediction $x\in[0,1]$,
\[
  |(Y-x)^2-(\bar Y-x)^2|
  =\lambda|Y+\bar Y-2x|
  \le\lambda(2-\lambda)
  \le 2h_Y-h_Y^2.
\]
The last inequality follows because $\lambda(2-\lambda)$
is nondecreasing on $[0,1]$. Averaging first over the
randomized prediction and then over $(H,Y)\sim P$ gives $|R(\theta)-\bar R(\theta)|\le b_Y$, where
$b_Y=2h_Y-h_Y^2$. Since the bound holds for every
predictor, it also bounds the change in the infimum risk
over any fixed comparison class. To obtain confidence
bounds for the original targets, we subtract $b_Y$ from
each lower risk bound and add $b_Y$ to each upper risk
bound before clipping to $[0,1]$. For rounding to the
nearest grid point, we can take $h_Y=1/(2Q)$, so
$b_Y\le1/Q$.

For risk differences, the term $Y^2-\bar Y^2$ cancels.
Let $\mu_\theta(h)=\int g_\theta(z)\,Q_\theta(dz\mid h)$
denote the mean prediction at $h$. For any two predictors
$\theta,\theta'$, expanding the squared losses gives
\[
  \bigl[R(\theta)-R(\theta')\bigr]
  -\bigl[\bar R(\theta)-\bar R(\theta')\bigr]
  =-2\E\bigl[(Y-\bar Y)
     \bigl(\mu_\theta(H)-\mu_{\theta'}(H)\bigr)\bigr].
\]
The absolute value of this difference is at most $2h_Y$
because both mean predictions lie in $[0,1]$. The bound
holds simultaneously for every pair, so it remains valid
when we maximize the risk difference over $\theta'\in\cF$.
Let $\bar R^*_{\cF}=\min_{\theta\in\cF}\bar R(\theta)$.
Applying Theorem~\ref{thm:selection} to the quantized
training targets gives, with probability at least
$1-\delta_{\rt,s}-\delta_{\rt,z}$,
\[
  R(\hat\theta)-\Rstar
  \le\bar R(\hat\theta)-\bar R^*_{\cF}+2h_Y
  \le 2e_{\rt}+\xi_{\rt}+2h_Y.
\]
Here $e_{\rt}$ uses the noise bound for the chosen release.
For binary targets, $\bar Y=Y$ and we can take $h_Y=0$.

\subsection{Releasing only the finest-leaf statistics}
\label{sec:alternativerelease}

For a single public tree $\cT$, we can release only the
two statistics $A_\ell,B_\ell$ at each of its $D$ finest
leaves. Each record contributes $(1-Y_i,Y_i)/n$ at exactly
one finest leaf. Its contribution has $\ell_1$ norm $1/n$,
so replacing one record changes the vector by at most
$2/n$ in $\ell_1$ norm. Including a separate copy of $T$
increases the sensitivity bound to $3/n$.
For each node $v$, we sum the released statistics over
the finest leaves in $\mathcal L(v)$ to obtain
\[
  \widetilde A_v=\sum_{\ell\in\mathcal L(v)}\widetilde A_\ell,
  \qquad
  \widetilde B_v=\sum_{\ell\in\mathcal L(v)}\widetilde B_\ell.
\]
Suppose the absolute error in each released statistic
is at most $\tau_{\mathrm{leaf}}$. The errors in
$\widetilde A_v$ and $\widetilde B_v$ are then each at most
$|\mathcal L(v)|\tau_{\mathrm{leaf}}$. For every
$\theta=(\pi,a,g)\in\cF$, the error in the reduced
objective satisfies
\[
  \left|\sum_{v\in\pi}
   \bigl[\nu_{ga_v}(\widetilde A_v-A_v)
        +w_{ga_v}(\widetilde B_v-B_v)\bigr]\right|
  \le\tau_{\mathrm{leaf}}\sum_{v\in\pi}
       |\mathcal L(v)|\bigl(\nu_{ga_v}+|w_{ga_v}|\bigr)
  \le 2D\tau_{\mathrm{leaf}}.
\]
The last inequality uses $\nu_{gj}+|w_{gj}|\le2$ and
the fact that the sets $\mathcal L(v)$ for $v\in\pi$
partition the $D$ finest leaves. If we also release $T$
with absolute error at most $\tau_{\mathrm{leaf}}$,
the error in the empirical risk is at most
$(2D+1)\tau_{\mathrm{leaf}}$.

For the binary targets in Section~\ref{sec:training-gate},
$Y_i^2=Y_i$, so $T=B_{\mathrm{root}}$. We can therefore
estimate $T$ by summing the released counts for $y=1$
over the finest leaves and dividing by $n_{\ra}$. If the
absolute error in every count is at most $t$,
Proposition~\ref{prop:note24-binary-envelope} gives the
sharper bound $Dt/n_{\ra}$ on the absolute error in
the empirical assessment risk.

For a training sample of size $n$ and privacy budget
$\alpha>0$, we compare the two Laplace releases.
For each release, the absolute error in the reduced
objective is bounded simultaneously for all predictors
in $\cF$ with probability at least $1-\delta_z$.
The respective bounds are
\[
  \frac{4D}{n\alpha}\log\frac{2D}{\delta_z}
  \quad\text{for the finest leaves},\qquad
  \frac{4md}{n\alpha}\log\frac{2N}{\delta_z}
  \quad\text{for all nodes}.
\]
For the first bound, the Laplace noise has scale
$2/(n\alpha)$. Applying the Laplace tail bound and
the union bound over the $2D$ statistics gives
$\tau_{\mathrm{leaf}}=2\log(2D/\delta_z)/(n\alpha)$.
The second bound follows from~\eqref{eq:trainingerrors}. We can choose the release
using these public quantities before accessing any
records. If we run both mechanisms on the same records,
we account for their joint privacy cost.

We can also truncate the public tree at depth $m-1$
without changing $\cP_m$. If a leaf of a pruning has
depth $j$, each of its $j$ ancestors has a child outside
the path to that leaf. Each of the $j$ disjoint subtrees
rooted at these children contains at least one leaf of
the pruning. Counting the original leaf as well gives
at least $j+1$ leaves, so $j\le m-1$ for every permitted
pruning. Truncation can reduce the number of statistics
and the work needed to compute them. It also replaces
$d$ by $\min\{d,m\}$ in the sensitivity bound for the
release at all nodes. The bounds $2/n$ and $3/n$ for
the finest leaves are unchanged. We compute resource
requirements for the tree actually used. Table~\ref{tab:resources}
reports the counts for the original trees without truncation.

%% file: sections/11_reproducibility.tex
\section{Reproducibility}
\label{app:reproducibility}

The proofs appear in the main text, in
Appendices~\ref{app:details}--\ref{app:pairedgate} (including
Section~\ref{app:same-release-selection}), and in
Appendix~\ref{app:optimization-assessment-proofs}.

\subsection{Source code and data availability}

{\raggedright
The \emph{Certified Private Task Adaptation} repository
\parencite{KumarKargaran2026Code} contains the Python implementation,
protocols, released statistics, numerical results, and verification
scripts. We use branch \mbox{\path{reproducibility/reference-v0.6}},
commit \mbox{\path{fe20e938ebb77215d01a4341c9e207f865d810cc}}.
The MIT License covers the Python code written for this project.
The source data, manuscript, and third-party components retain
their respective licenses. Permanent archival deposition is pending.

The repository documents
the fixed public models, protocols, source checksums, private
releases, fitted predictors, and exact endpoints. The files
\mbox{\path{docs/experiments.md}}, \mbox{\path{docs/data_dictionary.md}}, and
\mbox{\path{docs/reproducibility.md}} describe the experiments, numerical
conventions, and verification steps.\par}

Covertype is available from the UCI Machine Learning Repository under
CC BY 4.0 \parencite{blackard1998covertype}. The repository supplies
the source DOI, acquisition URL, and archive checksum. The finite
examples are specified in the text and code. The public code license
permits reproducibility and research use of the project-authored Python.
In the Covertype experiments, we did not release raw counts,
individual losses, or paths. Only some of the unaggregated
experimental data are licensed for free use in research and
for reproducing the results. We do not provide such a license
for the data sets introduced in this work.

\subsection{Randomization and experimental protocols}

Covertype results are based
on one release per method and sample.
The protected sampler uses \texttt{secrets.randbelow} without
publishing a seed. A new randomized run would be a separate release
requiring its own privacy accounting.

In the public simulation,
PCG64 streams are initialized using
\texttt{SeedSequence([2026121306, n, replicate, stream])}.
Stream identifiers $0$, $1$, and $2$ correspond to the sample counts,
assessment noise, and training noise, respectively. At each of six
assessment sizes, $1000$ replicates share their draws across five
procedures and two choices of public predictor. The $60{,}000$
reported rows thus represent $6000$ paired replicates. We retain
all prespecified sizes, outcomes, Monte Carlo standard errors, and
paired differences.

\subsection{Computational environment}

The original Covertype analysis used Python 3.12.16, NumPy 2.3.5,
and scikit-learn 1.8.0 with an AMD EPYC 7763 processor,
approximately 9.7 GiB of system memory, and no GPU. Public fitting
used one numerical-library thread. The simulation used Python 3.12.16
and NumPy 2.3.5. Both environments used Linux kernel 6.18.64 on x86-64.
Neither environment record lists the processor cache size. The
simulation record also omits the processor model and amount of RAM.
Timing records cover public fitting or postprocessing
of private outputs. The reported operation counts exclude protected
input processing and noise sampling unless explicitly included.

\subsection{Verification of numerical results}

Independent checks of the retained outputs
passed $1562$ assertions for the retrospective comparison and
$957{,}236$ for the simulation without importing the programs that
generated them or drawing new samples.

The repository command \texttt{python reproduce.py} passed all eight
verification stages in a clean Python 3.12 environment with NumPy 2.3.5.
It uses retained results and deterministic examples. It neither reads
raw Covertype records nor repeats the private releases or simulation.
For each application audit, the public replay omits checks against four
historical narrative files. For the assessment-reuse comparison, it
omits comparisons of generated prose and typesetting. The numerical
and release checks are retained. These checks establish agreement
with the recorded calculations. The confidence and privacy guarantees
depend on the assumptions in the corresponding theorems.